\documentclass[preprint,11pt,nopreprintline]{elsarticle}
\biboptions{super} %
\usepackage[a4paper,margin=1.6cm]{geometry} %
\usepackage[T1]{fontenc}
\usepackage[utf8]{inputenc}
\usepackage{amsmath,amssymb,amsthm}
\usepackage{graphicx,booktabs,array}
\usepackage[caption=false,font=footnotesize]{subfig}
\usepackage{xcolor}
\usepackage{tikz}
\usetikzlibrary{arrows}
\usepackage[hidelinks]{hyperref}

\makeatletter
\let\patterns@seccntformat\@seccntformat
\renewcommand{\@seccntformat}[1]{\ifnum\pdfstrcmp{#1}{subsection}=\z@\Alph{subsection}.\hskip 0.5em\else\patterns@seccntformat{#1}\fi}
\makeatother

\newtheorem{proposition}{Proposition}

\newtheorem{definition}{Definition}
\newtheorem{remark}{Remark}
\DeclareMathOperator{\artanh}{artanh}
\DeclareMathOperator{\asinh}{asinh}
\newcommand{\norm}[1]{\lVert #1\rVert}
\newcommand{\R}{\mathbb{R}}
\newcommand{\B}{\mathbb{B}}
\makeatletter
\def\supp@comparison{I}\def\supp@proofs{II}\def\supp@redundancy{III}\def\supp@verification{III}
\def\supp@parity{III}\def\supp@protocol{IV}\def\supp@results{V}\def\supp@euclid{V}
\def\supp@sensitivity{VI}\def\supp@biasfree{VII}\def\supp@mechanism{VII}\def\supp@bias{VII}
\newcommand{\suppref}[1]{\mbox{S-\@ifundefined{supp@#1}{??}{\csname supp@#1\endcsname}}}
\newcommand{\supptabdef}[2]{\expandafter\def\csname supptab@#1\endcsname{#2}}
\newcommand{\supptab}[1]{S\@ifundefined{supptab@#1}{??}{\csname supptab@#1\endcsname}}
\supptabdef{supp-data}{1}\supptabdef{supp-arms-def}{2}\supptabdef{supp-training}{3}\supptabdef{supp-lr}{4}
\supptabdef{supp-verification}{5}\supptabdef{supp-blocks}{6}\supptabdef{supp-rules}{6}\supptabdef{supp-readings}{6}
\supptabdef{supp-levels}{7}\supptabdef{supp-r2-levels}{7}\supptabdef{supp-r2-clip}{7}\supptabdef{supp-arms}{8}
\supptabdef{supp-seeds-jsrt}{9}\supptabdef{supp-seeds-jsrt-a7}{10}\supptabdef{supp-seeds-lodopab}{11}
\supptabdef{supp-comparisons}{12}\supptabdef{supp-keycomp}{12}\supptabdef{supp-alt-all}{12}
\supptabdef{supp-r2-factorial}{13}\supptabdef{supp-euclid-seeds}{14}\supptabdef{supp-euclid-more}{15}
\supptabdef{supp-euclid-comp}{16}\supptabdef{supp-sens-delta}{17}\supptabdef{supp-sens-measures}{17}
\supptabdef{supp-sens-fisher}{18}\supptabdef{supp-sens-secondary-arms}{19}\supptabdef{supp-sens-bone}{20}
\supptabdef{supp-r2-key}{21}\supptabdef{supp-r2-interaction}{21}\supptabdef{supp-r2-corr}{21}
\supptabdef{supp-mech-m1}{22}\supptabdef{supp-r2-holm}{22}\supptabdef{supp-mech-m2}{23}\supptabdef{supp-mech-m3}{23}
\supptabdef{supp-stuck}{24}
\makeatother

\makeatletter
\long\def\@makecaption#1#2{%
  \vskip\abovecaptionskip\footnotesize
  \sbox\@tempboxa{#1.\ #2}%
  \ifdim \wd\@tempboxa >\hsize
    #1.\ #2\par
  \else
    \global \@minipagefalse
    \hb@xt@\hsize{\hfil\box\@tempboxa\hfil}%
  \fi
  \vskip\belowcaptionskip}
\makeatother

\begin{document}

\begin{frontmatter}

\title{Does Curvature Make a Hyperbolic GAN Generator Robust to Noise?}

\author[vsb]{Luk\'a\v{s}~Jochymek}
\ead{lukas.jochymek.st@vsb.cz}
\author[vsb]{Mark\'eta~Va\v{s}inkov\'a\corref{cor1}}
\ead{marketa.vasinkova@vsb.cz}
\author[vsb]{Petr~Gajdo\v{s}}
\ead{petr.gajdos@vsb.cz}
\cortext[cor1]{Corresponding author.}
\affiliation[vsb]{organization={Department of Computer Science, Faculty of Electrical Engineering and Computer Science, V\v{S}B -- Technical University of Ostrava},
            addressline={17.~listopadu 2172/15},
            city={Ostrava-Poruba},
            postcode={708~00},
            country={Czech Republic}}

\begin{abstract}
Reported robustness gains of hyperbolic networks are credited to curvature, but hyperbolic layers also change how parameters are tied, scaled and initialized. In conditional generative adversarial networks (GANs) for chest-radiograph bone suppression and low-dose computed tomography (CT), a Poincar\'e-ball U-Net generator withstood strong unseen Gaussian noise, whereas a matched Euclidean generator mostly collapsed (outputs worse than noisy inputs); noise-trained natural-image denoising showed no such advantage. We rewrite the hyperbolic generator exactly as an ordinary-convolution U-Net with a knob that removes curvature but keeps the hyperbolic parameterization and initialization. In an exploratory study, neither task needed curvature. On bone suppression, the flat network kept the hyperbolic generator's robustness (0.48~dB less PSNR lost to noise, within the prespecified margin) and never collapsed. A single retained property sufficed, a fixed down-scaling of the input and of the feature maps. Added alone to the Euclidean generator, it removed the collapse and left no detectable gap to the flat network in PSNR lost to noise, although the PSNR of this generator at the strongest noise level was lower (16.9 against 19.7~dB). A standard tuned U-Net avoided the collapse but was far less robust. On low-dose CT, a paired replication on new seeds, fixed in advance, agreed: the flat network kept the robustness of the hyperbolic generator trained the same way (0.43~dB less PSNR lost to noise, within the margin), and neither collapsed. The analysis thus yields a one-line Euclidean recipe, shown for layer-normalized U-Nets on bone suppression, with no added parameters or training changes. Where the noise type is known, augmentation protects more; the recipe remains untested on CT.
\end{abstract}


\end{frontmatter}

\section{Introduction}\label{sec:intro}

Hyperbolic neural networks have moved from word and graph embeddings to vision\cite{nickel2017,ganea2018,khrulkov2020,peng2022,mettes2024}. Complete hyperbolic convolutional networks now exist for classification, generation and medical segmentation\cite{shimizu2021,vanspengler2023,bdeir2024,mishra2026}. Some report better robustness to corrupted inputs\cite{vanspengler2023,mishra2026}, which matters for medical restoration networks that meet noise absent from their training data.

What causes these gains is less clear. Hyperbolic layers change the curvature, but also bring new operators, normalization constants, a different bias parameterization and a dedicated initialization. A stronger Euclidean comparison can erase a reported hyperbolic advantage\cite{moreira2024}, and comparisons of generative adversarial networks (GANs) are particularly sensitive to such differences\cite{lucic2018}. If curvature is the cause, the robustness requires slow hyperbolic operations; if not, a cheaper network may provide it.

\begin{figure}[!t]
\centering
\includegraphics[width=\columnwidth]{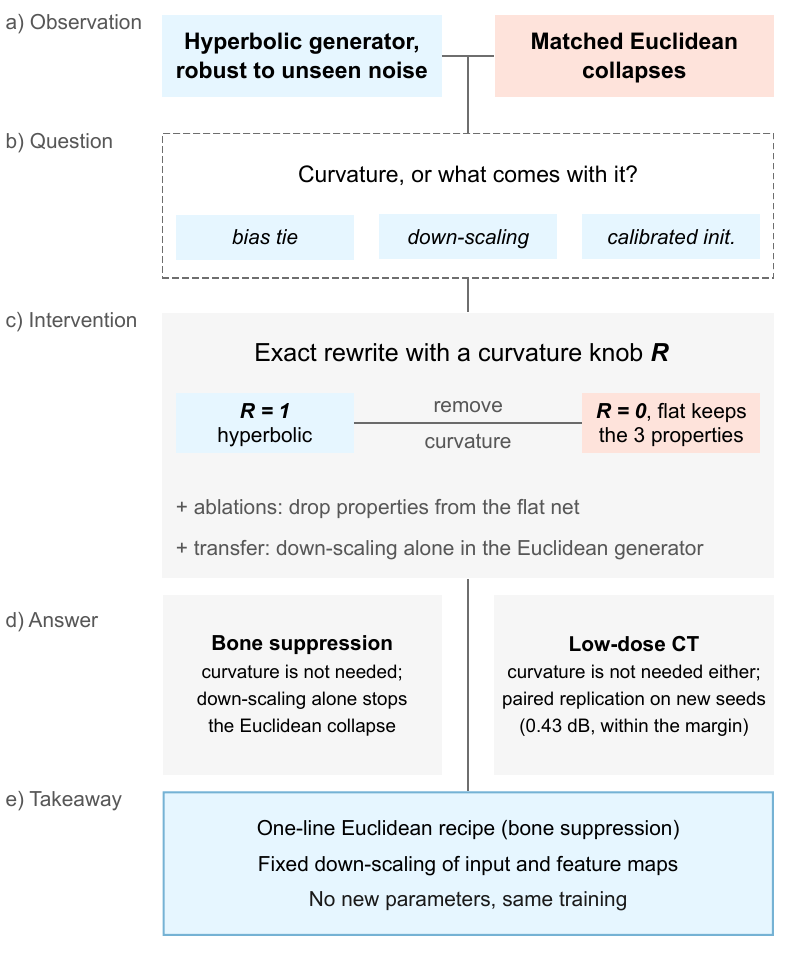}
\caption{Overview of the study. (a)~Observation: the hyperbolic generator withstood unseen noise, the matched Euclidean generator collapsed. (b)~Question: is the cause curvature or the properties that come with the hyperbolic layers? (c)~Intervention: an exact rewrite with a curvature knob $R$, ablations of the flat network and a transfer of the down-scaling to the Euclidean generator. (d)~Answer per task. (e)~Resulting Euclidean recipe.}
\label{fig:overview}
\end{figure}

We met this question in a planned comparison of 28 conditional GANs (two generators, four tasks, three to five seeds). On chest-radiograph bone suppression and low-dose computed tomography (CT), trained without noise augmentation, a Poincar\'e-ball U-Net generator built from HNN++ layers\cite{shimizu2021} withstood strong unseen noise. A Euclidean generator with the same architecture and training \emph{collapsed} in five of six seeds: its outputs were worse than its noisy inputs (not GAN mode collapse; Section~\ref{sec:tasks}). Averaged over noise levels, the hyperbolic generator lost 3.84~dB less peak signal-to-noise ratio (PSNR) on bone suppression and 4.04~dB less on low-dose CT. We call this the \emph{hyperbolic advantage} and ask whether a network without curvature keeps at least half of it, with no seed collapsing (Fig.~\ref{fig:overview}).

To separate curvature from everything that comes with it, we build on a factorization of the HNN++ convolution\cite{jochymek2026expoconv}. We rewrite the generator exactly as a network of ordinary convolutions with a curvature knob $R$. At $R=1$ the network is the hyperbolic generator; at $R=0$ it is a flat U-Net with the same parameters, parameterization and initialization (Fig.~\ref{fig:overview}(c)). The flat network represents the same functions as the Euclidean generator but keeps three properties of the hyperbolic layers. Each bias is tied to the norm of its kernel (\emph{bias tie}). The input and the normalized features are multiplied by small fixed factors (\emph{feature down-scaling}). Training starts from a rescaled initialization (\emph{calibrated initialization}).

The study has two phases. The planned 28-model comparison gave the observation; its arms are the Euclidean and the hyperbolic generator, E/E and H/E (the second letter is the shared Euclidean discriminator). On its other two tasks the observation did not appear: on natural-image denoising (DIV2K), the one task trained with noise, neither generator collapsed and the hyperbolic one lost 1.28~dB more PSNR; on knee magnetic resonance imaging (fastMRI), both mostly collapsed. A follow-up study then trained the flat network (C0), the hyperbolic generator retrained in the same faster trainer as C0 (C1), variants of C0 that keep only some of the three properties, and Euclidean generators with one change each (Fig.~\ref{fig:design}). It covers the two tasks that showed the advantage, with DIV2K as a control; it thus asks what causes an observed advantage, not how often one occurs. Our contributions are as follows.
\begin{enumerate}
\item \emph{A curvature knob as an intervention.} Extending the per-convolution identity of Jochymek et al.\cite{jochymek2026expoconv}, we rewrite the whole generator exactly as a U-Net of ordinary convolutions with curvature only in per-pixel nonlinearities and the geodesic upsampling, prove that changing the curvature alone is, while its normalization caps the feature radius, equivalent to rescaling the offsets, the input scale, the normalization constant $\epsilon$ and the output, and define a family whose flat endpoint keeps the parameterization and initialization (Section~\ref{sec:reduction}).
\item \emph{Curvature was not needed on bone suppression or on low-dose CT, where a paired replication fixed in advance, against the hyperbolic generator trained the same way, did not confirm an earlier difference} (Section~\ref{sec:res-curv}).
\item \emph{On bone suppression, no flat-network variant with the feature down-scaling or the calibrated initialization collapsed}; the bias tie made no detectable difference to collapse (Section~\ref{sec:res-ingredients}).
\item \emph{The down-scaling protects a plain Euclidean generator.} Added alone, it removed the collapse on bone suppression and left no detectable gap to the flat network in PSNR lost to noise, at a lower PSNR under the strongest noise. Gaussian-noise augmentation protected more where the noise type is known; a standard tuned Euclidean U-Net did not collapse but was far less robust (Sections~\ref{sec:res-euclid} and~\ref{sec:res-aug}).
\end{enumerate}
The value is twofold. The flat network represents exactly the functions of the Euclidean generator, yet on bone suppression, without augmentation, the Euclidean generator collapsed and the flat network did not: the benefit came from how the network is parameterized and initialized, not from what it can represent. For hyperbolic deep learning, the knob tests whether curvature, rather than the parameterization that comes with it, causes a benefit; for practitioners on bone suppression, we identify a fixed rescaling of a Euclidean U-Net that gives robustness without noise in training.

\section{Related Work}\label{sec:related}

\subsection{Hyperbolic Networks for Vision}

Ganea et al.\cite{ganea2018} formulated neural network operations on the Poincar\'e ball through exponential and logarithmic maps, and HNN++\cite{shimizu2021} introduced the fully connected and convolutional layers of our generator, based on distances to hyperplanes. Fully hyperbolic networks followed for classification, including robustness to out-of-distribution and adversarial inputs\cite{vanspengler2023}, for generation\cite{bdeir2024} and for segmentation\cite{atigh2022}; see\cite{peng2022,mettes2024} for surveys. Hyperbolic U-Net\cite{mishra2026} evaluated a fully Poincar\'e U-Net on seven medical segmentation datasets and reported favorable robustness to several corruptions, in line with our robustness observation; it did not set out to separate curvature from parameterization. Our generator follows its design, including the distance-preserving initialization (our calibrated initialization), and we use its corruption suite. Its hyperbolic batch normalization and learned curvature fall outside our reduction; our results complement it for one restoration generator. Hyperbolic layers have also been used in generative models\cite{mathieu2019,lazcano2021,qu2024,wei2024} and for old-photo restoration\cite{chen2024}; none separates curvature from the accompanying parameterization.

\subsection{Attributing the Effect of a Design Choice}

In few-shot learning, a Euclidean baseline with normalized features matched hyperbolic embeddings\cite{moreira2024}, and on graph benchmarks, properly trained Euclidean models matched or outperformed hyperbolic ones\cite{katsman2025shedding}. A controlled benchmark found that whether hyperbolic graph networks help depends on how the network topology relates to the node features\cite{aliakbarisani2026hypbench}; we ask the corresponding question for an image generator. Hyperbolic vision-language models show the same pattern: the learned curvature settles at its lower bound\cite{chou2024embedding}, released models operate close to the Euclidean regime\cite{kim2026geometry}, and removing the exponential map at inference leaves their scores unchanged, while Euclidean models trained with the same losses match them\cite{byrman2026hyperbolic}. Clipping feature norms improved a hyperbolic classifier\cite{guo2022clipped}, and bounding embedding norms stabilized hyperbolic reinforcement learning\cite{klein2026hyperpp}. The Lipschitz bounds and noise robustness of hyperbolic layers depend on the feature norms\cite{li2024lipschitz}, and constraining embedding scale stabilized learning with trainable curvature\cite{bdeir2025robust}. These results point to the scale of the features rather than the geometry alone.

Hyperbolic operations become Euclidean as the curvature goes to zero\cite{ganea2018}. The $\kappa$-stereographic model connects hyperbolic, Euclidean and spherical layers through zero curvature\cite{bachmann2020constant}, and pseudo-Poincar\'e graph networks replace M\"obius operations with Euclidean approximations\cite{khatir2023pseudopoincare}. Jochymek et al.\cite{jochymek2026expoconv} showed, for a single HNN++ convolution, that the scores depend on the patch only through its norm and its inner products with the kernels, and used this identity to compute the convolution efficiently. New here are the exact rewrite of the whole generator, in which curvature enters every layer and not only an output map as in these audits, the result that changing the curvature alone is, while the normalization caps the feature radius, equivalent to rescaling the offsets, the input scale, $\epsilon$ and the output (Proposition~\ref{prop:redundancy}), and the knob family whose flat limit serves as a training-time intervention (Proposition~\ref{prop:flat}; Section~\ref{sec:reduction}).

\subsection{Robustness of Conditional Restoration Networks}

Conditional GANs with a U-Net generator and a PatchGAN discriminator (pix2pix\cite{isola2017}) are a standard design for paired image translation and restoration\cite{kupyn2018}, including bone suppression in chest radiographs\cite{jochymek2026gan}. How such networks behave under noise absent from training depends on their parameterization: convolutional denoisers overfit the noise levels seen in training, and removing all additive constants makes them generalize across levels\cite{mohan2020biasfree}. This links robustness to how biases enter the network rather than to its geometry, which is the kind of explanation we test for the hyperbolic generator (Section~\ref{sec:redundancy}). We use pix2pix as a controlled testbed: one component can be exchanged while the discriminator, losses and training stay identical, so any difference in robustness can be attributed to that component. Our goal is to explain the robustness gain, not to compete with state-of-the-art restorers, so we do not rank methods.

\section{Setup and Observation}\label{sec:setting}

\subsection{Generators and Training}\label{sec:generators}

Both generators are five-level U-Nets\cite{ronneberger2015} with widths $(32,64,128,256,256)$, two $3\times3$ convolutions per level, ReLU activations, twofold  down- and upsampling, skip connections and a sigmoid output. Each generator has 4.90 million parameters and the shared discriminator 2.76 million. The Euclidean generator uses ordinary convolutions with Kaiming-normal kernels and zero-initialized biases\cite{he2015rectifiers}, non-affine layer normalization over channels ($\epsilon=10^{-5}$), average pooling, origin-aligned bilinear upsampling (each new pixel is the mean of two or four neighbors) and concatenation of skip features. Its non-affine normalization and sigmoid output mirror the hyperbolic generator, so that the comparison isolates the layer type, which changes curvature and parameterization together. It is a
matched control, not a tuned baseline; Section~\ref{sec:res-euclid} adds a standard tuned U-Net.

The hyperbolic generator is a Poincar\'e-ball U-Net built from HNN++ layers\cite{shimizu2021}, close in design and initialization to Hyperbolic U-Net\cite{mishra2026}. For curvature $-c$, the ball is $\B^d_c=\{x\in\R^d: c\norm{x}^2<1\}$, with exponential and logarithmic maps at the origin, for tangent vectors $t\in\R^d$,
\begin{align}
\exp_0(t)&=\tanh\!\big(\sqrt{c}\norm{t}\big)\frac{t}{\sqrt{c}\norm{t}},\nonumber\\
\log_0(x)&=\artanh\!\big(\sqrt{c}\norm{x}\big)\frac{x}{\sqrt{c}\norm{x}}.
\label{eq:maps}
\end{align}
An HNN++ layer with weight vectors $z_k\in\R^d$, $z_k\neq0$, and offsets $r_k\in\R$ maps a point $x\in\B^d_c$ to the scores $v_k$, the scaled signed distances from $x$ to learned Poincar\'e hyperplanes
\begin{align}
v_k(x)&=\frac{2\norm{z_k}}{\sqrt{c}}\asinh\!\big(A_k(x)\big),\label{eq:hnnpp}\\
A_k(x)&=\lambda_x\big\langle\sqrt{c}\,x,\hat z_k\big\rangle\cosh\big(2\sqrt{c}\,r_k\big)\nonumber\\
&\quad-(\lambda_x-1)\sinh\big(2\sqrt{c}\,r_k\big),\nonumber
\end{align}
with $\hat z_k=z_k/\norm{z_k}$ and the conformal factor $\lambda_x=2/(1-c\norm{x}^2)$.

The layer then returns the point $y=w/(1+\sqrt{1+c\norm{w}^2})$, where $w=(w_k)_k$ with $w_k=\sinh(\sqrt{c}\,v_k)/\sqrt{c}$. The HNN++ convolution applies this map at every pixel to the $3\times3$ neighborhood. Between layers, features are layer-normalized and rectified in the tangent space at the origin. Downsampling averages in that tangent space, upsampling follows geodesics, and skip features are joined by the beta-concatenation of HNN++\cite{shimizu2021}, which rescales each joined part of dimension $d$ by $\beta_{d_{\mathrm{cat}}}/\beta_d$, with $d_{\mathrm{cat}}$ the joined dimension and $\beta_d=B(d/2,1/2)$ ($B$: Beta function).

Three settings recur in the analysis below. The trained models use curvature $c=0.1$, and the input image $I$ is multiplied by the \emph{input scale} $\alpha=0.1$ before the exponential map $\exp_0$. The layer normalization places the normalized features at a fixed tangent-space radius in units of $1/\sqrt{c}$, the \emph{feature radius} $m=1$ (Section~\ref{sec:redundancy}). For the \emph{calibrated initialization}, kernels are drawn from a Kaiming-normal distribution and offsets start at zero. Each convolution is then rescaled so that it preserves the mean squared distance to the origin on eight training crops, as in Hyperbolic U-Net\cite{mishra2026}.

All arms share a conditional PatchGAN discriminator\cite{isola2017} trained with the hinge loss\cite{lim2017geometric,miyato2018}. The generator loss is the adversarial term plus 100 times the $L_1$ reconstruction error. Training consists of 5{,}000 reconstruction-only updates followed by 95{,}000 adversarial updates, using the Adam optimizer\cite{kingma2015adam} (learning rate $2\times10^{-4}$, moment decay rates 0.5 and 0.999) with a batch of eight $256\times256$ crops. We evaluate the exponential moving average (decay $0.999$) of the generator weights after the final update. Within each task and seed, all arms share the initialization seed, data order, losses and update budget.

\subsection{Tasks, Evaluation and Measures}\label{sec:tasks}

We use four paired tasks (Table~\ref{tab:observation}). DIV2K\cite{agustsson2017div2k} is blind Gaussian denoising of natural images. JSRT\cite{shiraishi2000jsrt} is bone suppression in chest radiographs, with the bone-shadow-eliminated release\cite{bmemit2013bsejsrt} as targets (191 training and 50 test radiographs). LoDoPaB-CT\cite{leuschner2021lodopab} is enhancement of simulated low-dose CT reconstructions (692 training and 60 test patients). fastMRI\cite{knoll2020fastmri} is reconstruction of undersampled knee magnetic resonance images. Only DIV2K was trained with noise ($\sigma\le25$ on the 8-bit scale). Splits are by source image, patient or volume, the units of inference.

As a stress test, robustness is measured by corrupting only the condition image with additive Gaussian noise at seven levels, $\sigma\in\{5,10,15,25,35,50,75\}$ on the 8-bit scale (Rician up to $\sigma=50$ for fastMRI). Each level has five realizations, drawn independently of the arm and clipped to the 8-bit range. The primary measure is the \emph{degradation AUC}, the area under a PSNR-loss curve (not a ROC area). For each seed and test unit, the degradation $\Delta_j$ at the $j$th noise level is the PSNR of the output for the clean input minus that for the noisy input, both against the target. The AUC is the trapezoidal area under this degradation over the clean input and the seven levels, placed at equally spaced coordinates $j/7$ (not at their $\sigma$ values), so the strongest level counts half, $\mathrm{AUC}=\frac17\big(\sum_{j=1}^{6}\Delta_j+\frac12\Delta_7\big)$; it is roughly the PSNR lost to noise averaged over the levels, in dB, and smaller values mean a more robust model. For fastMRI, the six Rician levels are placed at $\sigma/50$. Because the degradation is measured from each model's own clean output, a model that fits the clean task worse has less to lose. We therefore also report absolute PSNR (Table~\ref{tab:glance}) and check the verdicts on the mean absolute PSNR (Section~\ref{sec:res-curv}). A contrast ``X vs Y'' is the AUC of Y minus that of X, so positive values favor X (e.g., $+0.5$: X degraded 0.5~dB \emph{less}).

A model \emph{collapses} if, at the strongest noise level, more than half of its test images have a PSNR below that of the noisy input, i.e., the generator makes the image worse than doing nothing. Collapse counts come with exact (Clopper--Pearson) 95\% bounds; with three seeds, 0 collapses is compatible with a collapse rate of up to 71\%.

Collapse concerns strong noise; validity concerns clean images. The \emph{identity map} returns its input unchanged, and in the follow-up a run is \emph{valid} if it completed all 100{,}000 updates without a non-finite value and, on bone suppression and low-dose CT, its clean PSNR exceeds that of the identity map. A run can fail this when it stalls at the start of training (Section~\ref{sec:disc-practice}). Invalid runs are listed in the supplement and excluded from all means and counts, so collapse is counted among the valid seeds, and ``$N$ of $M$ seeds'' means $N$ valid of $M$ trained. The planned comparison had no such rule (Table~\ref{tab:glance}). Counted as well, the invalid seeds change the collapse counts as follows: on bone suppression, E/E collapsed in 7 of 8 seeds instead of 6 of 7, and C1 in 1 of 8 instead of 1 of 7, and in the replication E/E in 4 of 5 instead of 3 of 4 and E/E+scal.\ in 1 of 5 instead of 0 of 3; Section~\ref{sec:res-ingredients} gives the counts for the property variants.

\subsection{The Observation}\label{sec:observation}

We first trained 28 models, 14 per arm, with measures and decision rules fixed before the test sets were evaluated (Supplementary Section~\suppref{comparison}). The hyperbolic generator degraded less under noise on the three medical tasks and more on DIV2K, the one task trained with noise (Table~\ref{tab:observation}). We refer to its lead on bone suppression and low-dose CT, 3.84 and 4.04~dB, as the hyperbolic advantage. On these two tasks the Euclidean generator collapsed in five of six seeds and the hyperbolic one in none; on fastMRI both mostly collapsed, and on DIV2K neither did. With three seeds per arm, the collapse counts on a single task are not significant (Supplementary Table~\supptab{supp-sens-fisher}).

\begin{figure}[!t]
\centering
\includegraphics[width=0.74\textwidth]{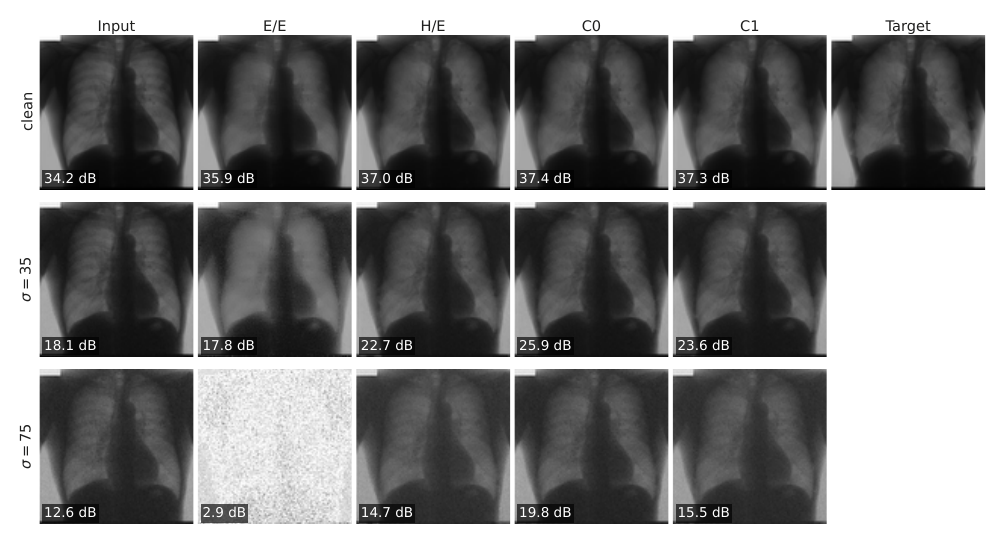}
\caption{What the collapse looks like: one bone-suppression test radiograph, clean and with Gaussian noise, with the
PSNR against the target in each panel. At $\sigma=35$ the Euclidean output (E/E) brightens and is already slightly worse
than its noisy input; at $\sigma=75$ it saturates (2.9~dB, against 12.6~dB for the input). The hyperbolic (H/E, C1) and
flat (C0) outputs stay above the input. First test radiograph in sorted order, seed 1002 of each arm (the first seed
valid in every arm), first noise realization; images downsampled $4\times$ for display.}

\label{fig:examples}
\end{figure}

The advantage comes from strong noise (Fig.~\ref{fig:jsrt}(a)). Relative to its own clean output, the hyperbolic generator lost slightly more PSNR than the Euclidean one at weak noise and less from $\sigma=25$ on. Its absolute PSNR stayed higher at every level. From $\sigma=35$ on, the Euclidean output fell below the noisy input, brightened and saturated (Fig.~\ref{fig:examples}). At $\sigma=75$, on the three planned seeds, it was 9.9~dB worse than the noisy input and the hyperbolic output 5.8~dB better. Clipping the noisy input shifts its mean intensity, too little to explain the collapse (Supplementary Tables~\supptab{supp-r2-levels} and~\supptab{supp-seeds-jsrt}).

\begin{table}[!t]
\caption{H/E Versus E/E in the 28-Model Comparison}
\label{tab:observation}
\centering\scriptsize
\setlength{\tabcolsep}{2pt}
\newcommand{\two}[2]{\begin{tabular}[c]{@{}c@{}}#1\\\relax #2\end{tabular}}
\begin{tabular}{@{}lcccc@{}}
\toprule
& & & \multicolumn{2}{c}{\textbf{Collapse}}\\
\cmidrule(l){4-5}
\textbf{Task} & \textbf{Diff. Clean PSNR} & \textbf{Diff. Degradation AUC} & \textbf{E/E} & \textbf{H/E}\\
\midrule
DIV2K & \two{$+0.40$ [$-0.15$, 0.83]}{RE [$-0.77$, 1.56]} & \two{$-1.28$ [$-1.59$, $-0.97$]}{RE [$-1.92$, $-0.65$]} & 0/3 & 0/3\\
JSRT & \two{$+1.17$ [0.46, 1.71]}{RE [$-0.33$, 2.67]} & \two{$+3.84$ [2.20, 4.93]}{RE [0.21, 7.47]} & 3/3 & 0/3\\
LoDoPaB-CT & \two{$+0.29$ [0.16, 0.43]}{RE [0.04, 0.55]} & \two{$+4.04$ [3.41, 4.47]}{RE [2.63, 5.45]} & 2/3 & 0/3\\
fastMRI & \two{$+0.02$ [$-0.06$, 0.09]}{RE [$-0.10$, 0.14]} & \two{$+1.43$ [0.10, 2.80]}{RE [$-0.66$, 3.53]} & 4/5 & 3/5\\
\bottomrule
\end{tabular}\\[3pt]
\parbox{\columnwidth}{\scriptsize Clean PSNR of H/E minus that of E/E, and degradation AUC of E/E minus that of H/E; positive values favor H/E. Estimate with bootstrap interval; second line: random-effects (RE) interval. Collapse: collapsed seeds (Section~\ref{sec:tasks}).}
\end{table}

\section{A Curvature Knob for the Hyperbolic Generator}\label{sec:reduction}

The hyperbolic generator is exactly a network of ordinary convolutions in which curvature enters only through per-pixel nonlinearities (Proposition~\ref{prop:conv}) and the geodesic upsampling. As long as the layer normalization caps the feature radius, lowering the curvature alone is equivalent to rescaling the offsets, the input scale, $\epsilon$ and the output (Proposition~\ref{prop:redundancy}), so the knob $R$ lowers curvature and feature radius together (Definition~\ref{def:family}); at $R=0$ the network is a flat U-Net with unchanged parameters, parameterization and initialization (Proposition~\ref{prop:flat}).

\subsection{One HNN++ Convolution}

An HNN++ convolution with $C$ input channels reads at each pixel the $3\times3$ neighborhood of origin-tangent features, beta-concatenated into a patch $q=(\beta_{9C}/\beta_C)\,\mathrm{vec}(P)\in\R^{9C}$, where $P$ is the neighborhood. It maps the patch to the ball as $p=\exp_0(q)$ and computes the scores~\eqref{eq:hnnpp} for kernel columns $z_k\in\R^{9C}$ and offsets $r_k$. The tangent coordinates of the output point $y$, $T=\log_0(y)$, go to a layer normalization. Jochymek et al.\cite{jochymek2026expoconv} showed that the scores depend on the patch only through its norm and its inner products with the kernels. Proposition~\ref{prop:conv} writes this factorization through the tangent patch radius $s=\sqrt{c}\norm{q}$ and the direction cosine $\langle q,\hat z_k\rangle/\norm{q}$ to each kernel, which isolates the curvature.

\begin{proposition}[Per-convolution identity, after Jochymek et al.\cite{jochymek2026expoconv}]\label{prop:conv}
Let $z_k\neq0$, $s=\sqrt{c}\norm{q}$, $\hat z_k=z_k/\norm{z_k}$ and $\rho_k=2\sqrt{c}\,r_k$. Define
\begin{align}
a_k&=\frac{\sinh(2s)}{\norm{q}}\langle q,\hat z_k\rangle\cosh\rho_k-\cosh(2s)\sinh\rho_k,\nonumber\\
g_k&=\sinh\!\big(2\norm{z_k}\asinh a_k\big).
\label{eq:ag}
\end{align}
Then $\sqrt{c}\,v_k(p)=2\norm{z_k}\asinh a_k$, and the tangent output of the convolution is
\begin{equation}
T=\kappa\,g,\qquad \kappa=\frac{\asinh\norm{g}}{2\sqrt{c}\,\norm{g}}>0 ,
\label{eq:Tkg}
\end{equation}
with the continuous extensions $a_k=-\sinh\rho_k$ at $q=0$ and $\kappa=1/(2\sqrt{c})$ at $g=0$.
\end{proposition}

The proof substitutes $\lambda_p=2\cosh^2 s$ into~\eqref{eq:hnnpp} (Supplementary Section~\suppref{proofs}).

The factor $\kappa$ is one positive number per pixel, shared by all output channels. The layer normalization that follows removes it only up to its constant $\epsilon$, so we keep it; the rewritten network, the \emph{reduced form}, is then exact. Between convolutions the logarithmic map undoes the exponential map at the block output, the pooling and the concatenation of skip features, but not at the geodesic upsampling. The hyperbolic generator is therefore exactly a U-Net of ordinary convolutions, each followed by the per-pixel map \eqref{eq:ag}--\eqref{eq:Tkg}, layer normalization and ReLU, with geodesic midpoints instead of bilinear upsampling.

\subsection{Removing Curvature Means Shrinking the Feature Radius}\label{sec:redundancy}

Curvature sets the unit of length on the ball, and the layer normalization places the features at a fixed radius measured in that unit. While it does so, changing the curvature alone is equivalent to rescaling the offsets, the input scale, $\epsilon$ and the output; for anything to change, the knob must also shrink the radius at which the features sit. The non-affine layer normalization of the hyperbolic generator multiplies the standardized coordinates of a feature map with $C$ channels by $\omega_C=\min\big(1,\,m/(\sqrt{c}\sqrt{C})\big)$, where the feature radius $m$ is the tangent-space radius, in units of $1/\sqrt{c}$, at which normalized features sit ($m=1$ in the trained models). Whenever this \emph{radius cap} is active ($c>m^2/C$), the reduced form depends on the curvature only through $\sqrt{c}\,T$ (tangent features), $\sqrt{c}\,r_k$ (offsets), $\sqrt{c}\,\alpha$ (input scale), $c\epsilon$ and $m$.

\begin{proposition}[Curvature redundancy]\label{prop:redundancy}
Let $c,c'>m^2/32$, where 32 is the smallest normalized width, and $\gamma=\sqrt{c/c'}$. The hyperbolic generator with curvature $c$, offsets $r$, input scale $\alpha$ and normalization constant $\epsilon$ computes the same pre-sigmoid output as the generator with curvature $c'$, offsets $\gamma r$, input scale $\gamma\alpha$ and constant $\gamma^2\epsilon$, divided by $\gamma$. For single-channel outputs the factor $1/\gamma$ is absorbed by the head kernel.
\end{proposition}

Numerically, this rescaling left the output unchanged to $10^{-15}$. How hyperbolic the network is depends instead on $m$, which bounds $s=\sqrt{c}\norm{q}$ (by about $m$), the argument of the nonlinearities in~\eqref{eq:ag}: at a small radius these are nearly linear.

\begin{definition}[Curvature-knob family]\label{def:family}
For $R>0$, $F_R$ is the hyperbolic generator with curvature $c=0.1R^2$ and feature radius $m=R$. All parameters and their parameterization, the initialization (calibrated once, at $R=1$), $\epsilon$, the input scale $\alpha=0.1$, the beta constants, the pooling, the geodesic upsampling, the concatenation, the head and the losses are unchanged.
\end{definition}

$F_1$ is the trained hyperbolic generator. Because $0.1R^2>R^2/C$ for every width $C>10$, the cap stays active along the family with an $R$-independent factor $1/(\sqrt{0.1}\sqrt{C})$. As $R$ decreases, the patch radii $s$ and the scaled offsets $\rho_k=2\sqrt{c}\,r_k$ shrink in proportion to $R$. This is the standard zero-curvature limit\cite{ganea2018,bachmann2020constant} applied layer by layer: \eqref{eq:ag}--\eqref{eq:Tkg} become linear up to relative $O(R^2)$, the factor $\kappa\approx1/(2\sqrt{c})$ cancels the $\sqrt{c}$ in $a_k$, and the geodesic midpoint becomes the arithmetic mean.

\begin{proposition}[Flat endpoint]\label{prop:flat}
For fixed parameters and input, $F_R\to\tilde F_0$ as $R\to0$ with error $O(R^2)$, where $\tilde F_0$ is the flat U-Net with input $\alpha I$ (image $I$, input scale $\alpha=0.1$); $3\times3$ convolutions from $C$ to $K$ channels with kernel $W_k=2(\beta_{9C}/\beta_C)\,z_k$ and bias $b_k=-2\norm{z_k}r_k$; non-affine layer normalization over the $K$ channels multiplied by $1/(\sqrt{0.1}\sqrt{K})$; ReLU; $2\times2$ average pooling; origin-aligned bilinear upsampling; concatenation with constant group scales; and a $1\times1$ head (weight vector $z_h$, offset $r_h$) with kernel $2z_h$, bias $-2\norm{z_h}r_h$ and a sigmoid.
\end{proposition}

Trained in reduced form, $F_1$ is the retrained hyperbolic generator (C1) and $\tilde F_0$ the flat network (C0). C0 uses the operators of the Euclidean generator, and its bias $b_k=-2\norm{z_k}r_k$ can take any value through the free offset $r_k$, so C0 and the Euclidean generator represent the same functions. Besides constant factors on the kernels and skip features, they differ in three properties that a Euclidean U-Net could adopt without changing its function class: (i)~the \emph{bias tie}: each bias is $-2\norm{z_k}r_k$ with a trainable offset $r_k$, not a free parameter; (ii)~the \emph{feature down-scaling}: the input is multiplied by $0.1$ and each layer-normalized feature map with $K$ channels by $1/(\sqrt{0.1}\sqrt{K})$, between 0.56 for $K=32$ and 0.20 for $K=256$; (iii)~the \emph{calibrated initialization} of Section~\ref{sec:generators}.

\begin{remark}[Assumptions]\label{rem:assumptions}
Proposition~\ref{prop:conv} holds for any HNN++ convolution evaluated without projection onto the ball. The network-level reduction and Propositions~\ref{prop:redundancy} and~\ref{prop:flat} assume the radius-capped tangent normalization, so they do not cover Poincar\'e batch normalization as in Hyperbolic U-Net\cite{mishra2026}; Proposition~\ref{prop:flat} holds for fixed parameters and does not imply that training at $R=0$ reaches the solution found at $R=1$.
\end{remark}

\emph{Numerical verification.} Two independent implementations and the original trainer agreed to rounding with Proposition~\ref{prop:conv} (outputs and gradients) and Proposition~\ref{prop:redundancy} (outputs), and with the $O(R^2)$ rate of Proposition~\ref{prop:flat} (Supplementary Section~\suppref{verification}). With the trained parameters of the hyperbolic generator, $\tilde F_0$ matched its output only to a PSNR of 6.7--29~dB, so whether training at $R=0$ recovers the robustness is an empirical question.

\section{Experimental Design}\label{sec:protocol}

\begin{figure}[!t]
\centering
\includegraphics[width=0.8\textwidth]{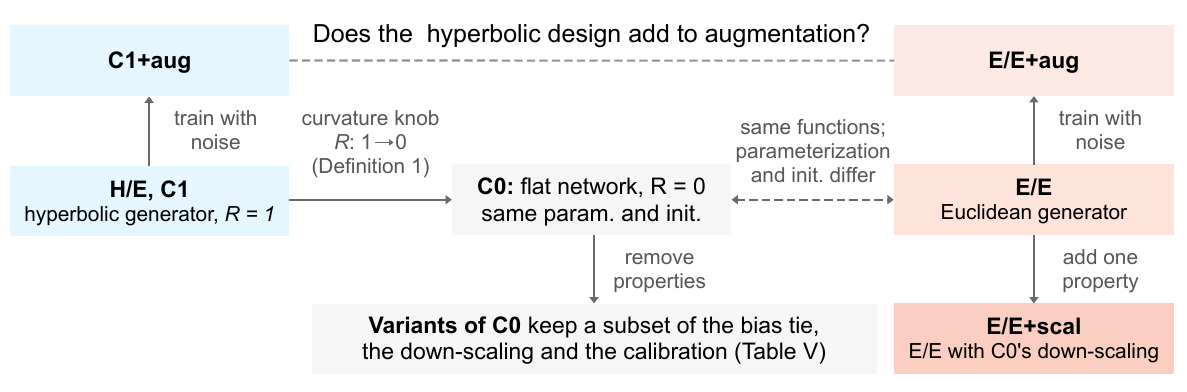}
\caption{Design of the follow-up study. The knob turns the hyperbolic generator (H/E; C1 is the same generator in a faster trainer) into the flat network C0, which represents the same functions as the Euclidean generator E/E but keeps the parameterization and initialization of the hyperbolic layers. Variants of C0 remove these properties; E/E+scal.\ adds one of them to E/E. All arms: Tables~\ref{tab:glance} and~\ref{tab:factorial}.}
\label{fig:design}
\end{figure}

\begin{figure}[!t]
\centering
\includegraphics[width=\textwidth]{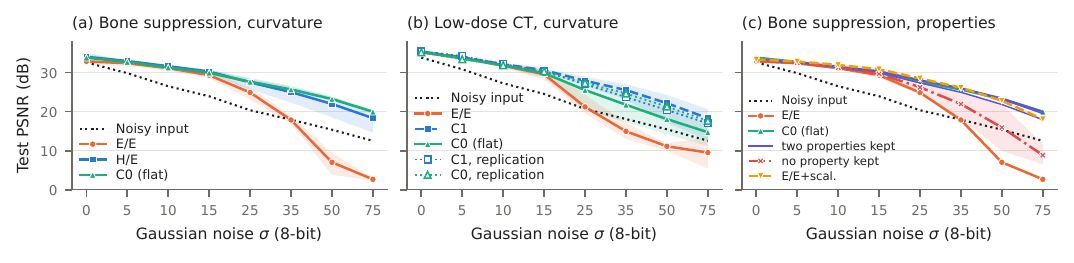}
\caption{Mean test PSNR under Gaussian noise (shading: range over seeds); dotted: noisy input.
(a)~Bone suppression: the flat network C0 follows H/E, whereas E/E falls below the noisy input from
$\sigma=35$ on. (b)~Low-dose CT: in the earlier runs, C0 lies between E/E and the retrained hyperbolic generator C1; in the paired replication (dotted, open markers), C0 and C1 coincide.
(c)~Bone suppression: variants of C0 that keep two of the three properties follow C0, the
variant that keeps none does not, and E/E with only the down-scaling (E/E+scal.) follows C0. First
three seeds per arm in (a) and (c); in (b), the three planned E/E seeds, all valid seeds of C0 and C1 from the earlier runs, and the five replication seeds of each.}
\label{fig:jsrt}
\end{figure}

\begin{table}[!t]
\caption{Arms and Results per Arm}\label{tab:glance}
\centering\scriptsize
\setlength{\tabcolsep}{5pt}
\resizebox{\textwidth}{!}{%
\begin{tabular}{@{}llcccccc@{}}
\toprule
\textbf{Arm} & \textbf{Configuration} & \textbf{Runs} & \textbf{Seeds} & \textbf{Collapsed} & \textbf{Degr.\ AUC (dB)} & \textbf{PSNR at $\sigma=75$} & \textbf{Clean PSNR}\\
\midrule
\multicolumn{8}{@{}l}{\emph{Bone suppression (JSRT)}; noisy input at $\sigma=75$: 12.5~dB; identity map: 32.58~dB}\\
E/E & Euclidean generator & P, A & 7 of 8$^a$ & 6/7 & 9.71 & 6.1 & 32.97\\
H/E & hyperbolic generator & P & 3 & 0/3 & 6.12 & 18.3 & 34.05\\
C1 & H/E retrained in reduced form, knob $R=1$ & F, A & 7 of 8 & 1/7 & 7.05 & 15.9 & 34.53\\
C0 & flat network, knob $R=0$ & F, A & 8 & 0/8 & 5.52 & 19.7 & 33.84\\
E/E+scal. & E/E with the feature down-scaling of C0 & A & 5 & 0/5 & 5.29 & 16.9 & 33.31\\
E/E (std.) & standard U-Net: affine normalization, residual output, tuned rate & A & 5 & 0/5 & 11.89 & 12.7 & 34.95\\
E/E+aug & E/E trained with Gaussian noise & F, A & 8 & 0/8 & 1.77 & 23.5 & 33.74\\
C1+aug & C1 trained with Gaussian noise & A & 3 & 0/3 & 1.59 & 25.2 & 33.37\\
\midrule
\multicolumn{8}{@{}l}{\emph{Low-dose CT (LoDoPaB-CT)}; noisy input at $\sigma=75$: 12.6~dB; identity map: 33.84~dB}\\
E/E & Euclidean generator & P, A & 8 & 4/8 & 11.85 & 11.1 & 34.83\\
H/E & hyperbolic generator & P & 3 & 0/3 & 7.59 & 16.3 & 35.45\\
C1 & H/E retrained in reduced form, knob $R=1$ & A & 5 of 6 & 0/5 & 6.94 & 18.3 & 35.39\\
C0 & flat network, knob $R=0$ & A & 5 & 1/5 & 8.82 & 14.7 & 35.37\\
C1 (repl.) & C1, paired replication on new seeds & R & 5 & 0/5 & 7.73 & 17.0 & 35.46\\
C0 (repl.) & C0, paired replication on new seeds & R & 5 & 0/5 & 7.30 & 17.6 & 35.21\\
\bottomrule
\end{tabular}}\\[3pt]
\parbox{\textwidth}{\scriptsize Means over valid seeds; PSNR in dB. Seeds: ``$N$ of $M$'' is $N$ valid of $M$ trained seeds; a single number means that all are valid. Collapsed: collapsed of valid seeds (both defined in Section~\ref{sec:tasks}). Degr.\ AUC: roughly the PSNR lost to noise, averaged over the levels; smaller is more robust. Runs: P, planned 28-model comparison; F, follow-up runs fixed before any follow-up result; A, follow-up runs added after interim results; R, paired replication fixed before its runs (Section~\ref{sec:stats}). E/E, H/E and the E/E variants use the original trainer, the C arms the reduced-form trainer. $^a$One added seed is invalid. The seven counted include one seed of the planned comparison that lies below the identity map and collapsed; it is kept because that comparison had no validity rule. Without it, five of six collapsed. Property variants: Table~\ref{tab:factorial}; further knob settings, controls and DIV2K: Supplementary Table~\supptab{supp-arms}.}
\end{table}

\subsection{Trainers and Arms}\label{sec:arms}

Table~\ref{tab:glance} lists the main arms, and Fig.~\ref{fig:design} shows how they relate.

\emph{Two trainers.} The \emph{original trainer} of the 28-model comparison forms the $9C$-dimensional hyperbolic patch of every pixel explicitly and takes about 33~h per run for the hyperbolic generator. The \emph{reduced-form trainer} trains $F_R$ in reduced form with the same data pipeline, losses, optimizer, discriminator, update budget, moving average and evaluator. At $R=1$ the two agreed in the forward pass and in all parameter gradients within limits fixed in advance (largest errors $6.3\times10^{-9}$ and $8.7\times10^{-8}$; Supplementary Section~\suppref{parity}). C0 and C1 are the knob at $R=0$ and $R=1$ in the reduced-form trainer. C1 is thus H/E in the reduced-form trainer: C0 versus C1 changes only the knob, and C1 versus H/E checks that trainer.

\emph{Property variants.} C0 keeps all three properties. Seven variants keep a subset and are named by what they keep (Section~\ref{sec:res-ingredients}). Without the bias tie, each tied bias $-2\norm{z_k}r_k$ is replaced by an independent trainable bias of the same initial value. Without the down-scaling, the input scale and the post-normalization factor are 1. Without the calibration, training starts from the uncalibrated Kaiming draw of the same seed. The variant that keeps none still has the constant factors of Proposition~\ref{prop:flat} on the kernels and the skip features, so it is not identical to E/E.

\emph{Euclidean arms.} E/E+scal.\ adds only the feature down-scaling of C0 to E/E. E/E (std.) is a standard U-Net: E/E with affine layer normalization, a residual output (the generator returns its input plus a correction) and a learning rate tuned on a validation split of the training set. Two controls train E/E with the $L_1$ loss alone (C0 is trained this way too) and with affine layer normalization with a learnable per-channel scale and shift, E/E (aff.). The augmented arms, E/E+aug and C1+aug, are trained with the Gaussian noise of the DIV2K models ($\sigma\le25$).

\subsection{Measure, Intervals and Decision Rules}\label{sec:stats}

\emph{Measure.} The primary measure is the degradation AUC of Section~\ref{sec:tasks}, with the noise levels equally spaced by index; clean PSNR and collapse are secondary. The written plan had weighted strong noise more (levels placed at $\sigma/75$). The evaluator, fixed before testing, did not; Section~\ref{sec:res-curv} checks this deviation.

\emph{Intervals.} Differences average over all seed--unit combinations. Intervals are percentiles of 10{,}000 crossed-bootstrap replicates that resample training seeds and test units jointly, paired where the arms share seeds. The rules were written for this interval, so it decides each verdict. With three seeds, however, it sees only ten distinct seed sets. We therefore also report a wider, seed-level random-effects interval and state a conclusion without qualification only where the two agree.

\emph{Decision rules} (Table~\ref{tab:rules}). The margin $\delta$ is half of the hyperbolic advantage: 1.9~dB on bone suppression and 2.0~dB on low-dose CT. It is thus taken from the planned comparison, on the same test sets, and was fixed before the follow-up runs; the retained verdicts of C0 on bone suppression also hold at a stricter margin of 1.10~dB (Section~\ref{sec:res-curv}). An arm is \emph{retained} against its reference if it loses less than $\delta$, that is, if it keeps more than half of the advantage, and no seed collapses. For the flat network, this asks whether curvature is needed; for a property variant, whether the properties it lacks are. Contrasts without a rule are descriptive.

\emph{Design of the follow-up.} Every rule was written down before the runs it reads. The first follow-up runs (F in Table~\ref{tab:glance}: the first seeds of C0, C1 and E/E+aug on bone suppression, and C0 on DIV2K) were planned before any follow-up result was known. All other runs, among them every low-dose CT run of C0 and C1, every property variant and the Euclidean arms of Section~\ref{sec:res-euclid}, were added after interim results on the same test sets (A). For this reason, two replications on five new seeds per arm were run last (R), with arms, rules and analysis fixed before the runs. On low-dose CT, C0 was retained against C1 (Section~\ref{sec:res-curv}). On bone suppression, the collapse pattern recurred: C0 and C1 did not collapse in any seed, E/E collapsed in three of its four valid seeds, and E/E+scal.\ in none of its three. With five seeds per arm, the stricter rules fixed for this replication were not met; no earlier finding was contradicted (Supplementary Tables~\supptab{supp-arms}, \supptab{supp-seeds-jsrt-a7} and~\supptab{supp-comparisons}). Both replications reuse the test sets of the earlier runs, because no unused test data exist.

\section{Results}\label{sec:results}

\begin{table}[!t]
\caption{Decision Rules}\label{tab:rules}
\centering\scriptsize
\setlength{\tabcolsep}{3pt}
\begin{tabular}{@{}l>{\raggedright\arraybackslash}p{0.44\columnwidth}>{\raggedright\arraybackslash}p{0.34\columnwidth}@{}}
\toprule
\textbf{Verdict} & \textbf{95\% bootstrap interval of the contrast} & \textbf{Used for}\\
\midrule
\emph{retained} & lower bound above $-\delta$, and no seed of the tested arm in the contrast collapses & C0 vs H/E or C1; property variants vs C0\\
\emph{lost} & upper bound below $-\delta$, or at least two seeds of the tested arm in the contrast collapse & same contrasts\\
\emph{undecided} & neither of the two above & same contrasts\\
\emph{equivalent} & within $\pm\delta$, and no seed in the contrast collapses & C1 vs H/E; C1+aug vs E/E+aug\\
\emph{robust} & above $+\delta$, and no seed of the tested arm in the contrast collapses & E/E+scal.\ vs E/E\\
\bottomrule
\end{tabular}\\[3pt]
\parbox{\columnwidth}{\scriptsize Contrast: degradation AUC of an arm against its reference; positive values favor the arm. $\delta$: half of the hyperbolic advantage, 1.9~dB on bone suppression and 2.0~dB on low-dose CT. Contrasts without a rule are descriptive (``--'').}
\end{table}

\begin{table}[!t]
\caption{Key Comparisons}\label{tab:keycomp}
\centering\scriptsize
\setlength{\tabcolsep}{2pt}
\begin{tabular}{@{}lccccl@{}}
\toprule
\textbf{Contrast X vs Y} & \textbf{$n$} & \begin{tabular}[b]{@{}c@{}}\textbf{Est.}\\\textbf{(dB)}\end{tabular} & \begin{tabular}[b]{@{}c@{}}\textbf{Bootstrap}\\\textbf{95\%}\end{tabular} & \begin{tabular}[b]{@{}c@{}}\textbf{Random}\\\textbf{effects 95\%}\end{tabular} & \textbf{Verdict}\\
\midrule
\multicolumn{6}{@{}l}{\emph{Curvature, bone suppression}}\\
C0 vs H/E$^{\dagger}$ & 3 & +0.48 & [0.07, 1.19] & [$-$1.09, 2.05] & retained\\
C0 vs C1 & 7 & +1.40 & [0.33, 2.52] & [$-$0.09, 2.88] & retained\\
C1 vs H/E & 3 & +0.27 & [$-$0.11, 0.61] & [$-$0.64, 1.18] & equivalent\\
\midrule
\multicolumn{6}{@{}l}{\emph{Curvature, low-dose CT}}\\
C0 vs H/E & 3 & $-$1.48 & [$-$3.34, 0.08] & [$-$5.81, 2.84] & undecided\\
C0 vs C1 (earlier) & 5+5 & $-$1.88 & [$-$3.26, $-$0.56] & [$-$3.67, $-$0.09] & C1 more robust$^a$\\
C0 vs C1 (repl.)$^{\dagger}$ & 5 & +0.43 & [$-$0.28, 1.34] & [$-$0.86, 1.72] & retained\\
\midrule
\multicolumn{6}{@{}l}{\emph{Euclidean generators, bone suppression}}\\
C0 vs E/E & 7 & +4.12 & [3.57, 4.65] & [3.42, 4.81] & --\\
E/E+scal.\ vs E/E & 5 & +4.34 & [3.39, 5.34] & [2.81, 5.88] & robust\\
E/E+scal.\ vs C0 & 5 & +0.33 & [$-$0.60, 1.43] & [$-$1.30, 1.96] & --\\
E/E (std.) vs C0 & 5 & $-$6.28 & [$-$7.29, $-$5.28] & [$-$7.69, $-$4.87] & --\\
\midrule
\multicolumn{6}{@{}l}{\emph{Controls, bone suppression}}\\
C0 vs E/E, $L_1$ only & 3 & +1.47 & [0.64, 2.63] & [$-$1.18, 4.11] & --$^b$\\
E/E (aff.) vs C0 & 3 & $-$4.59 & [$-$5.23, $-$3.81] & [$-$6.37, $-$2.81] & --$^b$\\
C1+aug vs E/E+aug & 3 & +0.08 & [$-$0.33, 0.52] & [$-$1.01, 1.18] & equivalent\\
\bottomrule
\end{tabular}\\[3pt]
\parbox{\columnwidth}{\scriptsize ``X vs Y'': degradation AUC of Y minus that of X; positive values favor X (X degraded less). $n$: seeds per arm, those shared for a paired contrast and X+Y for an unpaired one. Verdicts: Table~\ref{tab:rules}, read on the bootstrap interval; the random-effects interval is the wider seed-level one. $^{\dagger}$The contrast on which each task's curvature conclusion rests. $^a$Rule: interval below zero; unpaired runs added after interim results, not confirmed by the paired replication in the next row. $^b$All three Euclidean seeds collapsed.}
\end{table}

Table~\ref{tab:glance} gives the results per arm,
Table~\ref{tab:keycomp} the key contrasts and Table~\ref{tab:factorial} the property variants; every
contrast is in Supplementary Table~\supptab{supp-comparisons}.

\subsection{Does Removing Curvature Remove the Robustness?}\label{sec:res-curv}

\emph{On bone suppression, no} (Fig.~\ref{fig:jsrt}(a)). On the three seeds it shares with the hyperbolic generator H/E, the flat network C0 degraded 0.48~dB \emph{less} (95\% interval 0.07 to 1.19~dB), and none of its eight seeds collapsed: the robustness was retained. The change of trainer does not explain this: C1 was equivalent to H/E, and C0 was retained against C1 as well (seven seed pairs); C1 itself collapsed in one of its seven valid seeds. Curvature is thus not necessary for the robustness of this generator on bone suppression. These data do not show C0 to be \emph{more} robust than H/E (the seed-level interval includes zero), nor its clean PSNR to match that of H/E.

\emph{On low-dose CT, no} (Fig.~\ref{fig:jsrt}(b); Table~\ref{tab:keycomp}). In a paired replication on five new seeds, with its rule and analysis fixed before its runs, C0 degraded 0.43~dB \emph{less} than C1 (95\% interval $-0.28$ to 1.34~dB), and no seed of either arm collapsed: the robustness was retained against C1, the hyperbolic generator in the same trainer. The replication did not confirm an earlier comparison, unpaired and added after interim results, in which C0 had degraded 1.88~dB \emph{more} than C1 (95\% interval 0.56 to 3.26~dB) and one of the five flat seeds had collapsed, against none of the eight hyperbolic seeds (three of H/E, five of C1; Supplementary Table~\supptab{supp-seeds-lodopab}). Over both sets of runs, C0 collapsed in one of ten seeds on low-dose CT. The replication uses the same test set as the earlier runs (Section~\ref{sec:stats}). On DIV2K, trained with noise, no arm collapsed.

\emph{The earlier CT comparisons.} Against H/E in the original trainer, the comparison made first, C0 degraded 1.48~dB more on three seeds (95\% interval $-0.08$ to 3.34~dB), which meets neither rule (Table~\ref{tab:keycomp}); the answer for low-dose CT therefore rests on the replication against C1. There was no dose--response on low-dose CT: half the knob ($R=0.5$) was already as robust as $R=1$, and $R=2$ added nothing (three seeds each), in line with the replication. Adjusted for each seed's clean PSNR, the interval of the earlier C0-versus-C1 contrast includes zero, as does that of the bone-suppression contrast (Supplementary Tables~\supptab{supp-arms} and~\supptab{supp-r2-key}).

\emph{Sensitivity} (Supplementary Tables~\supptab{supp-keycomp} and~\supptab{supp-sens-delta}). No curvature contrast on the two medical tasks changed sign when the noise levels were weighted as planned or when robustness was measured by the mean PSNR under noise; the only sign changes were in six secondary contrasts near zero (one in the bone-suppression replication) and in E/E (std.) versus E/E (Section~\ref{sec:res-euclid}). On bone suppression, both retained verdicts of C0 (against H/E and against C1) held at a stricter margin of 1.10~dB, half of the advantage's lower bound.

\begin{table}[!t]
\caption{The Three Properties: All Eight Combinations on Bone Suppression}\label{tab:factorial}
\centering\scriptsize
\setlength{\tabcolsep}{3pt}
\begin{tabular}{@{}lccccccl@{}}
\toprule
\textbf{Variant keeps} & \textbf{Tie} & \textbf{Scal.} & \textbf{Calib.} & \textbf{Seeds} & \textbf{Coll.} & \textbf{vs C0} & \textbf{Verdict}\\
\midrule
all three (C0) & \checkmark & \checkmark & \checkmark & 3 & 0/3 & -- & --\\
scal.+calib. & -- & \checkmark & \checkmark & 3 & 0/3 & +0.99 & retained$^a$\\
tie+calib. & \checkmark & -- & \checkmark & 2 of 3 & 0/2 & +0.16 & retained$^a$\\
tie+scal. & \checkmark & \checkmark & -- & 3 & 0/3 & +0.56 & retained$^a$\\
calib.\ only & -- & -- & \checkmark & 4 of 6 & 0/4 & $-$1.44 & undecided\\
scal.\ only & -- & \checkmark & -- & 3 & 0/3 & +1.16 & retained$^b$\\
tie only & \checkmark & -- & -- & 4 of 6 & 2/4 & $-$0.75 & lost\\
none & -- & -- & -- & 3 & 3/3 & $-$1.99 & lost$^c$\\
\bottomrule
\end{tabular}\\[3pt]
\parbox{\columnwidth}{\scriptsize \checkmark: property kept (tie: bias tie; scal.: feature down-scaling; calib.: calibrated initialization). Seeds: valid of trained; C0 with its first three seeds. Coll.: collapsed of valid. vs C0: degradation-AUC contrast with C0 in dB on shared seeds (positive: degraded less); intervals in Supplementary Table~\supptab{supp-keycomp}, variant codes in Supplementary Table~\supptab{supp-r2-factorial}. Verdicts: Table~\ref{tab:rules}. $^a$The random-effects interval extends below $-\delta$. $^b$At a lower PSNR at $\sigma=75$ than C0 (Section~\ref{sec:res-ingredients}). $^c$All three seeds collapsed.}
\end{table}

\subsection{Which Properties Prevent the Collapse?}\label{sec:res-ingredients}

\emph{The feature down-scaling or the calibrated initialization; the bias tie made no detectable difference to collapse} (Table~\ref{tab:factorial}; Fig.~\ref{fig:jsrt}(c)). Among the variants of C0, those with neither the down-scaling nor the calibration collapsed in 5 of 7 valid seeds, and those with at least one of them in 0 of 18. With the invalid seeds counted as well, the counts are 5 of 9 and 1 of 21; the one added collapse is a run that never trained. This pattern was read post hoc from two to four valid seeds per variant, and it has two exceptions. First, tested on new seeds as the rule ``collapse if and only if both properties are missing'', it did not hold in that strict form: two new seeds that kept only the bias tie did not collapse, while no new valid seed with either property collapsed. Second, outside these variants, a network with both properties collapsed once on each task (C1 on bone suppression, C0 on low-dose CT; Section~\ref{sec:res-curv}).

By the rule, no single property was necessary: each variant that lacks one property was retained against C0, although the seed-level interval does not exclude a loss of $\delta$. The down-scaling had the largest effect on the AUC. Kept alone, it prevented the collapse (0 of 3 seeds), at a lower clean PSNR and a lower PSNR at the strongest noise than C0. With all three properties removed, every seed collapsed again. This cost 1.99~dB on the AUC, less than half of the 4.32~dB between C0 and E/E on the same three seeds (Supplementary Tables~\supptab{supp-comparisons} and~\supptab{supp-r2-factorial}).

\subsection{Does the Down-Scaling Protect a Euclidean Generator?}\label{sec:res-euclid}

\emph{Yes, on bone suppression.} If the down-scaling is what protects the flat network, adding it alone to the plain Euclidean generator should protect that generator too. It did. E/E+scal.\ did not collapse in any of five seeds and degraded 4.34~dB less than E/E (95\% interval 3.39 to 5.34~dB), which meets the rule for \emph{robust}. Its AUC left no detectable gap to C0 (Table~\ref{tab:keycomp}), although its PSNR at the strongest noise was lower (16.9 against 19.7~dB; Table~\ref{tab:glance}). This is not the mirror image of Section~\ref{sec:res-ingredients}, where removing all three properties from the flat network brought back the collapse but less than half of its gap to E/E: the variant without any property still differs from E/E in ways not isolated here (among them the constant factors of Proposition~\ref{prop:flat} and the trainer). With the calibrated initialization alone, E/E did not collapse in its three valid seeds; two of its five seeds were invalid, so its rule is undecided (Supplementary Tables~\supptab{supp-euclid-seeds}--\supptab{supp-euclid-comp}). In the replication on five new seeds (Section~\ref{sec:stats}), E/E+scal.\ collapsed in none of its three valid seeds and E/E in three of four, but its gain over E/E, 2.34~dB on three shared seeds (95\% interval $-0.62$ to 4.11~dB), did not meet the rule for \emph{robust} (Supplementary Table~\supptab{supp-comparisons}).

\emph{A standard tuned U-Net avoids the collapse but removes little noise} (E/E (std.); Tables~\ref{tab:glance} and~\ref{tab:keycomp}). Because E/E is a matched control that fits clean images barely better than the identity map, we also trained the standard U-Net E/E (std.). It did not collapse in any of five seeds and fit clean images better than any other Euclidean arm. Yet it was far less robust than C0, by 6.28~dB on the AUC: at $\sigma=75$ its output stayed just above the noisy input (12.7 against 12.5~dB). Its residual path thus avoids the collapse but removes little of the strong noise (its tuned learning rate also differs). For a residual generator, avoiding the collapse is close to built in: when its correction vanishes under strong noise, the output approaches the input, which is the threshold of the collapse criterion. Its AUC even exceeds that of E/E, because a better clean fit has more to lose (Section~\ref{sec:tasks}); in absolute PSNR at $\sigma=75$ it lies above E/E.

\subsection{Controls}\label{sec:res-aug}\label{sec:res-l1}

\emph{Noise augmentation is the stronger route when the noise type is known.} Trained with Gaussian noise, the Euclidean generator (E/E+aug) collapsed in none of its eight seeds and lost only 1.77~dB on the AUC, against 5.29~dB with the down-scaling (arm means, Table~\ref{tab:glance}). With augmentation in both, the hyperbolic design, curvature and parameterization together, added nothing detectable (equivalent; Table~\ref{tab:keycomp}).

\emph{The Euclidean collapse needs neither the adversarial loss nor the non-affine normalization.} Trained on the $L_1$ loss alone, E/E still collapsed in all three seeds and C0 in none, although the AUC gap between them shrank from 4.32 to 1.47~dB. With affine layer normalization, E/E still collapsed in all three seeds and degraded 4.59~dB more than C0.

\emph{Other corruptions} (Supplementary Tables~\supptab{supp-sens-secondary-arms} and~\supptab{supp-sens-bone}). Poisson noise reproduced the pattern: E/E fell below the noisy input in all seeds on both medical tasks, and on bone suppression no variant with at least two of the three properties did. Brightness and contrast shifts did not: under them, H/E and C0 degraded 0.45 to 0.97~dB \emph{more} than E/E on bone suppression, although the seed-level intervals include zero. In point estimates, the augmented Euclidean generator degraded no more than H/E under Poisson noise, speckle, or brightness and contrast changes. Robustness has a limit, however: at the strongest Gaussian noise, the error of the robust networks in the bone regions was about twice the bone signal to be removed: far below the noisy input, but no longer bone suppression. 

\section{Discussion}\label{sec:discussion}

\subsection{The Earlier CT Difference}\label{sec:disc-when}

Post hoc diagnostics of the earlier low-dose CT runs showed the flat network passing more of the added noise to its output than C1 at $\sigma=35$, although none survives a correction for multiplicity (Supplementary Section~\suppref{mechanism}). The paired replication did not confirm a difference between C0 and C1, so we do not read these diagnostics as a mechanism: with five seeds per arm, the earlier difference is compatible with seed-to-seed variation, including the one collapsed flat seed. 

\subsection{Practical Guidance}\label{sec:disc-practice}

For bone suppression, the evidence supports two routes to robustness, both at the training cost of the Euclidean generator (about 2.5~h per run). They are not equal. Where the noise type is known, Gaussian-noise augmentation ($\sigma\le25$, below the strongest test levels) is the stronger one: it removed the collapse, lost 1.77~dB on the AUC against 5.29~dB for the down-scaling (Table~\ref{tab:glance}), and held under the other corruptions tested (point estimates). The down-scaling needs no noise in training: multiply the input by 0.1 and every layer-normalized feature map with $C$ channels by $1/(\sqrt{0.1}\sqrt{C})$. Added alone to the Euclidean generator, it removed the collapse and left no detectable gap to the flat network on the AUC, at a lower PSNR at the strongest noise (Section~\ref{sec:res-euclid}). The calibrated initialization has a cost: among the first 115 runs, 12 of the 74 that used it \emph{stalled} at their start (an $L_1$ loss of at least 0.1 with a generator gradient norm below 10 at a logged update after the first within the 5{,}000-update warm-up), two of them permanently. None of the 15 Kaiming-initialized flat-network runs and none of the 23 Euclidean runs with free biases stalled, and of the five later Euclidean runs with this initialization, one did not train and one fit clean images below the identity map (Supplementary Tables~\supptab{supp-euclid-seeds} and~\supptab{supp-stuck}). Where curvature is wanted, the reduced form trained the hyperbolic generator 7.6 times faster than the original trainer on bone suppression (4.4~h instead of 33.4--33.5~h per run, logged).

\subsection{Implications for Hyperbolic Networks}

The flat network and the Euclidean generator represent the same functions, yet on bone suppression, without augmentation, the Euclidean generator collapsed and the flat network did not. The difference therefore lies in training, not in the function class, and adding only the down-scaling to the Euclidean generator removed the collapse. Why the down-scaling helps is untested. One candidate is the effective step: under a non-affine normalization, rescaling all kernels and biases of a layer by one factor changes their effective step but not the function (up to $\epsilon$)\cite{hoffer2018norm,arora2019autorate}. Another is the optimizer: under Adam, the down-scaling speeds up the biases relative to the kernels and, at the first layer, brings $\epsilon$ into play. For tangent-normalized HNN++ networks, a hyperbolic layer thus brings an implicit bias that a Euclidean network can adopt, and a hyperbolic-versus-Euclidean comparison measures it together with the geometry (Supplementary Section~\suppref{bias}).

\subsection{Scope}\label{sec:scope}

The evidence covers one hyperbolic generator family and its matched Euclidean control on two medical tasks, bone suppression and low-dose CT (one split each), and a natural-image control (DIV2K). A fourth task, knee MRI reconstruction (fastMRI), was part of the planned comparison, where both generators mostly collapsed, but not of the follow-up.

All Euclidean generators here, including the one standard tuned U-Net (tested on bone suppression only), normalize the channels at each pixel (layer normalization); U-Nets with batch, instance or no normalization were not tested, so the collapse and its remedy are shown for this design. The knob ranged from $R=0$ to $R=2$, robustness was measured by PSNR under image-domain corruptions, and each arm had two to eight valid seeds. Section~\ref{sec:stats} gives the design of the follow-up; both replications use the test sets of the earlier runs, so their results remain to be confirmed on independent data.

\section{Conclusion}\label{sec:conclusion}

An exact knob separates the curvature of a hyperbolic network from the parameterization and initialization that come with it. On chest-radiograph bone suppression, it shows that the noise robustness of a hyperbolic U-Net generator does not need curvature: the flat network stayed within the margin of the hyperbolic generator and never collapsed. There, the robustness comes from how the network is parameterized and initialized: the feature down-scaling alone removed the collapse of a Euclidean generator and left no detectable gap to the flat network on the primary measure, at a lower PSNR under the strongest noise and at the Euclidean training cost. Gaussian-noise augmentation protected more; a standard tuned Euclidean U-Net avoided the collapse but was far less robust. On low-dose CT, an earlier unpaired comparison had favored curvature (1.88~dB), but a paired replication on new seeds, with its rule fixed in advance, did not confirm it: the flat network was retained there as well (0.43~dB less PSNR lost to noise, 95\% interval $-0.28$ to 1.34~dB), and neither network collapsed.

An independent low-dose CT dataset with projection-domain dose simulation can test whether the replication's result holds beyond this test set. The same knob can be built for other layer types, such as hyperbolic batch normalization, which would extend the test to segmentation and classification networks and to published hyperbolic U-Nets\cite{mishra2026}; the down-scaling remains to be tested on low-dose CT and in other architectures.

\section*{Data and Code Availability}
All datasets are public (JSRT\cite{shiraishi2000jsrt,bmemit2013bsejsrt}, LoDoPaB-CT\cite{leuschner2021lodopab}, fastMRI\cite{knoll2020fastmri}, DIV2K\cite{agustsson2017div2k}) and de-identified; no new data were collected. Code, protocol records and per-run evaluation outputs are available at \url{https://github.com/lowoncuties/HypFlatGAN}.

\section*{Acknowledgments}
This work was supported by the Center for Artificial Intelligence and Quantum Computing in System Brain Research (CLARA) (101136607-02), the project ``Research Platform for Digital Transformation and Society 5.0'' (CZ.02.01.01/00/23\_021/0012599), and the Internal Grant Agency of VSB-TUO, project ``Processing and Advanced Analysis of Biomedical Data XI'' (SP2026/008).

\section*{Declaration of Interests}
The authors declare no competing interests.

\section*{Declaration of Generative AI and AI-Assisted Technologies in the Manuscript Preparation Process}
The authors are non-native speakers of English. They used ChatGPT (GPT-6, OpenAI) to help write and polish the English prose from their own drafts, notes and results, and for formatting. All scientific content, including the research questions, methods, derivations, experiments, analyses and conclusions, is the authors' own. The authors reviewed and edited all text and take full responsibility for the content of this article.


\begin{thebibliography}{10}
\providecommand{\url}[1]{#1}
\csname url@samestyle\endcsname
\providecommand{\newblock}{\relax}
\providecommand{\bibinfo}[2]{#2}
\providecommand{\BIBentrySTDinterwordspacing}{\spaceskip=0pt\relax}
\providecommand{\BIBentryALTinterwordstretchfactor}{4}
\providecommand{\BIBentryALTinterwordspacing}{\spaceskip=\fontdimen2\font plus
\BIBentryALTinterwordstretchfactor\fontdimen3\font minus
  \fontdimen4\font\relax}
\providecommand{\BIBforeignlanguage}[2]{{%
\expandafter\ifx\csname l@#1\endcsname\relax
\typeout{** WARNING: IEEEtran.bst: No hyphenation pattern has been}%
\typeout{** loaded for the language `#1'. Using the pattern for}%
\typeout{** the default language instead.}%
\else
\language=\csname l@#1\endcsname
\fi
#2}}
\providecommand{\BIBdecl}{\relax}
\BIBdecl


\bibitem{nickel2017}
M.~Nickel and D.~Kiela, ``{Poincar\'e} embeddings for learning hierarchical representations,'' in \emph{Adv. Neural Inf. Process. Syst.}, vol.~30, 2017.

\bibitem{ganea2018}
O.-E. Ganea, G.~B{\'e}cigneul, and T.~Hofmann, ``Hyperbolic neural networks,'' in \emph{Adv. Neural Inf. Process. Syst.}, vol.~31, 2018.

\bibitem{khrulkov2020}
V.~Khrulkov, L.~Mirvakhabova, E.~Ustinova, I.~Oseledets, and V.~Lempitsky, ``Hyperbolic image embeddings,'' in \emph{Proc. IEEE/CVF Conf. Comput. Vis. Pattern Recognit. (CVPR)}, 2020, pp.~6417--6427, doi: 10.1109/CVPR42600.2020.00645.

\bibitem{peng2022}
W.~Peng, T.~Varanka, A.~Mostafa, H.~Shi, and G.~Zhao, ``Hyperbolic deep neural networks: A survey,'' \emph{IEEE Trans. Pattern Anal. Mach. Intell.}, vol.~44, no.~12, pp.~10\,023--10\,044, 2022, doi: 10.1109/TPAMI.2021.3136921.

\bibitem{mettes2024}
P.~Mettes, M.~Ghadimi~Atigh, M.~Keller-Ressel, J.~Gu, and S.~Yeung, ``Hyperbolic deep learning in computer vision: A survey,'' \emph{Int. J. Comput. Vis.}, vol.~132, no.~9, pp.~3484--3508, 2024, doi: 10.1007/s11263-024-02043-5.

\bibitem{shimizu2021}
R.~Shimizu, Y.~Mukuta, and T.~Harada, ``Hyperbolic neural networks++,'' in \emph{Proc. Int. Conf. Learn. Represent. (ICLR)}, 2021.

\bibitem{vanspengler2023}
M.~van Spengler, E.~Berkhout, and P.~Mettes, ``Poincar\'{e} {ResNet},'' in \emph{Proc. IEEE/CVF Int. Conf. Comput. Vis. (ICCV)}, 2023, pp.~5396--5405, doi: 10.1109/ICCV51070.2023.00499.

\bibitem{bdeir2024}
A.~Bdeir, K.~Schwethelm, and N.~Landwehr, ``Fully hyperbolic convolutional neural networks for computer vision,'' in \emph{Proc. Int. Conf. Learn. Represent. (ICLR)}, 2024.

\bibitem{mishra2026}
S.~S. Mishra, M.~van Spengler, E.~Berkhout, and P.~Mettes, ``Hyperbolic {U-Net} for robust medical image segmentation,'' in \emph{Proc. 9th Int. Conf. Med. Imag. Deep Learn. (MIDL)}, vol.~315.\hskip 1em plus 0.5em minus 0.4em\relax PMLR, 2026, pp.~1217--1251.

\bibitem{moreira2024}
G.~Moreira, M.~Marques, J.~P. Costeira, and A.~Hauptmann, ``Hyperbolic vs {Euclidean} embeddings in few-shot learning: Two sides of the same coin,'' in \emph{Proc. IEEE/CVF Winter Conf. Appl. Comput. Vis. (WACV)}, 2024, pp. 2071--2079, doi: 10.1109/WACV57701.2024.00208.

\bibitem{lucic2018}
M.~Lucic, K.~Kurach, M.~Michalski, S.~Gelly, and O.~Bousquet, ``Are {GANs} created equal? {A} large-scale study,'' in \emph{Adv. Neural Inf. Process. Syst.}, vol.~31, 2018.

\bibitem{jochymek2026expoconv}
L.~Jochymek, M.~Va{\v{s}}inkov{\'a}, and P.~Gajdo{\v{s}}, ``Efficient {Poincar\'e} convolutions through patch-statistics factorization,'' 2026, arXiv:2611.18125.

\bibitem{atigh2022}
M.~G. Atigh, J.~Schoep, E.~Acar, N.~van Noord, and P.~Mettes, ``Hyperbolic image segmentation,'' in \emph{Proc. IEEE/CVF Conf. Comput. Vis. Pattern Recognit. (CVPR)}, 2022, pp. 4443--4452, doi: 10.1109/CVPR52688.2022.00441.

\bibitem{mathieu2019}
E.~Mathieu, C.~Le~Lan, C.~J. Maddison, R.~Tomioka, and Y.~W. Teh, ``Continuous hierarchical representations with {Poincar\'{e}} variational auto-encoders,'' in \emph{Adv. Neural Inf. Process. Syst.}, vol.~32, 2019.

\bibitem{lazcano2021}
D.~Lazcano, N.~Fredes~Franco, and W.~Creixell, ``{HGAN}: Hyperbolic generative adversarial network,'' \emph{IEEE Access}, vol.~9, pp. 96\,309--96\,320, 2021, doi: 10.1109/ACCESS.2021.3094723.

\bibitem{qu2024}
E.~Qu and D.~Zou, ``Autoencoding hyperbolic representation for adversarial generation,'' \emph{Trans. Mach. Learn. Res.}, 2024. [Online]. Available: \url{https://openreview.net/forum?id=NQi9U0YLW3}

\bibitem{wei2024}
J.~Wei, Q.~Wang, and Z.~Zhao, ``Generative adversarial network based on {Poincar\'{e}} distance similarity constraint: Focusing on overfitting problem caused by finite training data,'' \emph{Appl. Soft Comput.}, vol. 151, p. 111147, 2024, doi: 10.1016/j.asoc.2023.111147.

\bibitem{chen2024}
R.~Chen, T.~Guo, Y.~Mu, and L.~Shen, ``Learning compact hyperbolic representations of latent space for old photo restoration,'' \emph{IEEE Trans. Image Process.}, vol.~33, pp. 3578--3589, 2024, doi: 10.1109/TIP.2024.3404593.

\bibitem{katsman2025shedding}
I.~Katsman and A.~Gilbert, ``Shedding light on problems with hyperbolic graph learning,'' \emph{Trans. Mach. Learn. Res.}, 2025. [Online]. Available: \url{https://openreview.net/forum?id=rKAkp1f3R7}

\bibitem{aliakbarisani2026hypbench}
R.~Aliakbarisani, R.~Jankowski, M.~{\'A}. Serrano, and M.~Bogu{\~n}{\'a}, ``{HypBench}: Hyperbolic benchmark for graph neural network performance,'' \emph{IEEE Trans. Neural Netw. Learn. Syst.}, vol.~37, no.~11, pp. 5915--5928, 2026, doi: 10.1109/TNNLS.2026.3697597.

\bibitem{chou2024embedding}
J.~C.-C. Chou and N.~Alam, ``Embedding geometries of contrastive language-image pre-training,'' 2024, arXiv:2409.13079.

\bibitem{kim2026geometry}
J.~Kim, E.~Kim, and D.~Jang, ``Is the geometry doing the work? {A}n operating-point audit of hierarchy in hyperbolic vision-language models,'' \emph{Trans. Mach. Learn. Res.}, 2026. [Online]. Available: \url{https://openreview.net/forum?id=Rj5ewBz62j}

\bibitem{byrman2026hyperbolic}
F.~Byrman, P.~Das, S.~Verdenius, and P.~Mettes, ``How hyperbolic are hyperbolic vision-language models?'' in \emph{Proc. NeurIPS Workshop Symmetry Geometry Neural Represent. (NeurReps)}, PMLR, 2026, arXiv:2611.13384.

\bibitem{guo2022clipped}
Y.~Guo, X.~Wang, Y.~Chen, and S.~X. Yu, ``Clipped hyperbolic classifiers are super-hyperbolic classifiers,'' in \emph{Proc. IEEE/CVF Conf. Comput. Vis. Pattern Recognit. ({CVPR})}, 2022, pp. 1--10, doi: 10.1109/CVPR52688.2022.00010.

\bibitem{klein2026hyperpp}
T.~Klein \emph{et~al.}, ``Understanding and improving hyperbolic deep reinforcement learning,'' in \emph{Proc. Int. Conf. Learn. Represent. ({ICLR})}, 2026.

\bibitem{li2024lipschitz}
Y.~Li, Y.~Mao, Y.~Yang, and D.~Zou, ``Improving robustness of hyperbolic neural networks by {Lipschitz} analysis,'' in \emph{Proc. 30th ACM SIGKDD Conf. Knowl. Discov. Data Min. (KDD)}, 2024, pp. 1713--1724, doi: 10.1145/3637528.3671875.

\bibitem{bdeir2025robust}
A.~Bdeir, J.~Burchert, L.~Schmidt-Thieme, and N.~Landwehr, ``Robust hyperbolic learning with curvature-aware optimization,'' in \emph{Adv. Neural Inf. Process. Syst.}, vol.~38, 2025.

\bibitem{bachmann2020constant}
G.~Bachmann, G.~B{\'e}cigneul, and O.~Ganea, ``Constant curvature graph convolutional networks,'' in \emph{Proc. 37th Int. Conf. Mach. Learn. (ICML)}, vol.~119.\hskip 1em plus 0.5em minus 0.4em\relax PMLR, 2020, pp.~486--496. 

\bibitem{khatir2023pseudopoincare}
M.~Khatir, N.~Choudhary, S.~Choudhury, K.~Agarwal, and C.~K. Reddy, ``A unification framework for {E}uclidean and hyperbolic graph neural networks,'' in \emph{Proc. 32nd Int. Joint Conf. Artif. Intell. ({IJCAI})}, 2023, pp. 3875--3883, doi: 10.24963/ijcai.2023/431.

\bibitem{isola2017}
P.~Isola, J.-Y. Zhu, T.~Zhou, and A.~A. Efros, ``Image-to-image translation with conditional adversarial networks,'' in \emph{Proc. IEEE Conf. Comput. Vis. Pattern Recognit. (CVPR)}, 2017, pp. 5967--5976, doi: 10.1109/CVPR.2017.632.

\bibitem{kupyn2018}
O.~Kupyn, V.~Budzan, M.~Mykhailych, D.~Mishkin, and J.~Matas, ``{DeblurGAN}: Blind motion deblurring using conditional adversarial networks,'' in \emph{Proc. IEEE/CVF Conf. Comput. Vis. Pattern Recognit. (CVPR)}, 2018, pp. 8183--8192, doi: 10.1109/CVPR.2018.00854.

\bibitem{jochymek2026gan}
L.~Jochymek, M.~Va{\v{s}}inkov{\'a}, V.~Dole{\v{z}}{\'\i}, and P.~Gajdo{\v{s}}, ``{GAN}-based bone suppression using a combined loss function,'' \emph{Front. Artif. Intell.}, vol.~9, p. 1761336, 2026, doi: 10.3389/frai.2026.1761336.

\bibitem{mohan2020biasfree}
S.~Mohan, Z.~Kadkhodaie, E.~P. Simoncelli, and C.~Fernandez-Granda, ``Robust and interpretable blind image denoising via bias-free convolutional neural networks,'' in \emph{Proc. Int. Conf. Learn. Represent. ({ICLR})}, 2020. 

\bibitem{ronneberger2015}
O.~Ronneberger, P.~Fischer, and T.~Brox, ``{U-Net}: Convolutional networks for biomedical image segmentation,'' in \emph{Proc. Med. Image Comput. Comput.-Assist. Interv. (MICCAI)}, ser. Lecture Notes in Computer Science, vol. 9351, 2015, pp. 234--241, doi: 10.1007/978-3-319-24574-4\_28.

\bibitem{he2015rectifiers}
K.~He, X.~Zhang, S.~Ren, and J.~Sun, ``Delving deep into rectifiers: Surpassing human-level performance on {ImageNet} classification,'' in \emph{Proc. IEEE Int. Conf. Comput. Vis. (ICCV)}, 2015, pp. 1026--1034, doi: 10.1109/ICCV.2015.123.

\bibitem{lim2017geometric}
J.~H. Lim and J.~C. Ye, ``Geometric {GAN},'' 2017, arXiv:1705.02894.

\bibitem{miyato2018}
T.~Miyato, T.~Kataoka, M.~Koyama, and Y.~Yoshida, ``Spectral normalization for generative adversarial networks,'' in \emph{Proc. Int. Conf. Learn. Represent. (ICLR)}, 2018.

\bibitem{kingma2015adam}
D.~P. Kingma and J.~Ba, ``Adam: A method for stochastic optimization,'' in \emph{Proc. Int. Conf. Learn. Represent. (ICLR)}, 2015.

\bibitem{agustsson2017div2k}
E.~Agustsson and R.~Timofte, ``{NTIRE} 2017 challenge on single image super-resolution: Dataset and study,'' in \emph{Proc. IEEE Conf. Comput. Vis. Pattern Recognit. Workshops (CVPRW)}, 2017, pp. 1122--1131, doi: 10.1109/CVPRW.2017.150.

\bibitem{shiraishi2000jsrt}
J.~Shiraishi \emph{et~al.}, ``Development of a digital image database for chest radiographs with and without a lung nodule: Receiver operating characteristic analysis of radiologists' detection of pulmonary nodules,'' \emph{Amer. J. Roentgenol.}, vol. 174, no.~1, pp. 71--74, 2000, doi: 10.2214/ajr.174.1.1740071.

\bibitem{bmemit2013bsejsrt}
``Bone shadow eliminated images of the {JSRT} database,'' BME-MIT, 2013, version 1.0. Accessed: Nov. 23, 2026. [Online]. Available: \url{https://www.mit.bme.hu/en/news/2013-04-18/bone-shadow-eliminated-images-of-the-jsrt-database}

\bibitem{leuschner2021lodopab}
J.~Leuschner, M.~Schmidt, D.~Otero~Baguer, and P.~Maass, ``{LoDoPaB-CT}, a benchmark dataset for low-dose computed tomography reconstruction,'' \emph{Sci. Data}, vol.~8, no.~1, p. 109, 2021, doi: 10.1038/s41597-021-00893-z.

\bibitem{knoll2020fastmri}
F.~Knoll \emph{et~al.}, ``{fastMRI}: A publicly available raw k-space and {DICOM} dataset of knee images for accelerated {MR} image reconstruction using machine learning,'' \emph{Radiol. Artif. Intell.}, vol.~2, no.~1, p. e190007, 2020, doi: 10.1148/ryai.2020190007.

\bibitem{hoffer2018norm}
E.~Hoffer, R.~Banner, I.~Golan, and D.~Soudry, ``Norm matters: Efficient and accurate normalization schemes in deep networks,'' in \emph{Adv. Neural Inf. Process. Syst.}, vol.~31, 2018.

\bibitem{arora2019autorate}
S.~Arora, Z.~Li, and K.~Lyu, ``Theoretical analysis of auto rate-tuning by batch normalization,'' in \emph{Proc. Int. Conf. Learn. Represent. (ICLR)}, 2019.


\end{thebibliography}
\end{document}


\begin{center}
{\Large\bfseries Supplementary Material}\\[0.6em]
{\large for: Does Curvature Make a Hyperbolic GAN Generator Robust to Noise?}
\end{center}
\vspace{1em}

\noindent Equation, proposition and arm names follow the main text. Unless stated otherwise, each estimate is
followed by its 95\% crossed-bootstrap interval [brackets] and its 95\% crossed random-effects (RE) interval
(parentheses), and positive values favor the first-named arm (Section~\ref{supp:protocol}).

\section{Data, Arms and Training}\label{supp:comparison}

The study trained 178 generators: 28 in the original comparison, 87 in the follow-up study, 33 Euclidean
baselines, 10 in the paired replication on LoDoPaB-CT and 20 in the replication on JSRT (Section~\ref{supp:results}). Of these, 175 were evaluated on the test set (the three learning-rate
candidates only on validation images), 17 are invalid (Section~\ref{supp:protocol}) and 158 enter the analyses.

\subsection{Tasks and Data}

Table~\ref{tab:supp-data} lists the four tasks. Every split was made at the level of the source image, radiograph,
patient or acquisition volume before crops, slices or corruptions were derived; exact-hash and near-duplicate checks
found no duplicates across partitions. Images were stored losslessly with 8-bit precision and scaled to $[0,1]$. Test
data were not accessed during training or checkpoint diagnostics. While the analysis code was prepared, one status
summary of a completed DIV2K E/E evaluation was displayed; it contained no H/E result, and nothing was changed
afterwards.

\begin{table}[!htbp]
\caption{Tasks, Data and Independent Units}
\label{tab:supp-data}
\centering\footnotesize
\fit{\begin{tabular}{@{}llllll@{}}
\toprule
\textbf{Task} & \textbf{Condition $\rightarrow$ target} & \textbf{Training data} & \textbf{Test data} & \textbf{Unit} & \textbf{Seeds per arm}$^{\dagger}$\\
\midrule
DIV2K & noisy $\rightarrow$ clean natural image & 800 images & 100 images & image & 3\\
JSRT & radiograph $\rightarrow$ bone-suppressed radiograph & 191 radiographs & 50 radiographs & radiograph & 3\\
LoDoPaB-CT$^{\ast}$ & low-dose FBP $\rightarrow$ reference slice & 39{,}342 slices, 692 patients & 3{,}553 slices, 60 patients & patient & 3\\
fastMRI knee & $4\times$ undersampled $\rightarrow$ reference image & 15{,}562 slices, 436 volumes & 100 volumes & volume & 5\\
\bottomrule
\end{tabular}}
\par\smallskip\begin{minipage}{0.9\linewidth}\footnotesize FBP: filtered back-projection. $^{\ast}$Designated
exploratory in the analysis plan. $^{\dagger}$In the 28-model comparison; per-seed results: Tables~\ref{tab:supp-seeds-jsrt}--\ref{tab:supp-seeds-lodopab}.\end{minipage}
\end{table}

\emph{DIV2K}\cite{agustsson2017div2k}: blind Gaussian denoising; the training condition was the clean crop plus
Gaussian noise with a standard deviation drawn uniformly from $[0,25]$ (8-bit units), clipped to $[0,1]$; the 100
official validation images formed the test set.
\emph{JSRT}: the JSRT database\cite{shiraishi2000jsrt} with its bone-shadow-eliminated release\cite{bmemit2013bsejsrt},
241 co-registered radiographs (148 with a lung nodule), split once into 191 training and 50 test radiographs. The files
carry no patient identifiers, so the split is grouped by radiograph.
\emph{LoDoPaB-CT} v1.0.0\cite{leuschner2021lodopab,armato2011lidcidri}: simulated two-dimensional CT; conditions
are filtered back-projections (Hann filter, frequency scaling 0.641; ODL and ASTRA\cite{adler2017odl,vanaarle2016astra})
of the simulated low-dose sinograms. The official training and
validation partitions were combined for training; the official test partition (60 other patients) was the test set.
\emph{fastMRI knee}\cite{knoll2020fastmri}: emulated single-coil volumes of the coronal proton-density protocol (CORPD\_FBK). Of the
484 official training volumes, 436 were used for training and 48 for monitoring (not for checkpoint selection); the 100
official validation volumes formed the test set. Each slice was undersampled with a deterministic Cartesian mask
(acceleration 4, center fraction 0.08), reconstructed by a centered inverse FFT and cropped to $320\times320$. One
intensity scale, the 99.5th percentile of the training targets, was applied to condition and target.

\subsection{Arms}

Table~\ref{tab:supp-arms-def} defines every arm. In E/E and H/E, the first letter gives the geometry of the
generator (Euclidean or hyperbolic) and the second that of the discriminator, which is Euclidean in every arm.

\begin{table}[!htbp]
\caption{Arms}
\label{tab:supp-arms-def}
\centering\footnotesize
\begin{tabular}{@{}l>{\raggedright\arraybackslash}p{0.66\linewidth}l@{}}
\toprule
\textbf{Arm} & \textbf{Definition} & \textbf{Trainer}\\
\midrule
E/E & Euclidean U-Net generator: Kaiming initialization, zero initial biases, non-affine layer normalization, ReLU, average pooling, origin-aligned bilinear upsampling, sigmoid output & original\\
H/E & hyperbolic generator: HNN++ Poincar\'e-ball layers, curvature $c=0.1$, feature radius $m=1$, calibrated initialization & original\\
C1, C0.5, C2 & the hyperbolic generator in reduced form with the knob at $R=1$, 0.5 and 2 (curvature $0.1R^2$, radius $R$) & reduced-form\\
C0 & flat network, $R=0$: keeps the bias tie, the feature down-scaling and the calibrated initialization & reduced-form\\
A1, A2, A3 & C0 without the bias tie (A1), without the feature down-scaling (A2), without the calibrated initialization (A3) & reduced-form\\
A12, A13, A23 & C0 without two properties: keeps only the calibration (A12), only the down-scaling (A13), only the bias tie (A23) & reduced-form\\
A4 & C0 without any of the three properties & reduced-form\\
+aug & E/E or C1 trained with Gaussian-noise augmentation, $\sigma$ uniform in $[0,25]$ & as the arm\\
(L1) & E/E or C0 trained on the $L_1$ loss alone; the discriminator is never updated & as the arm\\
E/E (aff.) & E/E with affine layer normalization (learnable per-channel scale and shift, identity at initialization) & original\\
E/E (std.) & standard U-Net: E/E (aff.) with a global residual output (input plus head output, clipped to $[0,1]$; head initialized to zero) and a tuned learning rate (Table~\ref{tab:supp-lr}) & original\\
E/E+scal. & E/E with the feature down-scaling of C0: input multiplied by 0.1 and every normalized feature map with $C$ channels by $\min(1,1/(\sqrt{0.1}\sqrt{C}))$ & original\\
E/E+calib. & E/E with a calibrated initialization: each kernel is rescaled so that the mean squared per-pixel norm of the layer's output equals that of its input on the calibration batch of H/E & original\\
Zero-bias & E/E with every generator bias fixed at zero (Section~\ref{supp:biasfree}) & original\\
\bottomrule
\end{tabular}
\par\smallskip\begin{minipage}{0.95\linewidth}\footnotesize Removing the bias tie replaces each tied bias
$-2\lVert z_k\rVert r_k$ with a free bias of the same initial value; removing the down-scaling sets the input scale
and the post-normalization factor to 1; removing the calibration starts from the Kaiming draw of the same seed. The
down-scaling factors of E/E+scal.\ are 0.559, 0.395, 0.280 and 0.198 for $C=32$, 64, 128 and 256; the
scaled normalization equals the capped tangent normalization of the hyperbolic code for every width (maximum
difference 0.0). The calibration factor of E/E+calib.\ has a closed form, which a bisection reproduced (relative
difference below $5\times10^{-7}$).\end{minipage}
\end{table}

\subsection{Training and Evaluation}

Table~\ref{tab:supp-training} gives the settings shared by all arms. The generator has 4{,}896{,}449 parameters and
the discriminator 2{,}763{,}713. Within each task and seed, all arms received the same images in the same order, the
same crops and augmentation draws (random flips and quarter-turn rotations, applied to condition and target alike),
and the same discriminator, losses and update budget; arms that share a seed also share the initialization seed
(no mismatch in 502 logged batches per E/E--H/E pair). The follow-up arms reuse the data, splits, losses, update
budget and evaluation code of the original arms.
Logged wall-clock times of a JSRT run on one RTX A6000 were 33.4--33.5~h for H/E, 4.41--4.45~h for C1, 2.44--2.49~h
for C0, 2.42--2.45~h for A4 and 2.52--2.54~h for E/E.

\begin{table}[!htbp]
\caption{Training and Evaluation Settings Shared by All Arms}
\label{tab:supp-training}
\centering\footnotesize
\begin{tabular}{@{}l>{\raggedright\arraybackslash}p{0.78\linewidth}@{}}
\toprule
\textbf{Item} & \textbf{Setting}\\
\midrule
Generator & five-level U-Net, widths $(32,64,128,256,256)$, two $3\times3$ convolutions per level, sigmoid output (residual output in E/E (std.))\\
Discriminator & conditional PatchGAN\cite{isola2017}: $4\times4$ convolutions with 64, 128, 256 and 512 channels and strides 2, 2, 2 and 1, then a $4\times4$ score convolution; hinge loss\cite{lim2017geometric,miyato2018}; no spectral normalization or gradient penalty\\
Generator loss & adversarial term $+\,100\times L_1$ reconstruction error ($L_1$ only in the arms marked (L1))\\
Schedule & 5{,}000 reconstruction-only updates, then 95{,}000 adversarial updates\\
Optimizer & Adam\cite{kingma2015adam}, learning rate $2\times10^{-4}$ ($6\times10^{-5}$ in E/E (std.), Table~\ref{tab:supp-lr}), moment decay rates 0.5 and 0.999\\
Batch & eight $256\times256$ crops per update\\
Evaluated checkpoint & exponential moving average (EMA) of the generator weights (decay 0.999) after update 100{,}000, the only evaluated checkpoint\\
Precision and hardware & single precision, JAX\cite{jax2018}, one NVIDIA RTX A6000 per run\\
Inference & $256\times256$ tiles with 128-pixel overlap, combined by overlap-add\\
Primary corruption & additive Gaussian noise $\mathcal{N}(0,(\sigma/255)^2)$, $\sigma\in\{5,10,15,25,35,50,75\}$ (8-bit units); AUC levels at $j/7$\\
fastMRI corruption & Rician noise $\sqrt{(x+\zeta_1)^2+\zeta_2^2}$, $\zeta_1,\zeta_2\sim\mathcal{N}(0,(\sigma/255)^2)$, $\sigma\in\{5,10,15,25,35,50\}$; AUC levels at $\sigma/50$\\
Poisson noise & $\mathrm{Poisson}(\Lambda x)/\Lambda$, peak $\Lambda\in\{256,128,64,32,16,8\}$\\
Speckle noise & $x+x\,\zeta$, $\zeta\sim\mathcal{N}(0,\sigma_{\mathrm{sp}}^2)$, $\sigma_{\mathrm{sp}}\in\{0.02,0.05,0.10,0.20,0.30\}$\\
Brightness & $f\,x$; darkening $f\in\{0.80,0.65,0.50\}$, brightening $f\in\{1.20,1.35,1.50\}$\\
Contrast & $\bar x+f\,(x-\bar x)$, $\bar x$ the image mean; decrease $f\in\{0.80,0.65,0.50\}$, increase $f\in\{1.20,1.35,1.50\}$\\
Realizations & five per level of the noise corruptions and one per brightness or contrast level, from random seeds that depend on task, image and level but not on the arm\\
\bottomrule
\end{tabular}
\par\smallskip\begin{minipage}{0.9\linewidth}\footnotesize The corruptions act on the condition image $x\in[0,1]$, and
the result is clipped to $[0,1]$. The secondary corruptions (Poisson to contrast) were applied to all tasks except
fastMRI; their AUC places the $L$ levels at $j/L$, and ``strongest level'' means the last listed.\end{minipage}
\end{table}

\emph{Learning rate of the standard U-Net} (Table~\ref{tab:supp-lr}). Within each stratum of the JSRT training set,
the radiographs were sorted by identifier and shuffled with a fixed seed, and the first 20\% were held out: 38
validation and 153 training radiographs. Each candidate rate (generator and discriminator together) was trained with
one seed on the 153 radiographs for the full schedule and scored on clean validation images. The rule: highest mean
validation PSNR; candidates at or below the identity map excluded; differences below 0.05~dB are ties, broken in
favor of $\times1$, then of the smaller rate. The five main runs used the selected rate on all 191 radiographs. The
test set was not used.

\begin{table}[!htbp]
\caption{Learning-Rate Selection for the Standard U-Net, E/E (std.)}
\label{tab:supp-lr}
\centering
{\footnotesize
\begin{tabular}{@{}lccc@{}}
\toprule
\textbf{Candidate} & \textbf{Learning rate} & \textbf{Validation PSNR (dB)} & \textbf{Selected}\\
\midrule
$\times0.3$ of the E/E rate & $6\times10^{-5}$ & 34.97 & yes\\
$\times1$ of the E/E rate & $2\times10^{-4}$ & 34.31 & no\\
$\times3$ of the E/E rate & $6\times10^{-4}$ & 33.19 & no\\
\midrule
Identity map & -- & 32.46 & --\\
\bottomrule
\end{tabular}}
\end{table}

\subsection{Measures and Decision Rules of the 28-Model Comparison}

The primary metric was the peak signal-to-noise ratio, $\mathrm{PSNR}=10\log_{10}(1/\mathrm{MSE})$ on the $[0,1]$ scale, averaged over the five noise realizations of each level; slice metrics were averaged within patient or volume before statistical inference. For seed $\ell$ and unit $i$, the degradation at severity $\nu$ is $\Delta_{\ell,i}(\nu)=\mathrm{PSNR}_{\ell,i}(0)-\mathrm{PSNR}_{\ell,i}(\nu)$, and the degradation AUC (area under the curve) is its trapezoidal area over $\nu\in[0,1]$, where the $j$th of $L$ nonzero levels is placed at $\nu=j/L$ (for the Rician axis, $\nu=\sigma/50$). Each task had two primary decisions: non-inferiority of H/E in clean PSNR at a margin of $-0.20$~dB, and superiority in robustness if the lower bound of the E/E minus H/E AUC difference exceeded zero. Tasks were analyzed separately and never pooled, without multiplicity adjustment. The tasks, models, seeds, measures, margin and analysis were fixed in a written plan before the test sets were evaluated.

\section{Notation, Propositions and Proofs}\label{supp:proofs}

This section proves the results of Section~IV of the main text. Each identity was checked twice, by
independent derivations, and numerically (Section~\ref{supp:verification}).

\subsection{Notation}

The ball $\B^d_c$, the maps $\exp_0,\log_0$ and the HNN++ score $v_k$ are those of the main text. In a convolution
with $C$ input and $K$ output channels, the patch $q\in\R^{9C}$ is the HNN++ beta-scaled concatenation
$q=(\beta_{9C}/\beta_C)\,\mathrm{vec}(P)$ of the $3\times3$ neighborhood $P$ of origin-tangent input features, with
$\beta_d=B(d/2,1/2)$; $z_k\in\R^{9C}$ is the $k$th kernel column and $r_k$ its offset. The non-affine layer
normalization of a tangent feature vector $T\in\R^C$, with radius cap, is
\begin{equation}
\LN_\epsilon(T)=\omega_C\,\frac{T-\mu\mathbf 1}{\sqrt{\operatorname{var}(T)+\epsilon}},\qquad
\mu=\tfrac1C\textstyle\sum_jT_j,\quad \operatorname{var}(T)=\tfrac1C\textstyle\sum_j(T_j-\mu)^2,\quad
\omega_C=\min\!\Big(1,\frac{m}{\sqrt c\,\sqrt C}\Big),
\label{eq:s-ln}
\end{equation}
where $\mu$ and $\operatorname{var}(T)$ are the mean and the variance of the $C$ channel coordinates $T_j$, and $\mathbf 1$ is the all-ones vector; after a convolution, $C$ is that convolution's number of output channels $K$. In the trained models, $\epsilon=10^{-5}$ and the feature radius is $m=1$. We write $\phi=\sqrt{\operatorname{var}(T)/(\operatorname{var}(T)+\epsilon)}\in(0,1)$.
Two elementary facts are used repeatedly: $\LN_\epsilon(aT)=\LN_{\epsilon/a^2}(T)$ for $a>0$, and
$\norm{\LN_\epsilon(T)}=\omega_C\sqrt C\,\phi$. We write $t$ for a generic tangent activation, $T$ for the tangent output of a convolution and $n=\LN_\epsilon(T)$ for the normalized features.

\subsection{Proposition 1 (Per-Convolution Identity)}

\emph{Statement.} Let $q\neq0$ and $z_k\neq0$, and write $s=\sqrt c\norm q$, $\cos\theta_k=\langle q,z_k\rangle/(\norm q\norm{z_k})$ and
$\rho_k=2\sqrt c\,r_k$. Let $a_k=\sinh(2s)\cos\theta_k\cosh\rho_k-\cosh(2s)\sinh\rho_k$ and
$g_k=\sinh(2\norm{z_k}\asinh a_k)$. Then $\sqrt c\,v_k(\exp_0 q)=2\norm{z_k}\asinh a_k$, and the tangent output of the
convolution is $T=\log_0(y)=\kappa g$ with $\kappa=\asinh\norm g/(2\sqrt c\norm g)$.

\begin{IEEEproof}
Let $p=\exp_0(q)=\tanh(s)\,q/(\sqrt c\norm q)$, so $\sqrt c\norm p=\tanh s$ and
$\langle\sqrt c\,p,\hat z_k\rangle=\tanh(s)\cos\theta_k$. The conformal factor is
$\lambda_p=2/(1-\tanh^2s)=2\cosh^2s$. Hence
\begin{align*}
\lambda_p\langle\sqrt c\,p,\hat z_k\rangle&=2\cosh^2s\,\tanh s\,\cos\theta_k=\sinh(2s)\cos\theta_k,\\
\lambda_p-1&=2\cosh^2s-1=\cosh(2s),
\end{align*}
and substituting into the HNN++ score gives $A_k(p)=a_k$ and $\sqrt c\,v_k=2\norm{z_k}\asinh a_k$. The point
coordinates are $w_k=\sinh(\sqrt c\,v_k)/\sqrt c=g_k/\sqrt c$, so the output point is
$y=w/(1+\sqrt{1+c\norm w^2})=(g/\sqrt c)/(1+\sqrt{1+\norm g^2})$. With $\eta=\asinh\norm g$, the half-angle identity
$\tanh(\eta/2)=\sinh\eta/(1+\cosh\eta)$ gives
\begin{equation*}
\sqrt c\norm y=\frac{\norm g}{1+\sqrt{1+\norm g^2}}=\tanh\!\Big(\tfrac12\asinh\norm g\Big).
\end{equation*}
Therefore $\log_0(y)=\artanh(\sqrt c\norm y)\,y/(\sqrt c\norm y)$ has the direction of $g$ and the norm
$\asinh\norm g/(2\sqrt c)$, that is, $\log_0(y)=\kappa g$. For $g=0$ the output is $0$, the limit of $\kappa g$. If $q=0$, then $p=0$ and $\lambda_0=2$, so $A_k(0)=-\sinh\rho_k$, the limit of $a_k$ as $q\to0$.
\end{IEEEproof}

For a single output channel (index $k$ dropped), $T=\asinh(g)/(2\sqrt c)=\norm{z}\asinh(a)/\sqrt c=v/2$. Since $a$ depends on $z$ only
through its direction, $T$ is proportional to $\norm z$; this is used in Proposition~2.

\emph{Composition.} Because $\log_0\circ\exp_0$ is the identity on $\R^d$, the maps cancel between a block output
$\exp_0(\ReLU(n))$ and the next convolution, around tangent average pooling, and at the beta-concatenation, which is
linear in tangent coordinates. They do not cancel at the geodesic upsampling. The $\times2$ upsampling copies each sample and inserts the geodesic midpoint \eqref{eq:s-mid} of it and its successor, first along the height and then along the width (last row and column replicated). With $u=\sqrt c\,t$ and
$X(u)=(\cosh2\norm u,\ \sinh(2\norm u)\,u/\norm u)$ on the unit hyperboloid, the geodesic midpoint of the points with
tangent coordinates $t_1,t_2$ is
\begin{equation}
\begin{split}
\operatorname{mid}(t_1,t_2)&=\frac{\asinh\norm M}{2\sqrt c\,\norm M}\,M,\\
M&=\frac{X_s(u_1)+X_s(u_2)}{\sqrt{2+2\big(X_0(u_1)X_0(u_2)-\langle X_s(u_1),X_s(u_2)\rangle\big)}},
\end{split}
\label{eq:s-mid}
\end{equation}
where $X_0$ and $X_s$ are the time and space parts. It agrees with $\log_0$ of the M\"obius gyroline midpoint
$x_1\oplus_c\big(\tfrac12\otimes_c((-x_1)\oplus_c x_2)\big)$ of the points $x_i=\exp_0(t_i)$, with M\"obius addition $\oplus_c$ and scalar multiplication $\otimes_c$ (Section~\ref{supp:verification}), $\sqrt c\,\operatorname{mid}$ depends only on
$u_1,u_2$, and $\operatorname{mid}(t_1,t_2)=\tfrac12(t_1+t_2)+O(\norm t^3)$ for small $u$.
\subsection{Corollary S1 (Radius Bound)}

\emph{Statement.} With the cap active and $n\neq0$, the radius of a block output in the ball, relative to the ball radius $1/\sqrt c$, is $\sqrt c\norm x=\tanh(m\phi\sqrt\xi)$, where $\xi$
is the fraction of the normalized energy that survives the ReLU. With $m=1$ it is at most
$\tanh\sqrt{(C-1)/C}<\tanh1\approx0.7616$.

\begin{IEEEproof}
A block output is $x=\exp_0(\ReLU(n))$ with $n=\LN_\epsilon(T)$. With the cap active,
$\omega_C=m/(\sqrt c\sqrt C)$, so $\sqrt c\norm n=m\phi$. Write $\xi=\norm{\ReLU(n)}^2/\norm n^2$; then
$\sqrt c\norm x=\tanh(\sqrt c\norm{\ReLU(n)})=\tanh(m\phi\sqrt\xi)$. The vector $n$ has zero mean over its $C$
entries. Let $\Sigma_+$ be the sum of its positive entries, so the negative entries sum to $-\Sigma_+$. The positive energy is at most
$\Sigma_+^2$, and, because at least one entry is positive, the negative energy is at least $\Sigma_+^2/(C-1)$ by the Cauchy--Schwarz
inequality. Hence $\xi\le \Sigma_+^2/(\Sigma_+^2+\Sigma_+^2/(C-1))=(C-1)/C$, with equality for one positive entry and $C-1$ equal
negative entries. Since $\phi<1$ and $\tanh$ is increasing, $\sqrt c\norm x\le\tanh\sqrt{(C-1)/C}$, which is
0.7549, 0.7583, 0.7599 and 0.7608 for $C=32,64,128,256$.
\end{IEEEproof}

The same limit of about 0.76 was derived for RMSNorm followed by ReLU at $c=1$ by Klein et al.\cite{klein2026hyperpp}
(Proposition~4.2 there); Corollary~S1 is its counterpart for this normalization.

\subsection{Proposition 2 (Curvature Redundancy)}

\emph{Statement.} Let $c,c'>m^2/32$ and $\gamma=\sqrt{c/c'}$. The generator with curvature $c$, offsets $r$, input scale
$\alpha$ and normalization constant $\epsilon$ computes the same pre-sigmoid output as the generator with curvature
$c'$, offsets $\gamma r$, input scale $\gamma\alpha$ and constant $\gamma^2\epsilon$, divided by $\gamma$. For a single output channel,
the factor $1/\gamma$ is absorbed by scaling the head kernel by $1/\gamma$.

\begin{IEEEproof}
Write every tangent quantity in the dimensionless form $u=\sqrt c\,t$. The input is $u_0=\sqrt c\,\alpha I$. In a
convolution, $s=\sqrt c\norm q=(\beta_{9C}/\beta_C)\norm{\mathrm{vec}(P_u)}$ and $\cos\theta_k$ depend only on the
dimensionless input $P_u$, and $\rho_k=2\sqrt c\,r_k$; hence $a_k$ and $g_k$ depend only on $(u,\sqrt c\,r,z)$, and so
does $\sqrt c\,T=g\asinh\norm g/(2\norm g)$. The normalization gives, with the cap active,
\begin{equation*}
\sqrt c\,n=\frac{m}{\sqrt C}\,\frac{\sqrt c\,T-\sqrt c\,\mu\mathbf 1}{\sqrt{c\operatorname{var}(T)+c\,\epsilon}},
\end{equation*}
which depends only on $\sqrt c\,T$ and $c\epsilon$. ReLU commutes with multiplication by $\sqrt c$; pooling and beta-concatenation are linear; and $\sqrt c\,\operatorname{mid}$ in \eqref{eq:s-mid} depends only on $u_1,u_2$. By induction over
the layers, every dimensionless quantity of the network is a function of $(\sqrt c\,\alpha,\sqrt c\,r,c\epsilon,m,z)$,
and the head, which has no normalization, returns $T_h=D/\sqrt c$ with $D$ such a function. The substitution
$(c,r,\alpha,\epsilon)\to(c',\gamma r,\gamma\alpha,\gamma^2\epsilon)$ leaves $\sqrt c\,\alpha$, $\sqrt c\,r$ and $c\epsilon$ unchanged,
so $D$ is unchanged and $T_h'=D/\sqrt{c'}=\gamma\,T_h$. The cap is active in a layer of width $C$ if $c>m^2/C$; all
normalized widths are at least 32, so $c,c'>m^2/32$ keeps every cap active under both curvatures. For one output
channel, $T_h=\norm{z_h}\asinh(a_h)/\sqrt c$ with $a_h$ independent of $\norm{z_h}$, so replacing $z_h$ with $z_h/\gamma$
divides $T_h'$ by $\gamma$.
\end{IEEEproof}

For three output channels (DIV2K), $\kappa$ couples the channels through $\norm g$, so the factor $1/\gamma$ cannot be moved
into the head kernel; the family $F_R$ below includes the head gain by construction. Curvature still enters training
through the effective step size of the offsets ($\rho=2\sqrt c\,r$) and through the calibration of the initialization;
Proposition~2 concerns the function at fixed parameters.

Below $c=m^2/32$ the caps of the 32-channel layers switch off (all caps only below $m^2/256$) and the identity fails, which the numerical check uses as a negative control
(Table~\ref{tab:supp-verification}).

\subsection{Definition and Proposition 3 (Flat Endpoint)}

$F_R$ is the generator with $c=0.1R^2$ and $m=R$, all else fixed (Definition~1 of the main text). Because
$0.1R^2>R^2/32$, every cap is active for every $R$.

\emph{Statement.} For fixed parameters and input, $F_R\to\tilde F_0$ as $R\to0$ with error $O(R^2)$, where $\tilde F_0$
is the flat U-Net of Proposition~3 of the main text.

\begin{IEEEproof}
By Proposition~2 with $c'=0.1$ and $\gamma=R$ (valid for $R<\sqrt{3.2}$), $F_R$ equals $1/R$ times the generator with $c=0.1$, $m=R$, offsets $Rr$,
input scale $0.1R$ and constant $R^2\epsilon$. We show by induction over the layers that every tangent activation of
this generator is $R\,\tilde t+O(R^3)$, where $\tilde t$ is the corresponding activation of $\tilde F_0$. This holds
for the input, $0.1R\,I$. In a convolution with input $R\tilde t+O(R^3)$, $s=O(R)$ and $\rho_k=2\sqrt{0.1}\,Rr_k=O(R)$.
Expanding $\sinh$, $\cosh$ and $\asinh$,
\begin{equation*}
a_k=2s\cos\theta_k-\rho_k+O(R^3),\quad g_k=2\norm{z_k}a_k+O(R^3),\quad
\kappa=\frac{1}{2\sqrt{0.1}}\big(1+O(R^2)\big),
\end{equation*}
so $T_k=\kappa g_k=2(\langle q,z_k\rangle-\norm{z_k}Rr_k)+O(R^3)=R\,\tilde T_k+O(R^3)$ with
$\tilde T_k=2(\langle\tilde q,z_k\rangle-\norm{z_k}r_k)$, which is the convolution of $\tilde F_0$ with kernel
$2(\beta_{9C}/\beta_C)z_k$ and bias $-2\norm{z_k}r_k$. The normalization over the $K$ output channels has $\omega_K=R/(\sqrt{0.1}\sqrt K)$ and
constant $R^2\epsilon$; since $\LN_{R^2\epsilon}(R\tilde T)=\LN_\epsilon(\tilde T)$ and the normalization with $\epsilon>0$ is
Lipschitz, $n=R\,\tilde n+O(R^3)$, where $\tilde n$ is the normalization of $\tilde F_0$ with factor
$1/(\sqrt{0.1}\sqrt K)$. ReLU is positively homogeneous and Lipschitz, pooling and concatenation are linear, and the
midpoint \eqref{eq:s-mid} equals the arithmetic mean up to $O(R^3)$. The head gives $T_h=R\,\tilde T_h+O(R^3)$, and
dividing by $R$ yields $\tilde F_0+O(R^2)$. The constants depend on the parameters and the input, which are fixed.
\end{IEEEproof}

$\tilde F_0$ has the function class of the E/E generator: its input scale, beta constants and normalization factor fold
into the kernels, and the tied bias $-2\norm{z_k}r_k$ takes any value through $r_k$. The convergence rate was checked
numerically (Section~\ref{supp:verification}).

\subsection{Remark 1 (Assumptions)}

Proposition~1 is an identity for a single HNN++ convolution evaluated without projection onto the ball, whatever normalization follows it; the cancellation of $\log_0\circ\exp_0$ in the reduction also assumes no projection. The reduction
of the whole generator, Proposition~2 and Proposition~3 use the non-affine layer normalization in the origin tangent
space with the radius cap of \eqref{eq:s-ln}. Hyperbolic U-Net\cite{mishra2026} uses hyperbolic batch
normalization and a learned curvature initialized at 0.1, so the cap argument, Proposition~2 and Proposition~3 do not
apply to it, and the results here make no statement about that architecture. Proposition~3 holds for any fixed
parameters; it does not imply that training at $R=0$ reaches the solution found at $R=1$, and its $O(R^2)$ constant
grows with the parameter norms and, where the channel variance is small, with $1/\sqrt{\epsilon}$.
\section{Numerical Verification of the Reduction}\label{supp:verification}\label{supp:redundancy}\label{supp:parity}

The implementation that trained the models was never the reference for the mathematics. It was compared with a
literal transcription of the HNN++ equations in 60-digit arithmetic (Proposition~1 to $3\times10^{-59}$), with
independent re-derivations of the score and of the geodesic midpoint, computed both as a M\"obius gyroline and as
the normalized hyperboloid sum \eqref{eq:s-mid}, and with an independent NumPy implementation of the whole reduced
network (Table~\ref{tab:supp-verification}).

\begin{table}[!htbp]
\caption{Numerical Checks of the Reduced Form and of Propositions 2 and 3}
\label{tab:supp-verification}
\centering\footnotesize
\setlength{\tabcolsep}{4pt}
\begin{tabular}{@{}>{\raggedright\arraybackslash}p{0.46\linewidth}>{\raggedright\arraybackslash}p{0.23\linewidth}>{\raggedright\arraybackslash}p{0.25\linewidth}@{}}
\toprule
\textbf{Check} & \textbf{Scope} & \textbf{Largest error}\\
\midrule
Reduced form vs.\ original network: predictions / block outputs & 4 trained models, 8 crops & $1.2\times10^{-14}$ / $6.7\times10^{-14}$\\
Same, gradients w.r.t.\ all 38 parameter arrays and the input & 3 trained models & $1.1\times10^{-14}$\\
Prop.~2: curvature $c'\in\{0.05,1\}$ with the full rescaling, through the original implementation & 2 models (3 and 1 output channels) & $9.5\times10^{-16}$\\
Prop.~2, negative controls: one rescaling omitted, or caps of the 32- and 64-channel layers inactive ($c'=0.01$) & same & $9.5\times10^{-3}$ to 2.5 (fail, as they must)\\
Prop.~3: distance of $F_R$ to $\tilde F_0$, divided by $R^2$, for $R=10^{-1}$ to $10^{-4}$ & trained models & constant (0.49 to 2.0)\\
Reduced-form trainer vs.\ original trainer at $R=1$: output / gradient; at $R=0$ vs.\ the NumPy implementation: output & calibrated init.\ and trained & $6.3\times10^{-9}$ / $8.7\times10^{-8}$; $2.6\times10^{-8}$\\
\bottomrule
\end{tabular}
\par\smallskip\begin{minipage}{0.95\linewidth}\footnotesize All in float64. Maximum absolute difference for predictions, relative
$L_2$ norm otherwise; for Prop.~3, the range of $\norm{F_R-\tilde F_0}/R^2$ across models. Trained models: EMA
weights after update 100{,}000, on fixed training crops, clean and with Gaussian noise $\sigma=75$. The last row compares separate implementations of the training code, also in float64, on crops of one JSRT training batch; they agree less closely than the rows above. Its errors at $R=1$, $6.3\times10^{-9}$ for the output and $8.7\times10^{-8}$ for the gradient, lie within the limits fixed before the check, $10^{-6}$ and $10^{-5}$.\end{minipage}
\end{table}

Removing $\kappa$ would change the normalized output of the first convolution by about 5\%
($\phi_{\min}=0.86$--$0.99$ there; $\phi\ge0.999$ in every other convolution), so the reduced form keeps it. With
the trained parameters inserted, $\tilde F_0$ matched the trained output only to a PSNR of 6.7--29~dB.
\section{Statistical Methods and Planned Analyses}\label{supp:protocol}

\subsection{Intervals, Margins and Definitions}

\emph{Intervals.} Every contrast is reported with two 95\% intervals. The crossed bootstrap resamples training seeds
and test units (images, radiographs, patients or volumes) jointly, with 10{,}000 replicates, paired where the two arms share seeds; with three seeds it sees only ten distinct seed sets. Where two arms share no seed or only one, it resamples seeds independently within each arm, and units jointly (unpaired). The crossed random-effects (RE) interval models the difference $d_{\ell i}$ of seed $\ell$ and unit $i$ as $d_{\ell i}=\theta+a_\ell+b_i+e_{\ell i}$, with
independent zero-mean seed, unit and residual effects; it is $\hat\theta\pm t_{\mathrm{df}}\,\widehat{\mathrm{SE}}$, where $\widehat{\mathrm{SE}}$ comes from the mean squares of the seed-by-unit table and $\mathrm{df}$ is the Satterthwaite degrees
of freedom. For unpaired contrasts it uses the differences of the two arms' unit means and adds each arm's seed component $(\mathrm{MS}_{\mathrm{seed}}-\mathrm{MS}_{\mathrm{res}})/(n_{\mathrm{unit}}n_{\mathrm{seed}})$ where it is positive, again with Satterthwaite degrees of freedom. With few seeds, it is wider than the bootstrap interval. The bootstrap interval decides each verdict; a conclusion is stated without qualification only where the RE interval gives the same verdict. Differences are oriented so that positive values favor the first-named arm; for the degradation AUC, a positive value means that the first-named arm degraded less.

\emph{Margins.} The equivalence margin $\delta$ is half of the hyperbolic advantage of the 28-model comparison:
1.9~dB on JSRT and 2.0~dB on LoDoPaB-CT. Clean PSNR is non-inferior if its interval lies above $-0.20$~dB.

\emph{Collapse.} A model collapses if, at the strongest Gaussian level ($\sigma=75$; Rician $\sigma=50$ for fastMRI),
the output PSNR is below that of the noisy input on more than half of the test images (JSRT: the 50 radiographs; LoDoPaB-CT and fastMRI: a fixed sample of five slices per patient or volume). Counts of collapsed seeds are
reported with exact Clopper--Pearson bounds.

\emph{Validity.}\label{supp:validity} A follow-up run is valid if it completed all 100{,}000 updates without a
non-finite value and, on JSRT and LoDoPaB-CT, its clean test PSNR exceeds that of the identity map. Invalid runs are listed in the per-seed
tables, excluded from every count and interval, and not replaced, with one exception (Section~\ref{supp:deviations}).
Seventeen runs are invalid: C1 seed 1005 on LoDoPaB-CT; A2 seed 1001, C1 seed 1005, C2 seed 1001, A12 seeds 1001 and
1005 and A23 seeds 1002 and 1005 on JSRT; E/E+calib.\ seeds 1003 and 1004 and the added E/E seed 1006 on JSRT;
the three zero-bias seeds; and E/E seed 3001 and E/E+scal.\ seeds 3001 and 3003 of the replication on JSRT. Of the first eight, all but the two A23 seeds had stalled at their start
(Table~\ref{tab:supp-stuck}). All ten runs of the paired replication on LoDoPaB-CT are valid. The original arms and the first two follow-up controls (E/E+aug, zero-bias) were
planned without this condition. Applied afterwards as a flag, it
marks E/E seed 1001 on JSRT (32.25 against 32.58~dB), which stays in the 28-model comparison; without it, H/E
degraded 3.30~dB less than E/E (2.04 to 4.54; RE $-10.97$ to 17.56, two seeds), and both remaining E/E seeds
collapsed.

\emph{Multiplicity.} The 28-model comparison analyzed tasks separately without adjustment, as planned. The follow-up
study is exploratory, and its contrasts are not corrected for multiplicity. Analyses chosen after the results were
known are labeled post hoc; the only multiplicity-corrected family is that of the noise-transfer tests
(Table~\ref{tab:supp-mech-m1}).

\subsection{Sets of Runs and Their Rules}\label{supp:rules}

The 28-model comparison followed a written plan fixed before its test sets were evaluated. Every follow-up set of runs reuses these test sets; its arms, seeds and rule were written down before its runs, and no rule was changed afterwards. The rules are those of Table~III of the main text, each read on the bootstrap interval of the degradation AUC. An arm is \emph{retained} against its reference if the lower bound lies above $-\delta$ and no seed of the arm in the contrast collapses, \emph{lost} if the upper bound lies below $-\delta$ or at least two of its seeds in the contrast collapse, and otherwise \emph{undecided}; two arms are \emph{equivalent} if the interval lies within $\pm\delta$ and no seed in the contrast collapses.
Curvature counts as not needed if C0 is retained against H/E, with C1 equivalent to H/E as the check of the reduced-form trainer, and against C1. On JSRT all of these hold. On LoDoPaB-CT, where the margin is 2.0~dB, they do not all hold: C0 is \emph{undecided} against H/E on the three shared seeds and against C1 on the earlier unpaired seeds, and it is \emph{retained} against C1 in the paired replication, which fixed this rule before its runs (Tables~\ref{tab:supp-blocks} and~\ref{tab:supp-comparisons}). The statement of the main text for LoDoPaB-CT therefore rests on the replication, the comparison with the hyperbolic generator in the same trainer, and is not a verdict against H/E. For a control that changes one component of E/E (the adversarial loss, the non-affine normalization), the collapse \emph{does not depend} on that component if at least two seeds collapse and \emph{depends} on it if none does.

Three sets were fixed before any follow-up result was known (F in Table~II of the main text): E/E+aug; the zero-bias control; and C0 on JSRT, with C1 seed 1001 as a check of the reduced-form trainer, and on DIV2K. All other sets were added after results of earlier sets (A in Table~II); Table~\ref{tab:supp-blocks} lists those
prompted by a specific result or by a review of the results so far. The last two are replications on new seeds: of the LoDoPaB-CT comparison of C0 with C1, and of C0, C1, E/E and E/E+scal.\ on JSRT. They are the only sets whose seeds, pairing, rules and analysis scripts were all fixed before their runs; each is analysed on its own and reuses the test set of its task, because no unused patients or radiographs with ground truth exist. The rules therefore guard against flexible analysis within a set, not against the choice of sets. The complete list of sets, each with its rule and outcome, is in the protocol record of the code repository, with the written protocols and the scripts that regenerate every table.

\begin{table}[!htbp]
\caption{Sets of Runs Prompted by a Specific Result or by a Review of the Results: Rule Fixed Before the Runs and Outcome}
\label{tab:supp-blocks}\label{tab:supp-rules}\label{tab:supp-readings}
\centering\scriptsize
\setlength{\tabcolsep}{3pt}
\begin{tabular}{@{}>{\raggedright\arraybackslash}p{0.13\linewidth}>{\raggedright\arraybackslash}p{0.24\linewidth}>{\raggedright\arraybackslash}p{0.29\linewidth}>{\raggedright\arraybackslash}p{0.29\linewidth}@{}}
\toprule
\textbf{Added after} & \textbf{Arms (task; new seeds per arm)} & \textbf{Rule fixed before the runs} & \textbf{Outcome}\\
\midrule
C0 seed 1001 had collapsed on LoDoPaB-CT & C0, C1 (LoDoPaB-CT; 2 more each) & collapse counts: specific to the flat network if at least two flat seeds and no seed with curvature collapse; rare, not attributed, if one flat seed & rare, not attributed (C0 1 of 5; with curvature 0 of 8 valid)\\
\addlinespace
the first two valid C1 seeds had degraded less than every C0 seed & C1 (LoDoPaB-CT; 3 more) & retained or lost for C0 vs C1 over all seeds, margin $\delta$; C1 more robust if the interval lies below zero & undecided by the first rule; C1 more robust (both intervals below zero)\\
\addlinespace
a draft of the results & C2 (JSRT and LoDoPaB-CT; 3 each); E/E\,(aff.) (JSRT; 3); A12, A23 (JSRT; 3 more each) & C2 descriptive: differs from C1 only if both intervals agree; E/E\,(aff.): the control rule for the non-affine normalization; the collapse pattern of the property arms is supported only if no new seed contradicts it & C2: no difference shown (LoDoPaB-CT $+0.01$~dB; JSRT on two valid seeds); collapse does not depend on the normalization (3 of 3); pattern not supported as ``if and only if'' (two new A23 seeds did not collapse); no seed with the down-scaling or the calibration collapsed (0 of 18)\\
\addlinespace
all main results were known & Standard Euclidean U-Net: E/E (std.), learning rate chosen on a validation split of the training set (JSRT, 5) & \emph{also collapses} if ${\ge}2$ seeds collapse; \emph{does not collapse} if none & does not collapse (0 of 5)\\
 & One property in E/E: E/E+scal., E/E+calib.\ (JSRT, 5 each) & \emph{gives the robustness} if no seed collapses and the interval against E/E lies above $+\delta$; \emph{does not} if ${\ge}2$ collapse; read with all five seeds & E/E+scal.: gives the robustness (0 of 5; interval above $+\delta$); E/E+calib.: undecided (three valid of five; no collapse)\\
 & More seeds: E/E and E/E+aug (JSRT, 5 more each), with an evaluator check on the original seed 1001 & pool only if the re-evaluated seed-1001 checkpoints reproduce the stored per-image PSNR to $10^{-4}$~dB; then descriptive: collapse counts, C0 vs E/E, pooled test & check passed (difference 0.0~dB); E/E 6 of 7 collapse, E/E+aug 0 of 8\\
 & More seeds: E/E (LoDoPaB-CT, 5 more) & descriptive: collapse counts, C0 vs E/E, pooled test & E/E 4 of 8 collapse; pooled with bone suppression 10 of 15\\
\addlinespace
the unpaired LoDoPaB-CT comparison of C0 with C1 (second row) had favored C1 & C0, C1 (LoDoPaB-CT; 5 new seeds each, the same in both arms) & paired C0 vs C1, analysed apart from the earlier runs: the earlier difference is confirmed if both intervals lie below zero, supported by the bootstrap only if only that interval does, not confirmed if it includes zero, and reversed if it lies above zero; also retained or lost, margin $\delta$ & not confirmed (the interval includes zero); C0 retained under both intervals; no seed of either arm collapsed (Tables~\ref{tab:supp-seeds-lodopab} and~\ref{tab:supp-comparisons})\\
\addlinespace
all results but those of the LoDoPaB-CT replication were known & C0, C1, E/E, E/E+scal.\ (JSRT; 5 new seeds each, the same in all four arms) & analysed apart from the earlier runs, margin $\delta$. C0 vs C1: \emph{replicated} if the lower bound lies above $-\delta$ under both intervals and no C0 seed collapses; \emph{not replicated} if the bootstrap lower bound lies at or below $-\delta$ or at least two C0 seeds collapse. E/E: \emph{replicated} if at least four valid seeds collapse; \emph{not replicated} if at most two collapse and at least four are valid. E/E+scal.\ vs E/E: \emph{replicated} if no E/E+scal.\ seed collapses and the lower bound lies above $+\delta$ under both intervals; \emph{not replicated} if at least two collapse. Otherwise \emph{not resolved} & not resolved in all three. C0 vs C1: retained on the bootstrap interval, undecided on the random-effects interval; no seed of either arm collapsed. E/E: 3 of 4 valid seeds collapsed. E/E+scal.: 0 of 3 valid seeds collapsed; the interval against E/E is not above $+\delta$ (Tables~\ref{tab:supp-seeds-jsrt-a7} and~\ref{tab:supp-comparisons})\\
\bottomrule
\end{tabular}
\par\smallskip\begin{minipage}{0.97\linewidth}\scriptsize Seeds are per arm and new in that set; arm codes: Table~\ref{tab:supp-arms-def}. The
protocol records and Table~\ref{tab:supp-sens-delta} also use other verdict names: for retained, \emph{not necessary}, \emph{suffices} or, for E/E+aug vs H/E, \emph{at least as robust};
for lost, \emph{necessary} or \emph{does not suffice}; for equivalent, \emph{passes}, \emph{matched} or, for C1+aug vs E/E+aug, \emph{subsumed};
and undecided \emph{inconclusive};
E/E+scal.\ is \emph{robust} in the main text where its rule reads ``gives the robustness''.\end{minipage}
\end{table}

\subsection{Deviations From the Written Plans}\label{supp:deviations}

None of the following changed a verdict fixed in advance.
\begin{enumerate}
\item The AUC places the levels at equal spacing $j/L$, as the evaluation code fixed before testing did; the written
plan described $\sigma/\sigma_{\max}$. With the levels at $\sigma/75$ no verdict changes and five secondary
estimates near zero change sign: three in Table~\ref{tab:supp-sens-measures}, panel~b, and E/E+scal.\ and
E/E+calib.\ against C0 (Table~\ref{tab:supp-euclid-comp}).
\item The reduced-form trainer was accepted on the forward and gradient checks (Table~\ref{tab:supp-verification}).
Two planned criteria on short test trainings were not met; the original trainer misses them against itself under a
change of matrix-multiplication precision. The check on trained models was binding and passed: C1 was
equivalent to H/E (Table~\ref{tab:supp-comparisons}).
\item One set was declared the final training set, and later sets were still added (Table~\ref{tab:supp-blocks}).
\item Three planned arms were not run: an intermediate curvature $R=0.25$; a squashing control, planned only for the
case that the flat network lost the robustness; and E/E retrained in the reduced-form trainer. $R=0.5$ was run later
on both tasks, with a descriptive reading.
\item C1 seed 1005 on LoDoPaB-CT never trained and was replaced once, by seed 1006, declared before it ran.
\item C0 vs C1 over all LoDoPaB-CT seeds uses the unpaired bootstrap, because the arms share at most one seed; on
JSRT the eight-seed contrast pairs the shared seeds. The choice was made after the per-seed values were known and
before any contrast was computed.
\item The zero-bias control is reported as failed: its rules had no validity criterion, and all its seeds fall below
the identity map (Section~\ref{supp:biasfree}).
\end{enumerate}
\section{Results}\label{supp:results}\label{supp:euclid}
\newcommand{\eucStdVsEE}{$-$2.26~dB [$-$3.13, $-$1.41] ($-$3.44, $-$1.08)}
\newcommand{\eucStdMeanVsEE}{+0.09~dB [$-$0.79, 1.03] ($-$1.37, 1.54)}
\newcommand{\eucStdVsCzero}{$-$6.28~dB [$-$7.29, $-$5.28] ($-$7.69, $-$4.87)}
\newcommand{\eucStdMeanVsCzero}{$-$5.83~dB [$-$6.29, $-$5.38] ($-$6.40, $-$5.26)}
\newcommand{\eucScalVsEE}{+4.34~dB [3.39, 5.34] (2.81, 5.88)}
\newcommand{\eucScalVsEEorig}{+5.02~dB [3.73, 5.85] (2.21, 7.84)}
\newcommand{\eucScalVsCzero}{+0.33~dB [$-$0.60, 1.43] ($-$1.30, 1.96)}
\newcommand{\eucScalMeanVsCzero}{$-$0.45~dB [$-$1.14, 0.24] ($-$1.55, 0.65)}
\newcommand{\eucCalibVsEE}{+4.45~dB [3.45, 5.51] (1.88, 7.03)}
\newcommand{\eucCalibVsCzero}{+0.31~dB [$-$0.69, 2.08] ($-$3.73, 4.34)}
\newcommand{\eucCzeroVsEE}{+4.12~dB [3.57, 4.65] (3.42, 4.81)}
\newcommand{\eucCzeroVsEEct}{+2.89~dB [1.36, 4.00] (0.77, 5.00)}
\newcommand{\eucAugVsEE}{+7.92~dB [7.10, 8.76] (6.93, 8.92)}
\newcommand{\eucStdColl}{0 of 5}
\newcommand{\eucStdValid}{5 of 5}
\newcommand{\eucScalColl}{0 of 5}
\newcommand{\eucScalValid}{5 of 5}
\newcommand{\eucCalibColl}{0 of 3}
\newcommand{\eucCalibValid}{3 of 5}
\newcommand{\eucEEColl}{6 of 7}
\newcommand{\eucEEValid}{7 of 8}
\newcommand{\eucEEaugColl}{0 of 8}
\newcommand{\eucEEaugValid}{8 of 8}
\newcommand{\eucEEctColl}{4 of 8}
\newcommand{\eucEEctValid}{8 of 8}
\newcommand{\eucStdCleanRange}{34.60 to 35.18}
\newcommand{\eucStdPsev}{12.7}
\newcommand{\eucStdMean}{21.5}
\newcommand{\eucCzeroMean}{27.3}
\newcommand{\eucScalPsev}{16.9}
\newcommand{\eucCzeroPsev}{19.7}

\subsection{Per Noise Level}

Table~\ref{tab:supp-levels}: (a) mean JSRT test PSNR of every arm at every Gaussian noise level; (b) PSNR lost at
weak noise relative to each model's own clean output; (c) clipping of the noisy condition to the 8-bit range. The
mean shift from clipping would cap the output PSNR at 26.6~dB (JSRT) and 24.8~dB (LoDoPaB-CT), far above the 2.7 and
9.5~dB of E/E at $\sigma=75$ (original three seeds).

\begin{table}[!htbp]
\caption{Results per Gaussian Noise Level}
\label{tab:supp-levels}\label{tab:supp-r2-levels}\label{tab:supp-r2-clip}
\centering
{\footnotesize\itshape (a) JSRT test PSNR (dB): mean over the valid seeds among 1001--1003 of the mean over the 50 test radiographs}\par\smallskip
{\footnotesize
\begin{tabular}{@{}lcrrrrrrrr@{}}
\toprule
\textbf{Arm} & \textbf{Seeds} & $\sigma=0$ & $\sigma=5$ & $\sigma=10$ & $\sigma=15$ & $\sigma=25$ & $\sigma=35$ & $\sigma=50$ & $\sigma=75$\\
\midrule
Noisy input & -- & 32.58 & 29.87 & 26.51 & 23.93 & 20.36 & 17.94 & 15.37 & 12.52\\
E/E & 3 & 32.88 & 32.40 & 31.14 & 29.34 & 24.90 & 17.88 & 7.02 & 2.66\\
H/E & 3 & 34.05 & 32.96 & 31.63 & 30.26 & 27.48 & 25.01 & 21.97 & 18.34\\
C0 ($R=0$) & 3 & 33.85 & 32.70 & 31.31 & 29.94 & 27.67 & 25.68 & 23.22 & 19.99\\
C1 ($R=1$) & 3 & \textbf{34.10} & \textbf{33.15} & \textbf{31.93} & \textbf{30.59} & 27.86 & 25.38 & 22.36 & 18.84\\
A1 (no bias tie) & 3 & 33.02 & 32.52 & 31.54 & 30.40 & \textbf{28.12} & \textbf{26.05} & \textbf{23.46} & \textbf{20.03}\\
A2 (no down-scaling) & 2 & 33.41 & 32.62 & 31.35 & 29.99 & 27.34 & 24.96 & 21.83 & 17.94\\
A3 (no calibration) & 3 & 33.41 & 32.71 & 31.55 & 30.35 & 28.04 & 25.95 & 23.23 & 19.52\\
A4 (none of the three) & 3 & 33.14 & 32.53 & 31.26 & 29.70 & 26.25 & 21.95 & 15.94 & 8.85\\
Zero-bias control & 3 & 27.37 & 11.88 & 10.92 & 10.65 & 10.48 & 10.41 & 10.37 & 10.34\\
\midrule
E/E+aug & 3 & \textbf{33.55} & \textbf{33.38} & \textbf{33.29} & \textbf{33.19} & \textbf{32.97} & \textbf{32.34} & \textbf{29.49} & 23.34\\
C1+aug ($R=1$) & 3 & 33.37 & 33.26 & 33.13 & 33.00 & 32.68 & 31.73 & 29.33 & \textbf{25.18}\\
\bottomrule
\end{tabular}\par}
\smallskip\parbox{0.95\linewidth}{\scriptsize Clean PSNR above the identity map, from unrounded means: E/E 0.29~dB, H/E 1.46~dB. Bold: best (highest) mean per noise level, within the arms trained without noise augmentation (upper group) and with it (lower group), excluding the noisy input and the zero-bias control; not a significance claim (AUC intervals in Table~\ref{tab:supp-comparisons}). Level 0 of the noisy input is the identity map; the noisy-input row uses the first noise realization of each level. Invalid runs are excluded (Table~\ref{tab:supp-seeds-jsrt}). The arms of the later sets are given per seed in Table~\ref{tab:supp-seeds-jsrt-a7}.}\par
\medskip
{\footnotesize\itshape (b) Low-noise cost: paired differences in PSNR lost relative to the model's own clean output (dB)}\par\smallskip
{\scriptsize\setlength{\tabcolsep}{3pt}
\begin{tabular}{@{}llccccc@{}}
\toprule
\textbf{Task} & \textbf{Contrast} & \textbf{$\sigma=5$} & \textbf{$\sigma=10$} & \textbf{$\sigma=15$} & \textbf{$\sigma=25$} & \textbf{AUC part, $\nu\le4/7$}\\
\midrule
JSRT & H/E vs E/E & $-$0.61 [$-$1.13, $-$0.28] & $-$0.67 [$-$1.22, $-$0.31] & $-$0.26 [$-$0.58, 0.01] & 1.42 [0.97, 1.91] & $-$0.12 [$-$0.35, 0.04]\\
JSRT & C0 vs E/E & $-$0.66 [$-$1.59, $-$0.09] & $-$0.79 [$-$1.82, $-$0.14] & $-$0.37 [$-$0.97, 0.10] & 1.81 [1.37, 2.23] & $-$0.13 [$-$0.46, 0.11]\\
LoDoPaB-CT & H/E vs E/E & $-$0.02 [$-$0.17, 0.17] & 0.03 [$-$0.35, 0.36] & 0.77 [$-$0.34, 1.57] & 6.05 [3.60, 7.46] & 0.54 [0.25, 0.73]\\
LoDoPaB-CT & C0 vs E/E & $-$0.32 [$-$0.45, $-$0.17] & $-$0.19 [$-$0.42, 0.02] & $-$0.22 [$-$2.73, 1.69] & 3.16 [$-$3.77, 7.50] & 0.12 [$-$0.75, 0.69]\\
\bottomrule
\end{tabular}\par}
\smallskip\parbox{0.95\linewidth}{\scriptsize Positive values favor the first-named arm (it lost less). Bootstrap intervals over three paired seeds. In
absolute PSNR, H/E stayed above E/E at every level on JSRT (e.g., $+0.56$ [0.09, 1.18] dB at $\sigma=5$).}\par
\medskip
{\footnotesize\itshape (c) Clipping of the noisy condition to the 8-bit range}\par\smallskip
{\scriptsize\setlength{\tabcolsep}{3pt}
\begin{tabular}{@{}lccccc@{}}
\toprule
\textbf{Task} & \textbf{$\sigma$} & \textbf{Clipped fraction} & \textbf{Mean shift (gray levels)} & \textbf{Share of input MSE} & \textbf{PSNR cap of the shift (dB)}\\
\midrule
JSRT & 5 & 0.017 & 0.0 & 0.000 & 77.6\\
JSRT & 25 & 0.113 & 1.5 & 0.004 & 44.7\\
JSRT & 50 & 0.208 & 5.9 & 0.019 & 32.7\\
JSRT & 75 & 0.281 & 11.9 & 0.039 & 26.6\\
LoDoPaB-CT & 5 & 0.046 & 0.1 & 0.001 & 64.7\\
LoDoPaB-CT & 25 & 0.140 & 2.4 & 0.011 & 40.5\\
LoDoPaB-CT & 50 & 0.224 & 7.5 & 0.031 & 30.7\\
LoDoPaB-CT & 75 & 0.295 & 14.6 & 0.060 & 24.8\\
\bottomrule
\end{tabular}\par}
\smallskip\parbox{0.95\linewidth}{\scriptsize Closed form over the test intensity histograms; it agrees with the values measured by the evaluation code
(clipped fraction within 0.008, shift within 0.7 gray levels). The last column is the PSNR of an output that differs
from the target only by the uniform mean shift. Brightening by a factor of 1.5 shifts the mean more than clipping does;
under it, E/E, H/E and C0 all scored about 17.5~dB on JSRT, and none collapsed.}\par
\end{table}

\subsection{Per Arm and per Seed}

\begin{figure}[!htbp]
\centering
\includegraphics[width=0.52\linewidth]{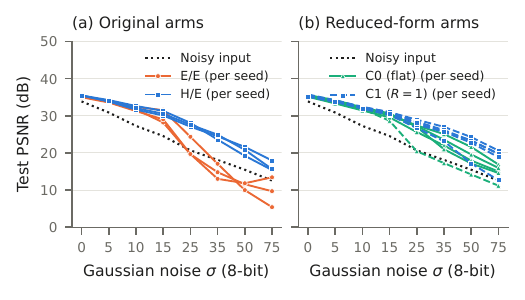}
\caption{LoDoPaB-CT test PSNR under Gaussian noise for each training seed (60 test patients; noise levels equally spaced). (a)~Original arms, three seeds each. (b)~Reduced-form arms, earlier runs (replication: Table~\ref{tab:supp-seeds-lodopab}): C0 (five seeds; the collapsed seed is dashed) and the five valid C1 seeds. The dotted line is the noisy input.}
\label{fig:supp-lodopab}
\end{figure}

\begin{figure}[!htbp]
\centering
\includegraphics[width=0.66\linewidth]{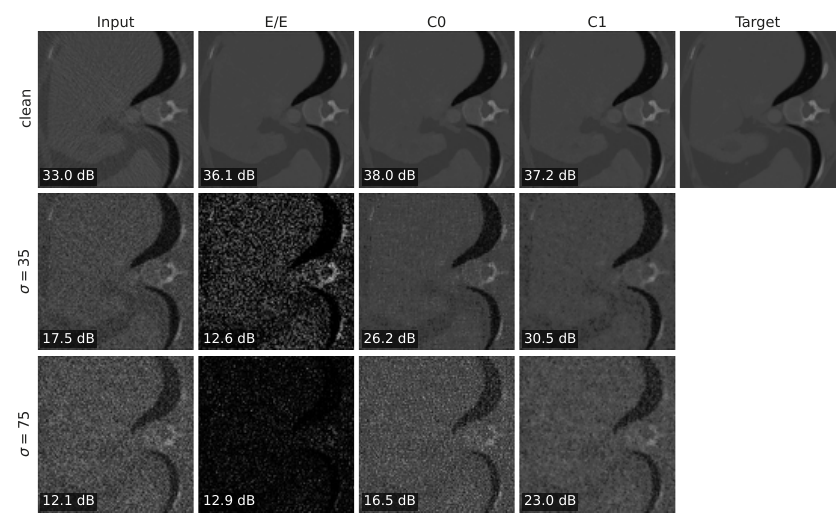}
\caption{Example outputs on one LoDoPaB-CT test slice: the first test slice in sorted order, seed 1004 of each arm (the only seed trained and valid in E/E, C0 and C1; H/E has seeds 1001--1003 only) and the first noise realization. Columns: the condition image (the low-dose reconstruction, clean or with added noise), the outputs of E/E, C0 and C1, and the reference slice. Each panel gives its PSNR against the reference at full resolution; display window $[0,1]$.}
\label{fig:supp-examples-ct}
\end{figure}

Table~\ref{tab:supp-arms} summarizes every arm; the property arms are in Table~\ref{tab:supp-r2-factorial}.
Tables~\ref{tab:supp-seeds-jsrt}--\ref{tab:supp-seeds-lodopab} give every run: clean PSNR, degradation AUC, PSNR at
the strongest level, fraction of test images below the noisy input, and collapse or validity status
(Table~\ref{tab:supp-seeds-lodopab}(b): DIV2K and fastMRI). On LoDoPaB-CT (Fig.~\ref{fig:supp-lodopab}), C1 seed 1007
did not collapse by the rule but stayed at the level of the noisy input (0.09~dB above it at $\sigma=75$; 36\% of the
slices below it). Fig.~\ref{fig:supp-examples-ct} shows one test slice at three noise levels
for seed 1004 of E/E, C0 and C1.
The rows C0 (repl.) and C1 (repl.) are a paired replication of the LoDoPaB-CT comparison of C0 with C1 on five new
seeds, the same in both arms; seeds, pairing, rule and analysis script were fixed before its runs, and it is not
pooled with the earlier runs (Table~\ref{tab:supp-blocks}). C0 degraded 0.43~dB less than C1 ([$-$0.28, 1.34]
($-$0.86, 1.72); Table~\ref{tab:supp-comparisons}), so the earlier difference is \emph{not confirmed}, and C0 is
\emph{retained}. Over the earlier runs and the replication, 1 of 10 valid C0 seeds collapsed, and 0 of 13 valid
seeds of C1 and H/E.

The JSRT rows marked (repl.) are a replication of C0, C1, E/E and E/E+scal.\ on five new seeds, the same in all
four arms; seeds, pairing, rules and analysis script were fixed before its runs, and it is not pooled with the
earlier runs (Table~\ref{tab:supp-blocks}; per seed: Table~\ref{tab:supp-seeds-jsrt-a7}). Three of its runs are
invalid: E/E seed 3001 and E/E+scal.\ seeds 3001 and 3003. No seed of C0 or C1 collapsed (0 of 5 each); 3 of 4
valid E/E seeds and 0 of 3 valid E/E+scal.\ seeds collapsed. Counting the invalid seeds, E/E collapsed in 4 of 5
and E/E+scal.\ in 1 of 5. C0 vs C1 is $-$0.42~dB ([$-$1.81, 1.46] ($-$3.09, 2.25)): \emph{retained} on the
bootstrap interval and \emph{undecided} on the random-effects interval. E/E+scal.\ vs E/E is $+$2.34~dB on the
three seeds valid in both arms ([$-$0.62, 4.11] ($-$4.15, 8.82); Table~\ref{tab:supp-comparisons}). Each of the
three rules fixed in advance is therefore \emph{not resolved}: none is replicated and none is contradicted.

\begin{table}[!htbp]
\caption{All Arms: Seeds, Collapse and Mean Results}
\label{tab:supp-arms}
\centering
{\scriptsize\setlength{\tabcolsep}{4pt}
\fit{\begin{tabular}{@{}llccccc@{}}
\toprule
\textbf{Arm} & \textbf{Configuration} & \textbf{Valid seeds} & \textbf{Collapsed} & \textbf{Degr.\ AUC} & \textbf{PSNR, $\sigma=75$} & \textbf{Clean PSNR}\\
\midrule
\multicolumn{7}{@{}l}{\emph{Bone suppression (JSRT)}; noisy input at $\sigma=75$: 12.5~dB; identity map: 32.58~dB}\\
E/E & Euclidean generator & 7 of 8 & 6/7 & 9.71 & 6.1 & 32.97\\
H/E & hyperbolic generator & 3 & 0/3 & 6.12 & 18.3 & 34.05\\
C1 & H/E retrained, $R=1$ & 7 of 8 & 1/7 & 7.05 & 15.9 & 34.53\\
C0 & flat network, $R=0$ & 8 & 0/8 & 5.52 & 19.7 & 33.84\\
C0.5 & knob at $R=0.5$ & 3 & 0/3 & 4.84 & 20.1 & 33.38\\
C2 & knob at $R=2$ & 2 of 3 & 0/2 & 5.45 & 18.7 & 33.88\\
E/E (L1) & E/E, $L_1$ loss only & 3 & 3/3 & 9.19 & 10.4 & 34.23\\
C0 (L1) & C0, $L_1$ loss only & 3 & 0/3 & 7.72 & 18.0 & 35.34\\
E/E (aff.) & E/E, affine LN & 3 & 3/3 & 10.23 & 7.6 & 33.78\\
E/E (std.) & E/E, affine LN, residual output, tuned rate & 5 & 0/5 & 11.89 & 12.7 & 34.95\\
E/E+scal. & E/E with C0's feature down-scaling & 5 & 0/5 & 5.29 & 16.9 & 33.31\\
E/E+calib. & E/E with a calibrated initialization & 3 of 5 & 0/3 & 5.28 & 17.9 & 33.19\\
E/E+aug & E/E, noise augmentation & 8 & 0/8 & 1.77 & 23.5 & 33.74\\
C1+aug & C1, noise augmentation & 3 & 0/3 & 1.59 & 25.2 & 33.37\\
C0 (repl.) & C0, paired replication on new seeds & 5 & 0/5 & 6.03 & 19.3 & 34.15\\
C1 (repl.) & C1, paired replication on new seeds & 5 & 0/5 & 5.61 & 19.2 & 33.97\\
E/E (repl.) & E/E, paired replication on new seeds & 4 of 5 & 3/4 & 8.09 & 8.9 & 33.24\\
E/E+scal.\ (repl.) & E/E+scal., paired replication on new seeds & 3 of 5 & 0/3 & 5.54 & 16.6 & 33.19\\
\midrule
\multicolumn{7}{@{}l}{\emph{Low-dose CT (LoDoPaB-CT)}; noisy input at $\sigma=75$: 12.6~dB; identity map: 33.84~dB}\\
E/E & Euclidean generator & 8 & 4/8 & 11.85 & 11.1 & 34.83\\
H/E & hyperbolic generator & 3 & 0/3 & 7.59 & 16.3 & 35.45\\
C1 & H/E retrained, $R=1$ & 5 of 6 & 0/5 & 6.94 & 18.3 & 35.39\\
C0 & flat network, $R=0$ & 5 & 1/5 & 8.82 & 14.7 & 35.37\\
C1 (repl.) & C1, paired replication on new seeds & 5 & 0/5 & 7.73 & 17.0 & 35.46\\
C0 (repl.) & C0, paired replication on new seeds & 5 & 0/5 & 7.30 & 17.6 & 35.21\\
C0.5 & knob at $R=0.5$ & 3 & 0/3 & 6.83 & 18.0 & 35.33\\
C2 & knob at $R=2$ & 3 & 0/3 & 6.93 & 19.4 & 35.40\\
\midrule
\multicolumn{7}{@{}l}{\emph{Natural images (DIV2K, trained with noise)}; noisy input at $\sigma=75$: 12.3~dB}\\
E/E & Euclidean generator & 3 & 0/3 & 5.98 & 19.9 & 36.11\\
H/E & hyperbolic generator & 3 & 0/3 & 7.26 & 17.0 & 36.50\\
C0 & flat network, $R=0$ & 3 & 0/3 & 7.50 & 18.6 & 37.48\\
\bottomrule
\end{tabular}}}
\par\smallskip\begin{minipage}{0.9\linewidth}\scriptsize Means over valid seeds; PSNR in dB. Collapsed: seeds with more
than half of the test images (slices on LoDoPaB-CT) below the noisy input at $\sigma=75$, over valid seeds. Degr.\ AUC: PSNR lost to Gaussian
noise, averaged over the levels (smaller is more robust). E/E: the original seed below the identity map is kept, as in
the 28-model comparison (without it, 5/6 on JSRT). Contrasts pair the seeds two arms share and can differ from
differences of these means (C0 on JSRT: 5.52 over eight seeds, 5.64 over the three shared with H/E).\end{minipage}
\end{table}

\begin{table}[!htbp]
\caption{Per-Seed Results on JSRT (50 Test Radiographs)}
\label{tab:supp-seeds-jsrt}
\centering\scriptsize
\setlength{\tabcolsep}{3pt}
\begin{tabular}[t]{@{}lrrrrrl@{}}
\toprule
\textbf{Arm} & \textbf{Seed} & \textbf{Clean} & \textbf{AUC} & \textbf{PSNR$_{75}$} & \textbf{Below} & \textbf{Collapse}\\
\midrule
E/E & 1001 & 32.25 & 10.19 & 2.36 & 1.00 & collapse$^{\dagger}$\\
E/E & 1002 & 33.26 & 10.49 & 3.04 & 1.00 & collapse\\
E/E & 1003 & 33.12 & 9.19 & 2.59 & 1.00 & collapse\\
\addlinespace[2pt]
H/E & 1001 & 33.81 & 5.27 & 20.11 & 0.00 & no\\
H/E & 1002 & 34.80 & 8.33 & 14.60 & 0.00 & no\\
H/E & 1003 & 33.54 & 4.76 & 20.31 & 0.00 & no\\
\addlinespace[2pt]
C0 & 1001 & 33.05 & 5.14 & 20.04 & 0.00 & no\\
C0 & 1002 & 35.09 & 7.12 & 19.49 & 0.00 & no\\
C0 & 1003 & 33.40 & 4.66 & 20.43 & 0.00 & no\\
\addlinespace[2pt]
C1 & 1001 & 33.92 & 4.65 & 21.25 & 0.00 & no\\
C1 & 1002 & 34.92 & 8.03 & 15.36 & 0.00 & no\\
C1 & 1003 & 33.45 & 4.88 & 19.92 & 0.00 & no\\
\addlinespace[2pt]
A1 & 1001 & 33.21 & 4.68 & 20.18 & 0.00 & no\\
A1 & 1002 & 32.88 & 4.31 & 20.39 & 0.00 & no\\
A1 & 1003 & 32.99 & 4.97 & 19.52 & 0.00 & no\\
\addlinespace[2pt]
A2 & 1001 & 32.05 & 3.09 & 18.86 & 0.00 & \textbf{invalid}\\
A2 & 1002 & 33.35 & 5.52 & 17.15 & 0.00 & no\\
A2 & 1003 & 33.46 & 5.94 & 18.74 & 0.00 & no\\
\bottomrule
\end{tabular}\hfill
\begin{tabular}[t]{@{}lrrrrrl@{}}
\toprule
\textbf{Arm} & \textbf{Seed} & \textbf{Clean} & \textbf{AUC} & \textbf{PSNR$_{75}$} & \textbf{Below} & \textbf{Collapse}\\
\midrule
A3 & 1001 & 33.42 & 5.31 & 19.55 & 0.00 & no\\
A3 & 1002 & 33.29 & 5.17 & 19.30 & 0.00 & no\\
A3 & 1003 & 33.51 & 4.76 & 19.70 & 0.00 & no\\
\addlinespace[2pt]
A4 & 1001 & 33.62 & 10.05 & 6.50 & 1.00 & collapse\\
A4 & 1002 & 32.69 & 7.35 & 8.52 & 1.00 & collapse\\
A4 & 1003 & 33.13 & 5.47 & 11.54 & 0.98 & collapse\\
\addlinespace[2pt]
Zero-bias & 1001 & 27.89 & 15.96 & 10.35 & 1.00 & collapse$^{\dagger}$\\
Zero-bias & 1002 & 27.37 & 15.40 & 10.33 & 1.00 & collapse$^{\dagger}$\\
Zero-bias & 1003 & 26.86 & 14.94 & 10.34 & 1.00 & collapse$^{\dagger}$\\
\addlinespace[2pt]
E/E+aug & 1001 & 33.36 & 1.32 & 26.56 & 0.02 & no\\
E/E+aug & 1002 & 33.51 & 1.51 & 25.77 & 0.00 & no\\
E/E+aug & 1003 & 33.78 & 2.20 & 17.68 & 0.02 & no\\
\addlinespace[2pt]
C1+aug & 1001 & 33.32 & 1.67 & 24.74 & 0.00 & no\\
C1+aug & 1002 & 33.49 & 1.45 & 25.95 & 0.00 & no\\
C1+aug & 1003 & 33.29 & 1.66 & 24.84 & 0.00 & no\\
\bottomrule
\end{tabular}
\par\smallskip\parbox{\linewidth}{\scriptsize Clean: PSNR without corruption (dB); AUC: degradation AUC over the Gaussian levels (dB, smaller is more robust); PSNR$_{75}$: mean test PSNR at $\sigma=75$ (noisy input: 12.52~dB); Below: fraction of test radiographs whose output PSNR is below that of the noisy input at $\sigma=75$; collapse if Below $>0.5$. Invalid: clean PSNR not above the identity map (32.58~dB), the validity criterion of the follow-up arms (Section~\ref{supp:validity}); invalid runs are excluded from all summaries and counts. $^{\dagger}$Clean PSNR not above the identity map in a run whose rules had no validity criterion (original arms and the zero-bias control): E/E seed 1001 is kept and flagged; the zero-bias seeds are counted as invalid (Section~\ref{supp:validity}) and shown for completeness. A1--A4: ablations; Zero-bias: zero-bias control.}
\end{table}
\begin{table}[!htbp]
\caption{Per-Seed Results of the Later Follow-Up Runs on JSRT}
\label{tab:supp-seeds-jsrt-a7}
\centering\scriptsize
\setlength{\tabcolsep}{3pt}
\begin{tabular}[t]{@{}lrrrrrl@{}}
\toprule
\textbf{Arm} & \textbf{Seed} & \textbf{Clean} & \textbf{AUC} & \textbf{PSNR$_{75}$} & \textbf{Below} & \textbf{Collapse}\\
\midrule
C0 & 1004 & 34.94 & 6.65 & 18.60 & 0.00 & no\\
C0 & 1005 & 33.16 & 4.51 & 20.47 & 0.00 & no\\
C0 & 1006 & 33.44 & 5.00 & 20.00 & 0.00 & no\\
C0 & 1007 & 32.84 & 4.46 & 20.03 & 0.00 & no\\
C0 & 1008 & 34.80 & 6.59 & 18.77 & 0.00 & no\\
\addlinespace[2pt]
C1 & 1004 & 34.73 & 9.56 & 4.80 & 1.00 & collapse\\
C1 & 1005 & 32.58 & 3.59 & 21.07 & 0.00 & \textbf{invalid}\\
C1 & 1006 & 34.98 & 7.58 & 16.69 & 0.00 & no\\
C1 & 1007 & 35.03 & 8.05 & 15.22 & 0.00 & no\\
C1 & 1008 & 34.70 & 6.64 & 17.97 & 0.00 & no\\
\addlinespace[2pt]
C0\,(L1) & 1001 & 35.49 & 8.31 & 16.87 & 0.00 & no\\
C0\,(L1) & 1002 & 35.38 & 7.27 & 18.48 & 0.00 & no\\
C0\,(L1) & 1003 & 35.14 & 7.58 & 18.51 & 0.00 & no\\
\addlinespace[2pt]
E/E\,(L1) & 1001 & 34.64 & 9.40 & 10.18 & 1.00 & collapse\\
E/E\,(L1) & 1002 & 33.27 & 7.90 & 10.76 & 1.00 & collapse\\
E/E\,(L1) & 1003 & 34.79 & 10.26 & 10.30 & 1.00 & collapse\\
\addlinespace[2pt]
A12 & 1001 & 32.30 & 3.74 & 19.23 & 0.00 & \textbf{invalid}\\
A12 & 1002 & 33.37 & 5.36 & 16.61 & 0.00 & no\\
A12 & 1003 & 34.98 & 7.96 & 16.97 & 0.00 & no\\
A12 & 1004 & 35.15 & 8.09 & 15.64 & 0.00 & no\\
A12 & 1005 & 10.21 & 0.00$^{\ddagger}$ & 10.21 & 1.00 & \textbf{invalid}\\
A12 & 1006 & 35.11 & 7.78 & 16.81 & 0.00 & no\\
\addlinespace[2pt]
C0 (repl.) & 3001 & 34.84 & 6.56 & 19.11 & 0.00 & no\\
C0 (repl.) & 3002 & 34.28 & 6.52 & 18.73 & 0.00 & no\\
C0 (repl.) & 3003 & 33.33 & 5.41 & 19.60 & 0.00 & no\\
C0 (repl.) & 3004 & 35.03 & 7.38 & 18.57 & 0.00 & no\\
C0 (repl.) & 3005 & 33.26 & 4.28 & 20.64 & 0.00 & no\\
\addlinespace[2pt]
C1 (repl.) & 3001 & 33.32 & 4.44 & 20.63 & 0.00 & no\\
C1 (repl.) & 3002 & 33.31 & 4.57 & 20.51 & 0.00 & no\\
C1 (repl.) & 3003 & 33.47 & 4.98 & 20.26 & 0.00 & no\\
C1 (repl.) & 3004 & 34.73 & 6.57 & 17.97 & 0.00 & no\\
C1 (repl.) & 3005 & 35.03 & 7.47 & 16.82 & 0.00 & no\\
\bottomrule
\end{tabular}\hfill
\begin{tabular}[t]{@{}lrrrrrl@{}}
\toprule
\textbf{Arm} & \textbf{Seed} & \textbf{Clean} & \textbf{AUC} & \textbf{PSNR$_{75}$} & \textbf{Below} & \textbf{Collapse}\\
\midrule
A13 & 1001 & 32.90 & 4.27 & 19.13 & 0.00 & no\\
A13 & 1002 & 32.97 & 4.87 & 16.88 & 0.00 & no\\
A13 & 1003 & 33.28 & 4.28 & 19.82 & 0.00 & no\\
\addlinespace[2pt]
A23 & 1001 & 33.32 & 6.89 & 10.45 & 0.98 & collapse\\
A23 & 1002 & 31.50 & 5.82 & 15.68 & 0.00 & \textbf{invalid}\\
A23 & 1003 & 33.14 & 6.13 & 10.59 & 0.98 & collapse\\
A23 & 1004 & 32.95 & 5.72 & 15.11 & 0.00 & no\\
A23 & 1005 & 32.22 & 6.16 & 13.68 & 0.00 & \textbf{invalid}\\
A23 & 1006 & 33.35 & 5.72 & 16.64 & 0.00 & no\\
\addlinespace[2pt]
C0.5 & 1001 & 33.50 & 4.88 & 20.25 & 0.00 & no\\
C0.5 & 1002 & 33.24 & 4.65 & 19.94 & 0.00 & no\\
C0.5 & 1003 & 33.40 & 5.00 & 20.25 & 0.00 & no\\
\addlinespace[2pt]
C2 & 1001 & 32.19 & 4.52 & 19.84 & 0.00 & \textbf{invalid}\\
C2 & 1002 & 34.85 & 6.03 & 17.46 & 0.00 & no\\
C2 & 1003 & 32.91 & 4.86 & 20.01 & 0.00 & no\\
\addlinespace[2pt]
E/E\,(aff.) & 1001 & 34.93 & 10.08 & 11.42 & 1.00 & collapse\\
E/E\,(aff.) & 1002 & 32.73 & 10.88 & 2.28 & 1.00 & collapse\\
E/E\,(aff.) & 1003 & 33.67 & 9.72 & 8.99 & 0.98 & collapse\\
\addlinespace[2pt]
E/E (repl.) & 3001 & 31.88 & 11.76 & 3.13 & 1.00 & \textbf{invalid}\\
E/E (repl.) & 3002 & 32.65 & 5.73 & 14.30 & 0.00 & no\\
E/E (repl.) & 3003 & 33.00 & 8.74 & 7.94 & 1.00 & collapse\\
E/E (repl.) & 3004 & 34.33 & 8.91 & 9.35 & 1.00 & collapse\\
E/E (repl.) & 3005 & 32.97 & 8.98 & 4.07 & 1.00 & collapse\\
\addlinespace[2pt]
E/E+scal.\ (repl.) & 3001 & 32.45 & 7.07 & 11.54 & 0.98 & \textbf{invalid}\\
E/E+scal.\ (repl.) & 3002 & 33.59 & 6.39 & 14.07 & 0.00 & no\\
E/E+scal.\ (repl.) & 3003 & 32.55 & 4.59 & 15.95 & 0.00 & \textbf{invalid}\\
E/E+scal.\ (repl.) & 3004 & 33.02 & 5.34 & 18.33 & 0.00 & no\\
E/E+scal.\ (repl.) & 3005 & 32.97 & 4.88 & 17.49 & 0.00 & no\\
\bottomrule
\end{tabular}
\par\smallskip\parbox{\linewidth}{\scriptsize Columns and validity as in Table~\ref{tab:supp-seeds-jsrt}. C0 and C1: the five added seeds of each. (repl.): the replication on five new seeds, the same in all four arms, fixed before its runs and not pooled with the rows above. (L1): trained on the $L_1$ loss alone, the discriminator never updated. A12, A13 and A23 keep one property (A12 the calibrated initialization, A13 the feature down-scaling, A23 the bias tie); seeds 1004--1006 of A12 and A23 were added later. C0.5 and C2: curvature knob $R=0.5$ and $R=2$. E/E\,(aff.): E/E with affine layer normalization (learnable per-channel scale and shift, identity-initialized). $^{\ddagger}$The AUC is near 0 because the output barely changes with the noise; the run never trained (Section~\ref{supp:deadstart}).}
\end{table}
\begin{table}[!htbp]
\caption{Per-Seed Results on LoDoPaB-CT, DIV2K and fastMRI}
\label{tab:supp-seeds-lodopab}
\centering\scriptsize
\setlength{\tabcolsep}{3pt}
{\footnotesize\itshape (a) LoDoPaB-CT}\par\smallskip
\begin{tabular}[t]{@{}lrrrrrl@{}}
\toprule
\textbf{Arm} & \textbf{Seed} & \textbf{Clean} & \textbf{AUC} & \textbf{PSNR$_{75}$} & \textbf{Below} & \textbf{Collapse}\\
\midrule
E/E & 1001 & 35.27 & 11.06 & 5.40 & 1.00 & collapse\\
E/E & 1002 & 35.23 & 12.08 & 9.69 & 1.00 & collapse\\
E/E & 1003 & 34.97 & 11.75 & 13.43 & 0.23 & no\\
\addlinespace[2pt]
H/E & 1001 & 35.44 & 7.67 & 15.38 & 0.00 & no\\
H/E & 1002 & 35.51 & 7.60 & 17.94 & 0.00 & no\\
H/E & 1003 & 35.40 & 7.50 & 15.64 & 0.00 & no\\
\addlinespace[2pt]
C0 & 1001 & 35.19 & 11.02 & 11.18 & 1.00 & collapse\\
C0 & 1002 & 35.45 & 7.51 & 16.88 & 0.00 & no\\
C0 & 1003 & 35.10 & 8.70 & 15.00 & 0.00 & no\\
C0 & 1004 & 35.55 & 8.07 & 15.95 & 0.00 & no\\
C0 & 1005 & 35.56 & 8.82 & 14.59 & 0.00 & no\\
\addlinespace[2pt]
C0 (repl.) & 3001 & 34.89 & 7.92 & 15.50 & 0.00 & no\\
C0 (repl.) & 3002 & 35.17 & 7.27 & 17.31 & 0.00 & no\\
C0 (repl.) & 3003 & 35.10 & 6.73 & 18.90 & 0.00 & no\\
C0 (repl.) & 3004 & 35.49 & 6.68 & 18.98 & 0.00 & no\\
C0 (repl.) & 3005 & 35.38 & 7.90 & 17.48 & 0.00 & no\\
\bottomrule
\end{tabular}\hfill
\begin{tabular}[t]{@{}lrrrrrl@{}}
\toprule
\textbf{Arm} & \textbf{Seed} & \textbf{Clean} & \textbf{AUC} & \textbf{PSNR$_{75}$} & \textbf{Below} & \textbf{Collapse}\\
\midrule
C1 & 1004 & 35.26 & 5.94 & 20.63 & 0.00 & no\\
C1 & 1005 & 14.06 & 0.00$^{\ddagger}$ & 14.06 & 0.01 & \textbf{invalid}\\
C1 & 1006 & 35.72 & 6.72 & 19.74 & 0.00 & no\\
C1 & 1007 & 35.55 & 8.82 & 12.64 & 0.36 & no\\
C1 & 1008 & 35.31 & 6.64 & 19.76 & 0.00 & no\\
C1 & 1009 & 35.11 & 6.60 & 18.86 & 0.00 & no\\
\addlinespace[2pt]
C0.5 & 1001 & 35.35 & 6.74 & 17.14 & 0.00 & no\\
C0.5 & 1002 & 35.25 & 7.64 & 16.98 & 0.00 & no\\
C0.5 & 1003 & 35.40 & 6.11 & 19.80 & 0.00 & no\\
\addlinespace[2pt]
C2 & 1001 & 35.23 & 6.85 & 19.52 & 0.00 & no\\
C2 & 1002 & 35.52 & 7.14 & 18.97 & 0.00 & no\\
C2 & 1003 & 35.45 & 6.79 & 19.68 & 0.00 & no\\
\addlinespace[2pt]
C1 (repl.) & 3001 & 35.45 & 7.85 & 18.08 & 0.00 & no\\
C1 (repl.) & 3002 & 35.52 & 8.08 & 16.22 & 0.00 & no\\
C1 (repl.) & 3003 & 35.77 & 8.82 & 15.25 & 0.00 & no\\
C1 (repl.) & 3004 & 35.25 & 6.41 & 19.83 & 0.00 & no\\
C1 (repl.) & 3005 & 35.34 & 7.51 & 15.68 & 0.00 & no\\
\bottomrule
\end{tabular}
\par\smallskip\parbox{\linewidth}{\scriptsize Columns as in Table~\ref{tab:supp-seeds-jsrt}, over the 60 test patients (PSNR averaged within patient). Noisy input at $\sigma=75$: 12.55~dB; identity map: 33.84~dB. Below is computed on the fixed sample of five slices per patient (replicate 0). Seeds 1001--1003 of C0 form the first prespecified verdict. C0 seeds 1004--1005 and C1 seeds 1004--1005 were added after C0 seed 1001 collapsed; C1 seed 1006 replaces the invalid seed 1005, declared before its run; C1 seeds 1007--1009 were added after the first two valid C1 seeds had degraded less than every C0 seed. The C0.5 ($R=0.5$) and C2 ($R=2$) seeds come from later sets. C0 (repl.) and C1 (repl.): the paired replication on new seeds, the same in both arms, fixed before its runs and not pooled with the rows above. $^{\ddagger}$The AUC is 0 because the output is constant (saturated at zero) and does not change with the noise; the run never trained (Section~\ref{supp:deadstart}).}
\medskip
{\footnotesize\itshape (b) DIV2K and fastMRI}\par\smallskip
\begin{tabular}[t]{@{}lrrrrrl@{}}
\multicolumn{7}{@{}l}{\emph{DIV2K}}\\
\toprule
\textbf{Arm} & \textbf{Seed} & \textbf{Clean} & \textbf{AUC} & \textbf{PSNR$_{\max}$} & \textbf{Below} & \textbf{Collapse}\\
\midrule
E/E & 1001 & 36.77 & 6.44 & 19.08 & 0.00 & no\\
E/E & 1002 & 35.33 & 5.43 & 20.10 & 0.00 & no\\
E/E & 1003 & 36.22 & 6.06 & 20.55 & 0.00 & no\\
\addlinespace[2pt]
H/E & 1001 & 36.59 & 7.41 & 16.86 & 0.00 & no\\
H/E & 1002 & 36.07 & 6.76 & 17.30 & 0.00 & no\\
H/E & 1003 & 36.85 & 7.62 & 16.74 & 0.00 & no\\
\addlinespace[2pt]
C0 & 1001 & 37.19 & 7.47 & 17.42 & 0.00 & no\\
C0 & 1002 & 37.85 & 8.01 & 17.89 & 0.00 & no\\
C0 & 1003 & 37.40 & 7.03 & 20.64 & 0.00 & no\\
\bottomrule
\end{tabular}\hfill
\begin{tabular}[t]{@{}lrrrrrl@{}}
\multicolumn{7}{@{}l}{\emph{fastMRI}}\\
\toprule
\textbf{Arm} & \textbf{Seed} & \textbf{Clean} & \textbf{AUC} & \textbf{PSNR$_{\max}$} & \textbf{Below} & \textbf{Collapse}\\
\midrule
E/E & 2001 & 29.84 & 11.59 & 11.51 & 1.00 & collapse\\
E/E & 2002 & 29.77 & 13.43 & 10.27 & 1.00 & collapse\\
E/E & 2003 & 29.79 & 13.26 & 9.95 & 1.00 & collapse\\
E/E & 2004 & 29.91 & 11.21 & 13.81 & 0.02 & no\\
E/E & 2005 & 29.87 & 14.72 & 7.49 & 1.00 & collapse\\
\addlinespace[2pt]
H/E & 2001 & 29.91 & 12.49 & 10.98 & 1.00 & collapse\\
H/E & 2002 & 29.90 & 11.60 & 11.81 & 1.00 & collapse\\
H/E & 2003 & 29.66 & 11.71 & 10.66 & 1.00 & collapse\\
H/E & 2004 & 29.93 & 10.31 & 14.37 & 0.27 & no\\
H/E & 2005 & 29.89 & 10.94 & 13.17 & 0.46 & no\\
\bottomrule
\end{tabular}
\par\smallskip\parbox{\linewidth}{\scriptsize DIV2K: 100 test images, Gaussian noise; fastMRI: 100 test volumes (PSNR averaged within volume), Rician noise up to $\sigma=50$, with the AUC levels placed at $\sigma/50$ as recorded by the evaluation code. E/E and H/E: the 28-model comparison; C0: the flat network on DIV2K (descriptive). PSNR$_{\max}$: mean test PSNR at the strongest level (noisy input: DIV2K 12.30~dB at $\sigma=75$; fastMRI 13.00~dB at $\sigma=50$ on the slice sample). Below: as in Table~\ref{tab:supp-seeds-jsrt}, at the strongest level; on fastMRI on the fixed sample of five slices per volume (first noise realization). No validity flag is applied: on DIV2K the clean condition equals the target, so the identity map has no finite PSNR, and the fastMRI runs belong to the 28-model comparison, whose rules had no validity criterion.}
\label{tab:supp-seeds-other}
\end{table}

\subsection{Comparisons}

Table~\ref{tab:supp-comparisons} gives every paired comparison on the degradation AUC and on clean PSNR with both
intervals, and its estimate under the two alternative robustness measures.

\begin{table}[!htbp]
\caption{All Comparisons ``X vs Y'' (dB)}
\label{tab:supp-comparisons}\label{tab:supp-keycomp}\label{tab:supp-alt-all}
\centering\scriptsize
\setlength{\tabcolsep}{3pt}
\fit{\begin{tabular}{@{}llrllrrrllc@{}}
\toprule
\textbf{Task} & \textbf{Comparison} & \multicolumn{3}{c}{\textbf{Degradation AUC}} & \textbf{AUC, $\sigma/75$} & \textbf{Mean PSNR} & \multicolumn{3}{c}{\textbf{Clean PSNR}} & \textbf{Seeds}\\
\cmidrule(lr){3-5}\cmidrule(lr){8-10}
\midrule
JSRT & H/E vs E/E$^{d}$ & +3.84 & [2.20, 4.93] & (0.21, 7.47) & +7.16 & +6.05 & +1.17 & [0.46, 1.71] & ($-$0.33, 2.67) & 3\\
JSRT & C0 vs H/E & +0.48 & [0.07, 1.19] & ($-$1.09, 2.05) & +0.87 & +0.41 & $-$0.20 & [$-$0.72, 0.27] & ($-$1.52, 1.12) & 3\\
JSRT & C0 vs E/E & +4.32 & [3.45, 5.04] & (2.23, 6.41) & +8.04 & +6.46 & +0.97 & [0.30, 1.79] & ($-$0.95, 2.89) & 3\\
JSRT & C0 vs C1 & +0.21 & [$-$0.46, 0.88] & ($-$1.52, 1.94) & +0.56 & +0.06 & $-$0.25 & [$-$0.84, 0.17] & ($-$1.62, 1.12) & 3\\
JSRT & C1 vs H/E & +0.27 & [$-$0.11, 0.61] & ($-$0.64, 1.18) & +0.32 & +0.35 & +0.05 & [$-$0.08, 0.16] & ($-$0.26, 0.36) & 3\\
JSRT & A1 vs C0 & +0.99 & [$-$0.28, 2.74] & ($-$3.05, 5.02) & +1.03 & +0.23 & $-$0.82 & [$-$2.11, 0.13] & ($-$3.90, 2.25) & 3\\
JSRT & A2 vs C0$^{a}$ & +0.16 & [$-$1.35, 1.80] & ($-$18.40, 18.72) & $-$0.15 & $-$0.76 & $-$0.84 & [$-$1.93, 0.10] & ($-$12.35, 10.68) & 2\\
JSRT & A3 vs C0 & +0.56 & [$-$0.18, 1.85] & ($-$2.45, 3.56) & +0.50 & +0.12 & $-$0.44 & [$-$1.72, 0.36] & ($-$3.42, 2.54) & 3\\
JSRT & A4 vs C0 & $-$1.99 & [$-$4.87, $-$0.22] & ($-$8.34, 4.37) & $-$3.97 & $-$3.44 & $-$0.70 & [$-$2.34, 0.53] & ($-$4.53, 3.12) & 3\\
JSRT & A4 vs E/E & +2.33 & [0.17, 3.70] & ($-$2.44, 7.10) & +4.07 & +3.02 & +0.27 & [$-$0.54, 1.31] & ($-$2.20, 2.73) & 3\\
JSRT & E/E+aug vs E/E & +8.28 & [7.07, 9.30] & (5.92, 10.64) & +12.87 & +10.38 & +0.67 & [0.26, 1.11] & ($-$0.27, 1.61) & 3\\
JSRT & E/E+aug vs H/E & +4.44 & [2.61, 6.67] & ($-$0.73, 9.61) & +5.70 & +4.33 & $-$0.50 & [$-$1.23, 0.20] & ($-$2.34, 1.34) & 3\\
JSRT & C1+aug vs E/E+aug & +0.08 & [$-$0.33, 0.52] & ($-$1.01, 1.18) & +0.26 & +0.05 & $-$0.18 & [$-$0.47, 0.01] & ($-$0.81, 0.44) & 3\\
JSRT & C1+aug vs H/E & +4.52 & [3.04, 6.69] & ($-$0.36, 9.41) & +5.97 & +4.38 & $-$0.68 & [$-$1.28, $-$0.24] & ($-$1.98, 0.62) & 3\\
JSRT & C1+aug vs E/E & +8.36 & [7.51, 9.17] & (6.87, 9.86) & +13.13 & +10.42 & +0.49 & [0.07, 1.02] & ($-$0.63, 1.61) & 3\\
JSRT & Zero-bias control vs E/E$^{f}$ & $-$5.48 & [$-$6.31, $-$4.50] & ($-$6.51, $-$4.45) & -- & -- & $-$5.50 & [$-$6.76, $-$4.21] & ($-$7.39, $-$3.62) & 3\\
JSRT & Zero-bias control vs H/E$^{f}$ & $-$9.32 & [$-$11.01, $-$7.16] & ($-$13.52, $-$5.11) & -- & -- & $-$6.67 & [$-$7.95, $-$5.53] & ($-$8.16, $-$5.19) & 3\\
JSRT & C0 vs C1, eight seeds$^{h}$ & +1.40 & [0.33, 2.52] & ($-$0.09, 2.88) & +2.25 & +1.11 & $-$0.60 & [$-$1.32, 0.00] & ($-$1.49, 0.29) & 7\\
JSRT & C0 vs H/E, all C0 seeds$^{i}$ & +0.60 & [$-$1.05, 2.67] & ($-$3.62, 4.83) & +0.95 & +0.51 & $-$0.21 & [$-$1.10, 0.65] & ($-$1.49, 1.07) & 8\,/\,3\\
JSRT & C0\,(L1) vs E/E\,(L1) & +1.47 & [0.64, 2.63] & ($-$1.18, 4.11) & +2.53 & +3.03 & +1.11 & [0.39, 2.00] & ($-$1.08, 3.29) & 3\\
JSRT & C0\,(L1) vs C0 & $-$2.08 & [$-$3.35, $-$0.18] & ($-$6.14, 1.98) & $-$2.58 & $-$0.84 & +1.49 & [0.33, 2.54] & ($-$1.06, 4.04) & 3\\
JSRT & E/E\,(L1) vs E/E & +0.77 & [$-$0.96, 2.53] & ($-$3.66, 5.21) & +2.93 & +2.58 & +1.35 & [0.07, 2.44] & ($-$1.48, 4.19) & 3\\
JSRT & A12 vs C0, first set$^{j}$ & $-$0.77 & [$-$3.52, 1.95] & ($-$33.48, 31.94) & -- & -- & $-$0.07 & [$-$1.93, 1.77] & ($-$21.82, 21.67) & 2\\
JSRT & A13 vs C0 & +1.16 & [0.40, 2.15] & ($-$1.23, 3.56) & +0.96 & +0.33 & $-$0.80 & [$-$2.04, $-$0.05] & ($-$3.68, 2.09) & 3\\
JSRT & A23 vs C0, first set$^{j}$ & $-$1.61 & [$-$1.84, $-$1.41] & ($-$2.80, $-$0.42) & -- & -- & +0.01 & [$-$0.33, 0.35] & ($-$3.41, 3.43) & 2\\
JSRT & C0.5 vs C0 & +0.80 & [$-$0.32, 2.38] & ($-$2.89, 4.48) & +0.83 & +0.38 & $-$0.47 & [$-$1.78, 0.44] & ($-$3.52, 2.59) & 3\\
JSRT & C0.5 vs C1 & +1.01 & [$-$0.22, 3.31] & ($-$4.08, 6.10) & +1.38 & +0.44 & $-$0.72 & [$-$1.62, $-$0.08] & ($-$2.82, 1.38) & 3\\
JSRT & A12 vs C0, all valid seeds$^{l}$ & $-$1.44 & [$-$3.09, 0.68] & ($-$5.06, 2.18) & $-$1.99 & $-$1.26 & +0.44 & [$-$0.96, 1.66] & ($-$2.09, 2.96) & 4\\
JSRT & A23 vs C0, all valid seeds$^{l}$ & $-$0.75 & [$-$1.64, 0.38] & ($-$2.67, 1.16) & $-$1.73 & $-$1.70 & $-$0.51 & [$-$1.51, 0.14] & ($-$2.11, 1.08) & 4\\
JSRT & C2 vs C0$^{j}$ & +0.44 & [$-$0.27, 1.18] & ($-$7.91, 8.79) & +0.28 & +0.02 & $-$0.37 & [$-$0.59, $-$0.19] & ($-$1.89, 1.16) & 2\\
JSRT & C2 vs C1$^{j}$ & +1.00 & [$-$0.06, 2.08] & ($-$11.61, 13.61) & +1.33 & +0.80 & $-$0.31 & [$-$0.65, $-$0.02] & ($-$3.16, 2.55) & 2\\
JSRT & E/E\,(aff.) vs E/E & $-$0.27 & [$-$0.55, 0.15] & ($-$1.05, 0.51) & +0.84 & +0.91 & +0.90 & [$-$0.50, 2.56] & ($-$3.14, 4.93) & 3\\
JSRT & E/E\,(aff.) vs C0 & $-$4.59 & [$-$5.23, $-$3.81] & ($-$6.37, $-$2.81) & $-$7.20 & $-$5.54 & $-$0.07 & [$-$2.26, 1.79] & ($-$5.45, 5.30) & 3\\
JSRT & C0 vs C1 (replication)$^{o}$ & $-$0.42 & [$-$1.81, 1.46] & ($-$3.09, 2.25) & -- & $-$0.25 & +0.18 & [$-$0.90, 1.10] & ($-$1.39, 1.74) & 5\\
JSRT & E/E+scal.\ vs E/E (replication)$^{o}$ & +2.34 & [$-$0.62, 4.11] & ($-$4.15, 8.82) & -- & +2.74 & $-$0.13 & [$-$1.24, 0.88] & ($-$2.96, 2.70) & 3\\
JSRT & E/E+scal.\ vs C0 (replication)$^{o}$ & +0.52 & [$-$0.57, 1.95] & ($-$2.87, 3.91) & -- & $-$0.60 & $-$1.00 & [$-$1.94, $-$0.32] & ($-$3.20, 1.21) & 3\\
JSRT & C0 vs E/E (replication)$^{o}$ & +2.19 & [0.18, 4.10] & ($-$1.59, 5.97) & -- & +3.62 & +0.74 & [0.29, 1.33] & ($-$0.25, 1.72) & 4\\
JSRT & C1 vs E/E (replication)$^{o}$ & +2.19 & [1.30, 3.26] & (0.36, 4.03) & -- & +3.73 & +0.89 & [0.39, 1.69] & ($-$0.34, 2.13) & 4\\
\addlinespace[3pt]
DIV2K & H/E vs E/E$^{d}$ & $-$1.28 & [$-$1.59, $-$0.97] & ($-$1.92, $-$0.65) & $-$1.95 & $-$1.13 & +0.40 & [$-$0.15, 0.83] & ($-$0.77, 1.56) & 3\\
DIV2K & C0 vs H/E & $-$0.24 & [$-$1.22, 0.57] & ($-$2.56, 2.07) & +0.06 & +0.79 & +0.98 & [0.51, 1.73] & ($-$0.73, 2.69) & 3\\
DIV2K & C0 vs E/E & $-$1.52 & [$-$2.51, $-$0.90] & ($-$3.75, 0.70) & $-$1.89 & $-$0.34 & +1.37 & [0.45, 2.45] & ($-$1.22, 3.96) & 3\\
\addlinespace[3pt]
LoDoPaB-CT & H/E vs E/E$^{d}$ & +4.04 & [3.41, 4.47] & (2.63, 5.45) & +5.91 & +4.80 & +0.29 & [0.16, 0.43] & (0.04, 0.55) & 3\\
LoDoPaB-CT & C0 vs H/E$^{b}$ & $-$1.48 & [$-$3.34, 0.08] & ($-$5.81, 2.84) & $-$1.91 & $-$1.81 & $-$0.20 & [$-$0.32, $-$0.07] & ($-$0.48, 0.08) & 3\\
LoDoPaB-CT & C0 vs E/E$^{b}$ & +2.55 & [0.05, 4.55] & ($-$3.17, 8.28) & +4.01 & +2.99 & +0.09 & [$-$0.06, 0.23] & ($-$0.28, 0.47) & 3\\
LoDoPaB-CT & C0 vs C1, matched$^{c}$ & $-$2.13 & [$-$2.22, $-$2.05] & -- & -- & -- & +0.29 & [0.23, 0.36] & -- & 1\\
LoDoPaB-CT & C0 vs C1 (unpaired)$^{g}$ & $-$1.88 & [$-$3.26, $-$0.56] & ($-$3.67, $-$0.09) & $-$2.72 & $-$2.16 & $-$0.02 & [$-$0.29, 0.23] & ($-$0.36, 0.31) & 5\,/\,5\\
LoDoPaB-CT & C1 vs H/E (unpaired)$^{m}$ & +0.65 & [$-$0.34, 1.34] & ($-$0.71, 2.00) & -- & +0.74 & $-$0.06 & -- & -- & 5\,/\,3\\
LoDoPaB-CT & C0 vs C1 (replication)$^{n}$ & +0.43 & [$-$0.28, 1.34] & ($-$0.86, 1.72) & -- & +0.24 & $-$0.26 & [$-$0.56, 0.05] & ($-$0.74, 0.23) & 5\\
LoDoPaB-CT & C0.5 vs C0 & +2.25 & [$-$0.12, 4.27] & ($-$3.28, 7.77) & +3.05 & +2.58 & +0.09 & [$-$0.19, 0.30] & ($-$0.55, 0.72) & 3\\
LoDoPaB-CT & C0.5 vs C1$^{k}$ & +0.11 & [$-$0.95, 1.27] & ($-$1.52, 1.75) & +0.07 & +0.03 & $-$0.06 & [$-$0.27, 0.14] & ($-$0.36, 0.24) & 3\,/\,5\\
LoDoPaB-CT & C2 vs C0 & +2.15 & [0.38, 4.14] & ($-$2.60, 6.90) & +3.15 & +2.65 & +0.15 & [0.01, 0.34] & ($-$0.23, 0.54) & 3\\
LoDoPaB-CT & C2 vs C1$^{k}$ & +0.01 & [$-$0.71, 1.01] & ($-$1.33, 1.36) & +0.17 & +0.10 & +0.01 & [$-$0.24, 0.24] & ($-$0.33, 0.35) & 3\,/\,5\\
\addlinespace[3pt]
fastMRI & H/E vs E/E$^{d,e}$ & +1.43 & [0.10, 2.80] & ($-$0.66, 3.53) & -- & -- & +0.02 & [$-$0.06, 0.09] & ($-$0.10, 0.14) & 5\\
\bottomrule
\end{tabular}}
\par\smallskip\begin{minipage}{0.95\linewidth}\footnotesize Estimate, 95\% crossed-bootstrap interval [brackets] and 95\% crossed random-effects interval (parentheses); paired over the shared seeds unless marked unpaired; positive values favor X. Seeds: paired seeds, or the seeds of each arm (X\,/\,Y) where unpaired. For the AUC, ``X vs Y'' is the AUC of Y minus that of X, so positive values mean that X degrades less; the main text states the same contrasts as ``X degraded $d$~dB less (or more) than Y'', with intervals of the stated quantity. AUC, $\sigma/75$ and Mean PSNR: the AUC with the levels at the spacing of the written plan and the mean absolute PSNR over $\sigma>0$ (post hoc; intervals in Table~\ref{tab:supp-sens-measures}(b)); --: not computed. Contrasts with the Euclidean baselines and with the pooled E/E seeds: Table~\ref{tab:supp-euclid-comp}. JSRT: 50 test radiographs; DIV2K: 100 test images; LoDoPaB-CT: 60 test patients. $^{a}$Valid seeds 1002--1003 only; seed 1001 failed the validity criterion. With two seeds the random-effects interval has about one degree of freedom. $^{b}$First prespecified LoDoPaB-CT contrast, seeds 1001--1003; undecided. $^{c}$Seeds shared by valid C0 and C1 runs among 1004--1005, descriptive; no random-effects interval with one seed. $^{d}$The 28-model comparison, from its prespecified analysis (as in the main text). $^{e}$fastMRI: Rician noise, 100 test volumes, five seeds. $^{f}$All seeds fail the validity criterion (Section~\ref{supp:validity}); reported for completeness, no conclusion is drawn from these rows. $^{g}$Prespecified contrast of a set added after interim results: C0 seeds 1001--1005 against the valid C1 seeds 1004 and 1006--1009. The arms share only seed 1004, so the crossed bootstrap resamples seeds independently within each arm (Section~\ref{supp:protocol}). $^{h}$Five added seeds per arm: the seven seeds with valid runs of both arms (C1 seed 1005 invalid). $^{i}$Unpaired crossed bootstrap over the eight C0 and three H/E seeds; sensitivity analysis. $^{j}$Two valid seeds; with two seeds the random-effects interval has about one degree of freedom. $^{k}$Unpaired; the arms share no seed. $^{l}$A12 and A23 on their valid seeds among 1001--1006 (1004--1006 added later), paired with C0 over the shared seeds (four each). $^{m}$Post hoc; the arms share no seed. $^{n}$Paired replication on five new seeds, fixed before its runs and not pooled with the unpaired contrast of the earlier runs (Table~\ref{tab:supp-seeds-lodopab}(a)). $^{o}$Replication on five new seeds per arm, fixed before its runs and not pooled with the earlier runs; paired over the seeds valid in both arms (Table~\ref{tab:supp-seeds-jsrt-a7}). C2: curvature knob $R=2$; E/E\,(aff.): E/E with affine layer normalization.\end{minipage}
\end{table}

\subsection{The Property Design}

Table~\ref{tab:supp-r2-factorial} gives the $2^3$ design over the bias tie, the feature down-scaling and the
calibrated initialization. With all eight C0 seeds, no valid seed with the down-scaling or the calibration
collapsed (0 of 23). Counting invalid seeds, with C0 on seeds 1001--1003, collapse occurred in 5 of 9 seeds with neither and in 1 of 21 with
either; the added collapse is a stalled A12 run that never trained.

\begin{table}[!htbp]
\caption{The $2^3$ Property Design on JSRT: Collapse and Cell Means (Post Hoc Reading)}
\label{tab:supp-r2-factorial}
\centering\footnotesize
\fit{\begin{tabular}{@{}lcccccccc@{}}
\toprule
\textbf{Arm} & \textbf{Bias tie} & \textbf{Down-scaling} & \textbf{Calibration} & \textbf{Valid seeds} & \textbf{Collapsed} & \textbf{AUC} & \textbf{PSNR, $\sigma=75$} & \textbf{Clean PSNR}\\
\midrule
C0 & $\checkmark$ & $\checkmark$ & $\checkmark$ & 3 & 0 & 5.64 & 19.99 & 33.85\\
A1 (no bias tie) & -- & $\checkmark$ & $\checkmark$ & 3 & 0 & 4.65 & \textbf{20.03} & 33.02\\
A2 (no down-scaling) & $\checkmark$ & -- & $\checkmark$ & 2 & 0 & 5.73 & 17.94 & 33.41\\
A3 (no calibration) & $\checkmark$ & $\checkmark$ & -- & 3 & 0 & 5.08 & 19.52 & 33.41\\
A12 (calibration only) & -- & -- & $\checkmark$ & 4 & 0 & 7.30 & 16.51 & \textbf{34.65}\\
A13 (down-scaling only) & -- & $\checkmark$ & -- & 3 & 0 & \textbf{4.47} & 18.61 & 33.05\\
A23 (bias tie only) & $\checkmark$ & -- & -- & 4 & 2 & 6.12 & 13.20 & 33.19\\
A4 (none) & -- & -- & -- & 3 & 3 & 7.63 & 8.85 & 33.15\\
\bottomrule
\end{tabular}}
\par\smallskip\begin{minipage}{0.95\linewidth}\footnotesize Bold: best cell mean per column (lowest AUC, highest
PSNR); not a significance claim. C0 on seeds 1001--1003; A12 and A23 on seeds 1001--1006 (1004--1006 added later); invalid runs excluded. Collapse occurred only in the two cells lacking both
the down-scaling and the calibration (5 of 7 valid seeds) and never in a cell
with either (0 of 18; descriptive Fisher exact $p=4.0\times10^{-4}$, not a test of a
prespecified hypothesis, because the rule was read after the data were seen), nor in the five C0 seeds 1004--1008.
The rule ``collapse if and only if both are absent'' fits 23 of 25 valid seeds. Two added A23 seeds did not collapse, so the rule fails the check fixed before those seeds ran. Rules
based on one property fit fewer seeds: 17 (calibration), 17 (down-scaling) and 13 of 25 (bias tie). Effects (with the factor minus without,
unweighted cell means, bootstrap over seeds within cells; b bias tie, d down-scaling, i calibration, bd and di
interactions (cell means multiplied by the product of the $\pm1$ codes, summed and divided by 4); for the AUC negative means less degradation): AUC: b: $-$0.37 [$-$1.06, 0.32]; d: $-$1.73 [$-$2.42, $-$1.04]; i: 0.00 [$-$0.69, 0.68]; bd: 1.17 [0.51, 1.86]; di: 0.36 [$-$0.31, 1.07]; PSNR at $\sigma=75$: b: 1.66 [0.65, 2.68]; d: 5.41 [4.39, 6.38]; i: 3.57 [2.54, 4.58]; bd: $-$1.23 [$-$2.24, $-$0.22]; di: $-$2.63 [$-$3.61, $-$1.60].\end{minipage}
\end{table}

\subsection{Euclidean Baselines}\label{supp:euclid-more}

Three arms were added to E/E on JSRT, with five seeds each: a standard U-Net, E/E (std.); E/E with the feature
down-scaling, E/E+scal.; and E/E with a calibrated initialization, E/E+calib.\ (definitions:
Table~\ref{tab:supp-arms-def}; readings and outcomes: Table~\ref{tab:supp-blocks}). Five seeds each were also added
to E/E and E/E+aug on JSRT and to E/E on LoDoPaB-CT; they are pooled with the original seeds because the
re-evaluated seed-1001 checkpoints reproduced the stored per-image PSNR (largest difference 0.0~dB), the condition
fixed for pooling. Tables~\ref{tab:supp-euclid-seeds}--\ref{tab:supp-euclid-comp} give every run and contrast.
E/E (std.) differs from E/E (aff.) in the residual output and in the learning rate, whose roles are not separated.
E/E+calib.\ has \eucCalibValid\ valid seeds, so its reading is \emph{undecided}. Pooled over both tasks, E/E
collapsed in 10 of 15 seeds and H/E in 0 of 6 (Fisher exact $p=0.012$; 0.014 without seed 1001; descriptive).

\begin{table}[!htbp]
\begin{minipage}[t]{0.49\linewidth}
\caption{Euclidean Baselines on Bone Suppression: Per Seed}\label{tab:supp-euclid-seeds}
\centering\scriptsize
\setlength{\tabcolsep}{2pt}
\fit{\begin{tabular}{@{}llcccccc@{}}
\toprule
\textbf{Arm} & \textbf{Seed} & \textbf{Clean} & \textbf{Below} & \textbf{Coll.} & \textbf{AUC} & \textbf{PSNR$_{75}$} & \textbf{Mean}\\
\midrule
E/E (std.) & 1001 & 34.60 & 0.00 & no & 11.44 & 13.0 & 21.62\\
 & 1002 & 34.90 & 0.00 & no & 11.83 & 12.7 & 21.49\\
 & 1003 & 34.96 & 0.00 & no & 11.85 & 12.6 & 21.52\\
 & 1004 & 35.12 & 0.00 & no & 12.27 & 12.6 & 21.24\\
 & 1005 & 35.18 & 0.00 & no & 12.09 & 12.6 & 21.48\\
\addlinespace
E/E+scal. & 1001 & 33.01 & 0.00 & no & 4.52 & 18.0 & 27.41\\
 & 1002 & 33.27 & 0.00 & no & 4.77 & 17.6 & 27.39\\
 & 1003 & 33.70 & 0.00 & no & 5.51 & 18.5 & 27.11\\
 & 1004 & 33.37 & 0.00 & no & 6.30 & 15.0 & 25.77\\
 & 1005 & 33.19 & 0.00 & no & 5.34 & 15.4 & 26.58\\
\addlinespace
E/E+calib. & 1001 & 33.34 & 0.00 & no & 5.79 & 17.4 & 26.42\\
 & 1002 & 33.54 & 0.00 & no & 4.95 & 18.3 & 27.51\\
 & 1003 & 10.21 & 1.00 & invalid & 0.00 & 10.2 & 10.21\\
 & 1004 & 32.41 & 0.00 & invalid & 3.13 & 19.4 & 28.34\\
 & 1005 & 32.69 & 0.00 & no & 5.12 & 18.1 & 26.53\\
\midrule
C0 (mean) & 1001--1008 & 33.84 & -- & 0/8 & 5.52 & 19.7 & 27.32\\
\bottomrule
\end{tabular}}\\[3pt]
\parbox{0.95\linewidth}{\scriptsize Bone suppression (JSRT), Gaussian noise; PSNR in dB. Clean: clean test PSNR; the identity map gives 32.58~dB, and a run at or below it is invalid (excluded, not replaced). Below: fraction of test images whose output is worse than the noisy input at $\sigma=75$; Coll.: collapsed (fraction above 0.5). AUC: degradation AUC, levels spaced $j/7$ (smaller is more robust). PSNR$_{75}$: mean PSNR at $\sigma=75$. Mean: mean absolute PSNR over $\sigma>0$. E/E+calib.: seed 1003 did not train, with 10.21~dB at every level; seed 1004 fit clean images below the identity map.}
\end{minipage}\hfill
\begin{minipage}[t]{0.49\linewidth}
\caption{Original Euclidean Arms With Added Seeds: Per Seed}\label{tab:supp-euclid-more}
\centering\scriptsize
\setlength{\tabcolsep}{2pt}
\fit{\begin{tabular}{@{}llcccccc@{}}
\toprule
\textbf{Arm} & \textbf{Seed} & \textbf{Clean} & \textbf{Below} & \textbf{Coll.} & \textbf{AUC} & \textbf{PSNR$_{75}$} & \textbf{Mean}\\
\midrule
E/E, JSRT & 1001$^{\ast}$ & 32.25 & 1.00 & yes & 10.19 & 2.4 & 19.92\\
 & 1002$^{\ast}$ & 33.26 & 1.00 & yes & 10.49 & 3.0 & 20.61\\
 & 1003$^{\ast}$ & 33.12 & 1.00 & yes & 9.19 & 2.6 & 21.75\\
 & 1004 & 33.58 & 1.00 & yes & 9.75 & 9.4 & 22.11\\
 & 1005 & 32.75 & 0.98 & yes & 8.53 & 9.2 & 22.53\\
 & 1006 & 32.33 & 1.00 & invalid & 14.31 & 2.3 & 15.87\\
 & 1007 & 32.76 & 0.00 & no & 9.36 & 13.2 & 22.01\\
 & 1008 & 33.07 & 1.00 & yes & 10.43 & 3.0 & 20.50\\
\addlinespace
E/E+aug, JSRT & 1001$^{\ast}$ & 33.36 & 0.02 & no & 1.32 & 26.6 & 31.55\\
 & 1002$^{\ast}$ & 33.51 & 0.00 & no & 1.51 & 25.8 & 31.45\\
 & 1003$^{\ast}$ & 33.78 & 0.02 & no & 2.20 & 17.7 & 30.43\\
 & 1004 & 34.42 & 0.00 & no & 1.56 & 26.7 & 32.31\\
 & 1005 & 33.70 & 0.00 & no & 1.99 & 21.1 & 30.81\\
 & 1006 & 33.52 & 0.00 & no & 1.68 & 24.5 & 31.19\\
 & 1007 & 34.11 & 0.00 & no & 2.20 & 21.3 & 31.00\\
 & 1008 & 33.52 & 0.00 & no & 1.70 & 24.3 & 31.15\\
\addlinespace
E/E, LoDoPaB-CT & 1001$^{\ast}$ & 35.27 & 1.00 & yes & 11.06 & 5.4 & 22.07\\
 & 1002$^{\ast}$ & 35.23 & 1.00 & yes & 12.08 & 9.7 & 21.32\\
 & 1003$^{\ast}$ & 34.97 & 0.23 & no & 11.75 & 13.4 & 21.68\\
 & 1004 & 34.51 & 0.00 & no & 11.71 & 14.7 & 21.39\\
 & 1005 & 33.88 & 1.00 & yes & 11.95 & 7.9 & 20.08\\
 & 1006 & 35.35 & 1.00 & yes & 12.91 & 9.5 & 20.59\\
 & 1007 & 35.22 & 0.00 & no & 11.41 & 14.7 & 22.34\\
 & 1008 & 34.24 & 0.18 & no & 11.89 & 13.5 & 20.87\\
\bottomrule
\end{tabular}}\\[3pt]
\parbox{0.95\linewidth}{\scriptsize Columns as in Table~\ref{tab:supp-euclid-seeds}; LoDoPaB-CT over the 60 test patients, identity map 33.84~dB (JSRT 32.58~dB). $^\ast$Seeds of the original comparison (E/E) or of the first augmentation set (E/E+aug), also listed in Tables~\ref{tab:supp-seeds-jsrt} and~\ref{tab:supp-seeds-lodopab}. The original E/E seeds are kept as in the 28-model comparison, whose plan had no validity rule; added seeds follow the rule.}
\end{minipage}
\end{table}

\begin{table}[!htbp]
\caption{Euclidean Baselines: Comparisons}\label{tab:supp-euclid-comp}
\centering\scriptsize
\setlength{\tabcolsep}{2.5pt}
\begin{tabular}{@{}lcccccc@{}}
\toprule
\textbf{X vs Y} & \textbf{$n$} & \textbf{Measure} & \textbf{Est.} & \textbf{Bootstrap 95\%} & \textbf{Random eff.\ 95\%} & \textbf{$\sigma/75$}\\
\midrule
E/E (std.) vs E/E & 5 & AUC & $-$2.26 & [$-$3.13, $-$1.41] & ($-$3.44, $-$1.08) & $-$0.38\\
 &  & Mean PSNR & +0.09 & [$-$0.79, 1.03] & ($-$1.37, 1.54) & \\
 &  & Clean & +1.96 & [1.49, 2.45] & (1.40, 2.51) & \\
E/E (std.) vs E/E, valid seeds & 4 & AUC & $-$2.52 & [$-$3.36, $-$1.63] & ($-$3.86, $-$1.17) & $-$0.91\\
 &  & Mean PSNR & $-$0.32 & [$-$0.97, 0.47] & ($-$1.69, 1.05) & \\
 &  & Clean & +1.86 & [1.40, 2.38] & (1.25, 2.47) & \\
E/E (std.) vs C0 & 5 & AUC & $-$6.28 & [$-$7.29, $-$5.28] & ($-$7.69, $-$4.87) & $-$7.36\\
 &  & Mean PSNR & $-$5.83 & [$-$6.29, $-$5.38] & ($-$6.40, $-$5.26) & \\
 &  & Clean & +1.02 & [0.22, 1.85] & ($-$0.16, 2.20) & \\
\midrule
E/E+scal. vs E/E & 5 & AUC & +4.34 & [3.39, 5.34] & (2.81, 5.88) & +6.84\\
 &  & Mean PSNR & +5.47 & [4.18, 6.78] & (3.41, 7.52) & \\
 &  & Clean & +0.32 & [$-$0.02, 0.64] & ($-$0.18, 0.81) & \\
E/E+scal. vs E/E, valid seeds & 4 & AUC & +4.01 & [3.25, 5.18] & (2.19, 5.83) & +6.19\\
 &  & Mean PSNR & +4.96 & [3.83, 6.18] & (2.74, 7.18) & \\
 &  & Clean & +0.21 & [$-$0.12, 0.53] & ($-$0.37, 0.78) & \\
E/E+scal. vs C0 & 5 & AUC & +0.33 & [$-$0.60, 1.43] & ($-$1.30, 1.96) & $-$0.14\\
 &  & Mean PSNR & $-$0.45 & [$-$1.14, 0.24] & ($-$1.55, 0.65) & \\
 &  & Clean & $-$0.62 & [$-$1.44, 0.13] & ($-$1.85, 0.61) & \\
\midrule
E/E+calib. vs E/E & 3 & AUC & +4.45 & [3.45, 5.51] & (1.88, 7.03) & +7.19\\
 &  & Mean PSNR & +5.80 & [4.04, 6.93] & (1.97, 9.62) & \\
 &  & Clean & +0.44 & [$-$0.02, 1.05] & ($-$1.03, 1.91) & \\
E/E+calib. vs E/E, valid seeds & 2 & AUC & +4.48 & [3.29, 5.69] & ($-$8.59, 17.55) & +6.90\\
 &  & Mean PSNR & +5.45 & [3.87, 7.05] & ($-$12.53, 23.42) & \\
 &  & Clean & +0.11 & [$-$0.13, 0.33] & ($-$2.61, 2.84) & \\
E/E+calib. vs C0 & 3 & AUC & +0.31 & [$-$0.69, 2.08] & ($-$3.73, 4.34) & $-$0.12\\
 &  & Mean PSNR & $-$0.38 & [$-$1.20, 0.63] & ($-$2.74, 1.99) & \\
 &  & Clean & $-$0.58 & [$-$1.50, 0.27] & ($-$2.90, 1.75) & \\
\midrule
\multicolumn{7}{@{}l}{\emph{Original Euclidean arms with their added seeds (Table~\ref{tab:supp-euclid-more})}}\\
C0 vs E/E & 7 & AUC & +4.12 & [3.57, 4.65] & (3.42, 4.81) & +7.04\\
 &  & Mean PSNR & +5.95 & [5.38, 6.51] & (5.24, 6.65) & \\
 &  & Clean & +0.93 & [0.44, 1.46] & (0.26, 1.59) & \\
C0 vs E/E, valid seeds & 6 & AUC & +3.96 & [3.44, 4.47] & (3.25, 4.67) & +6.68\\
 &  & Mean PSNR & +5.76 & [5.24, 6.26] & (5.11, 6.41) & \\
 &  & Clean & +0.95 & [0.39, 1.57] & (0.13, 1.76) & \\
E/E+aug vs E/E & 7 & AUC & +7.92 & [7.10, 8.76] & (6.93, 8.92) & +11.73\\
 &  & Mean PSNR & +9.89 & [8.87, 10.90] & (8.67, 11.12) & \\
 &  & Clean & +0.80 & [0.51, 1.11] & (0.44, 1.16) & \\
C0 vs E/E, low-dose CT & 5 & AUC & +2.89 & [1.36, 4.00] & (0.77, 5.00) & +4.08\\
 &  & Mean PSNR & +3.76 & [1.93, 5.12] & (1.22, 6.31) & \\
 &  & Clean & +0.60 & [0.07, 1.22] & ($-$0.31, 1.51) & \\
\bottomrule
\end{tabular}\\[3pt]
\parbox{0.95\linewidth}{\scriptsize Paired over the seeds both arms share ($n$). Positive values favor X: for the AUC, X degraded less; for the mean and clean PSNR, X scored higher. Bootstrap: 95\% crossed bootstrap over seeds and test images, which decides the readings; random effects: the wider seed-level interval. $\sigma/75$: the AUC estimate with the levels at the spacing of the written plan. E/E includes its added seeds (Table~\ref{tab:supp-euclid-more}). E/E, valid seeds: without the original E/E seed whose clean PSNR is below the identity map (seeds 1002, 1003, 1004, 1005, 1007, 1008). Bone suppression unless stated.}
\end{table}
\section{Sensitivity Analyses (Post Hoc)}\label{supp:sensitivity}
\newif\ifbonemetric
\newcommand{\sensDeltaHigh}{1.9}
\newcommand{\sensDeltaLow}{1.10}
\newcommand{\sensDeltaClause}{The readings that change at the stricter margin are C0 vs H/E under the bootstrap interval, from retained and equivalent to retained; C0 vs C1 under the random-effects interval, from retained to undecided; C1 vs H/E under the random-effects interval, from matched (equivalent) to undecided; A2 vs C0 under the bootstrap interval, from not necessary to undecided; and C1+aug vs E/E+aug under the random-effects interval, from subsumed to undecided}
\newcommand{\sensCHeRElo}{$-$1.09}
\newcommand{\sensAbsJsrtCHe}{0.41~dB higher than H/E ($-$0.56 to 1.82)}
\newcommand{\sensAbsJsrtCEe}{6.46~dB higher than E/E (5.99 to 7.00)}
\newcommand{\sensAbsCtCHe}{1.81~dB lower than H/E ($-$3.86 to $-$0.04)}
\newcommand{\sensAbsCtNote}{the bootstrap interval excludes zero and the random-effects interval does not}
\newcommand{\sensSigJsrtCHe}{degraded 0.87~dB less than H/E (0.10 to 2.25)}
\newcommand{\sensSigCtCHe}{degraded 1.91~dB more than H/E ($-$4.21 to 0.01)}
\newcommand{\sensSignAgree}{37 of 40}
\newcommand{\sensSignOdd}{A2 vs C0 on JSRT; E/E\,(aff.) vs E/E on JSRT; and C0 vs H/E on DIV2K}
\newcommand{\sensFisherJsrt}{0.10}
\newcommand{\sensFisherCt}{0.40}
\newcommand{\sensFisherAfour}{0.10}
\newcommand{\sensCPthreeLo}{0.29}
\newcommand{\sensThrClause}{At $\sigma=75$, the counts are the same at all three thresholds except for C1 on LoDoPaB-CT (1/5 at 0.25, 0/5 at 0.5, 0/5 at 0.75)}
\newcommand{\sensFiftyClause}{At $\sigma=50$, the prespecified threshold gives the same counts as at $\sigma=75$ except for A4 on JSRT (1/3 at $\sigma=50$ against 3/3 at $\sigma=75$) and E/E on LoDoPaB-CT (3/3 at $\sigma=50$ against 2/3 at $\sigma=75$)}
\newcommand{\sensPoisEE}{3 of 3 E/E seeds on JSRT and 3 of 3 on LoDoPaB-CT}
\newcommand{\sensPoisAfour}{1 of 3}
\newcommand{\sensPoisCzeroCt}{1 of 5}
\newcommand{\sensPoisHeEe}{2.12~dB less than E/E on JSRT and 3.85~dB less on LoDoPaB-CT}
\newcommand{\sensPoisCHe}{0.22~dB less than H/E on JSRT ($-$0.05 to 0.59) and 1.61~dB more on LoDoPaB-CT ($-$3.73 to 0.10)}
\newcommand{\sensSpeckleMax}{0.80}
\newcommand{\sensPhotoJsrt}{0.45 to 0.97}
\newcommand{\sensPhotoJsrtBoot}{7 of 8}
\newcommand{\sensPhotoJsrtRE}{0 of 8}
\newcommand{\sensPhotoCtMax}{0.23}
\newcommand{\sensAugRange}{0.01 to 2.72}
\newcommand{\sensDivRange}{0.25 to 1.54}
\newcommand{\boneTauSeventy}{1}
\newcommand{\boneTauEighty}{3}
\newcommand{\boneTauNinety}{7}
\newcommand{\boneRegionMean}{20\%}
\newcommand{\boneRegionRange}{9\% to 28\%}
\newcommand{\boneWholeImages}{JPCLN031}
\newcommand{\boneExclZero}{0.01}
\newcommand{\boneExclSev}{0.32}
\newcommand{\boneNoisy}{5.53}
\newcommand{\boneSevEE}{18.51}
\newcommand{\boneSevHeAug}{0.80}
\newcommand{\boneCleanEE}{0.61}
\newcommand{\boneCleanHE}{0.45}
\newcommand{\boneCleanCzero}{0.50}
\newcommand{\boneCleanCone}{0.45}
\newcommand{\boneSevRange}{1.93 to 2.51}
\newcommand{\boneCleanNote}{the bootstrap intervals of the difference exclude zero and the random-effects intervals do not}
\newcommand{\boneSignNote}{, except E/E+aug vs H/E at clean input (estimates $-$0.03 to 0.00)}
\newcommand{\sensChecks}{}
\bonemetrictrue
\sensChecks

All analyses in this section were chosen after the results were known and change no verdict fixed in advance. Unless a
row states otherwise, the follow-up arms enter with seeds 1001--1003 on JSRT and all valid C0 and C1 seeds on
LoDoPaB-CT.

\subsection{Margin and Robustness Measure}

Table~\ref{tab:supp-sens-delta}(a) reads every JSRT rule at the margin $\delta=\sensDeltaHigh$~dB and at
$\delta=\sensDeltaLow$~dB, half the lower bootstrap bound of the H/E vs E/E difference. C0 vs H/E stays retained
under both intervals (RE lower bound \sensCHeRElo~dB). \sensDeltaClause. Panel~(b) repeats the contrasts of
Table~\ref{tab:supp-comparisons} with the mean PSNR over $\sigma>0$, which does not subtract the clean PSNR, and with
the levels at $\sigma/75$. The three measures agree in sign in \sensSignAgree\ contrasts; the exceptions are
\sensSignOdd, all within 0.3~dB of zero on the primary AUC. No curvature contrast changes sign on the medical tasks.
Among the Euclidean-baseline contrasts (Table~\ref{tab:supp-euclid-comp}), E/E+scal.\ vs C0 and E/E+calib.\ vs C0, both
within 0.35~dB of zero, change sign under both measures, and E/E (std.) vs E/E under the mean PSNR. In the JSRT replication, E/E+scal.\ vs C0 changes sign under the mean PSNR ($+0.52$ against $-0.60$~dB; Table~\ref{tab:supp-comparisons}).

\begin{table}[!htbp]
\caption{Sensitivity to the Margin and to the Robustness Measure (Post Hoc)}
\label{tab:supp-sens-delta}
\label{tab:supp-sens-measures}
\centering
{\footnotesize\itshape (a) JSRT readings at the prespecified margin ($\delta=1.9$~dB) and at $\delta=1.10$~dB, under the bootstrap and the random-effects intervals}\par\smallskip
{\scriptsize\setlength{\tabcolsep}{3pt}
\fit{\begin{tabular}{@{}lrllllll@{}}
\toprule
& & & & \multicolumn{2}{c}{$\delta=1.9$~dB} & \multicolumn{2}{c}{$\delta=1.10$~dB}\\
\cmidrule(lr){5-6}\cmidrule(lr){7-8}
\textbf{Contrast} & \textbf{Est.} & \textbf{Bootstrap} & \textbf{RE} & \textbf{Boot.} & \textbf{RE} & \textbf{Boot.} & \textbf{RE}\\
\midrule
C0 vs H/E & +0.48 & [0.07, 1.19] & ($-$1.09, 2.05) & retained, equiv. & retained & retained & retained\\
C0 vs E/E & +4.32 & [3.45, 5.04] & (2.23, 6.41) & --- & --- & --- & ---\\
C0 vs C1 & +0.21 & [$-$0.46, 0.88] & ($-$1.52, 1.94) & retained, equiv. & retained & retained, equiv. & undec.\\
C1 vs H/E & +0.27 & [$-$0.11, 0.61] & ($-$0.64, 1.18) & matched & matched & matched & undec.\\
A1 vs C0 & +0.99 & [$-$0.28, 2.74] & ($-$3.05, 5.02) & not necessary & undec. & not necessary & undec.\\
A2 vs C0 & +0.16 & [$-$1.35, 1.80] & ($-$18.40, 18.72) & not necessary & undec. & undec. & undec.\\
A3 vs C0 & +0.56 & [$-$0.18, 1.85] & ($-$2.45, 3.56) & not necessary & undec. & not necessary & undec.\\
A4 vs C0 & $-$1.99 & [$-$4.87, $-$0.22] & ($-$8.34, 4.37) & necessary$^{a}$ & necessary$^{a}$ & necessary$^{a}$ & necessary$^{a}$\\
A4 vs E/E & +2.33 & [0.17, 3.70] & ($-$2.44, 7.10) & outside $\pm\delta$ & outside $\pm\delta$ & outside $\pm\delta$ & outside $\pm\delta$\\
E/E+aug vs H/E & +4.44 & [2.61, 6.67] & ($-$0.73, 9.61) & at least as robust & at least as robust & at least as robust & at least as robust\\
C1+aug vs E/E+aug & +0.08 & [$-$0.33, 0.52] & ($-$1.01, 1.18) & subsumed & subsumed & subsumed & undec.\\
H/E vs E/E & +3.84 & [2.20, 4.93] & (0.21, 7.47) & --- & --- & --- & ---\\
\bottomrule
\end{tabular}}\par}
\smallskip\parbox{\linewidth}{\scriptsize Degradation AUC in dB; positive values mean that the first-named arm degraded less. $\delta=1.10$~dB is half the lower bootstrap bound of H/E vs E/E. The protocol reads each rule with the bootstrap interval; the random-effects columns apply the same rule to that interval. Equiv.: retained, and the interval lies within $\pm\delta$. Outside $\pm\delta$: the A4 vs E/E interval does not lie within $\pm\delta$ (descriptive; the rule for A4 uses its contrast with C0 and the collapse count). ``---'': reference contrast without a rule. $^{a}$Reproduction of E/E undecided.}\par
\medskip
{\footnotesize\itshape (b) The contrasts of Table~\ref{tab:supp-comparisons} under two alternative robustness measures (dB)}\par\smallskip
{\scriptsize\setlength{\tabcolsep}{3pt}
\begin{tabular}{@{}llrllrllc@{}}
\toprule
& & \multicolumn{3}{c}{\textbf{AUC, levels at $\sigma/75$}} & \multicolumn{3}{c}{\textbf{Mean PSNR over $\sigma>0$}} &\\
\cmidrule(lr){3-5}\cmidrule(lr){6-8}
\textbf{Task} & \textbf{Comparison} & \textbf{Est.} & \textbf{Bootstrap} & \textbf{RE} & \textbf{Est.} & \textbf{Bootstrap} & \textbf{RE} & \textbf{Seeds}\\
\midrule
JSRT & C0 vs H/E & +0.87 & [0.10, 2.25] & ($-$2.17, 3.91) & +0.41 & [$-$0.56, 1.82] & ($-$2.73, 3.55) & 3\\
JSRT & C0 vs E/E & +8.04 & [6.87, 9.10] & (5.20, 10.87) & +6.46 & [5.99, 7.00] & (5.30, 7.61) & 3\\
JSRT & C0 vs C1 & +0.56 & [$-$0.41, 1.79] & ($-$2.30, 3.41) & +0.06 & [$-$1.34, 1.34] & ($-$3.37, 3.49) & 3\\
JSRT & C1 vs H/E & +0.32 & [$-$0.18, 0.67] & ($-$0.82, 1.45) & +0.35 & [$-$0.22, 0.79] & ($-$0.96, 1.66) & 3\\
JSRT & A1 vs C0 & +1.03 & [$-$0.30, 2.93] & ($-$3.36, 5.43) & +0.23 & [$-$0.74, 0.82] & ($-$1.91, 2.37) & 3\\
JSRT & A2 vs C0 & $-$0.15 & [$-$1.62, 1.44] & ($-$18.06, 17.76) & $-$0.76 & [$-$1.40, $-$0.15] & ($-$8.18, 6.66) & 2\\
JSRT & A3 vs C0 & +0.50 & [$-$0.30, 1.90] & ($-$2.68, 3.68) & +0.12 & [$-$0.04, 0.25] & ($-$0.28, 0.51) & 3\\
JSRT & A4 vs C0 & $-$3.97 & [$-$7.95, $-$1.83] & ($-$12.64, 4.70) & $-$3.44 & [$-$5.31, $-$1.73] & ($-$7.97, 1.10) & 3\\
JSRT & A4 vs E/E & +4.07 & [1.23, 6.17] & ($-$2.37, 10.50) & +3.02 & [1.71, 4.33] & ($-$0.27, 6.32) & 3\\
JSRT & E/E+aug vs H/E & +5.70 & [2.83, 8.98] & ($-$2.10, 13.50) & +4.33 & [2.66, 6.33] & ($-$0.28, 8.95) & 3\\
JSRT & E/E+aug vs E/E & +12.87 & [10.94, 14.45] & (8.83, 16.91) & +10.38 & [8.76, 11.74] & (7.00, 13.75) & 3\\
JSRT & C1+aug vs E/E+aug & +0.26 & [$-$0.56, 1.24] & ($-$2.07, 2.60) & +0.05 & [$-$0.49, 0.58] & ($-$1.27, 1.36) & 3\\
JSRT & C1+aug vs H/E & +5.97 & [3.98, 9.18] & ($-$0.99, 12.93) & +4.38 & [3.11, 6.32] & (0.01, 8.75) & 3\\
JSRT & C1+aug vs E/E & +13.13 & [12.01, 14.09] & (11.29, 14.98) & +10.42 & [9.36, 11.34] & (8.36, 12.49) & 3\\
JSRT & H/E vs E/E & +7.16 & [4.58, 8.91] & (1.43, 12.90) & +6.05 & [4.44, 7.58] & (2.09, 10.00) & 3\\
JSRT & C0 vs C1, eight seeds & +2.25 & [0.72, 3.96] & (0.06, 4.45) & +1.11 & [$-$0.01, 2.30] & ($-$0.47, 2.68) & 7\\
JSRT & C0 vs H/E, all C0 seeds & +0.95 & [$-$1.17, 3.80] & ($-$5.00, 6.89) & +0.51 & [$-$0.57, 2.22] & ($-$3.24, 4.26) & 8\,/\,3\\
JSRT & C0\,(L1) vs E/E\,(L1) & +2.53 & [1.55, 3.98] & ($-$0.74, 5.79) & +3.03 & [2.38, 3.56] & (1.55, 4.51) & 3\\
JSRT & C0\,(L1) vs C0 & $-$2.58 & [$-$4.10, $-$0.43] & ($-$7.22, 2.05) & $-$0.84 & [$-$1.43, 0.03] & ($-$2.79, 1.10) & 3\\
JSRT & E/E\,(L1) vs E/E & +2.93 & [0.83, 4.80] & ($-$2.11, 7.96) & +2.58 & [1.05, 3.54] & ($-$0.79, 5.95) & 3\\
JSRT & A12 vs C0, all valid seeds & $-$1.99 & [$-$3.76, 0.20] & ($-$5.81, 1.84) & $-$1.26 & [$-$1.90, $-$0.40] & ($-$2.63, 0.11) & 4\\
JSRT & A13 vs C0 & +0.96 & [0.33, 1.81] & ($-$1.09, 3.01) & +0.33 & [0.09, 0.65] & ($-$0.40, 1.05) & 3\\
JSRT & A23 vs C0, all valid seeds & $-$1.73 & [$-$3.11, $-$0.25] & ($-$4.46, 1.00) & $-$1.70 & [$-$2.32, $-$1.09] & ($-$2.79, $-$0.61) & 4\\
JSRT & C0.5 vs C0 & +0.83 & [$-$0.28, 2.47] & ($-$3.02, 4.67) & +0.38 & [$-$0.35, 0.79] & ($-$1.20, 1.95) & 3\\
JSRT & C0.5 vs C1 & +1.38 & [$-$0.24, 4.33] & ($-$5.13, 7.89) & +0.44 & [$-$0.68, 2.12] & ($-$3.29, 4.17) & 3\\
JSRT & C2 vs C0 & +0.28 & [$-$0.17, 0.73] & ($-$4.59, 5.15) & +0.02 & [$-$0.74, 0.78] & ($-$9.03, 9.06) & 2\\
JSRT & C2 vs C1 & +1.33 & [0.11, 2.56] & ($-$13.15, 15.81) & +0.80 & [$-$0.53, 2.16] & ($-$15.58, 17.18) & 2\\
JSRT & E/E\,(aff.) vs E/E & +0.84 & [$-$0.50, 2.44] & ($-$2.96, 4.63) & +0.91 & [$-$0.93, 3.22] & ($-$4.38, 6.21) & 3\\
JSRT & E/E\,(aff.) vs C0 & $-$7.20 & [$-$7.66, $-$6.64] & ($-$8.24, $-$6.16) & $-$5.54 & [$-$7.15, $-$3.85] & ($-$9.67, $-$1.42) & 3\\
\addlinespace[3pt]
LoDoPaB-CT & C0 vs H/E & $-$1.91 & [$-$4.21, 0.01] & ($-$7.24, 3.43) & $-$1.81 & [$-$3.86, $-$0.04] & ($-$6.63, 3.00) & 3\\
LoDoPaB-CT & C0 vs E/E & +4.01 & [1.35, 6.56] & ($-$2.52, 10.53) & +2.99 & [0.39, 5.26] & ($-$3.14, 9.12) & 3\\
LoDoPaB-CT & H/E vs E/E & +5.91 & [5.52, 6.55] & (4.52, 7.31) & +4.80 & [4.29, 5.31] & (3.52, 6.08) & 3\\
LoDoPaB-CT & C0 vs C1 & $-$2.72 & [$-$4.73, $-$0.68] & ($-$5.39, $-$0.06) & $-$2.16 & [$-$3.78, $-$0.57] & ($-$4.27, $-$0.04) & 5\,/\,5\\
LoDoPaB-CT & C0.5 vs C0 & +3.05 & [$-$0.23, 5.74] & ($-$4.50, 10.60) & +2.58 & [$-$0.30, 4.83] & ($-$3.96, 9.13) & 3\\
LoDoPaB-CT & C0.5 vs C1 & +0.07 & [$-$1.47, 1.86] & ($-$2.35, 2.50) & +0.03 & [$-$1.22, 1.38] & ($-$1.91, 1.98) & 3\,/\,5\\
LoDoPaB-CT & C2 vs C0 & +3.15 & [0.61, 5.96] & ($-$3.58, 9.88) & +2.65 & [0.59, 4.77] & ($-$2.59, 7.89) & 3\\
LoDoPaB-CT & C2 vs C1 & +0.17 & [$-$0.92, 1.78] & ($-$2.00, 2.34) & +0.10 & [$-$0.70, 1.22] & ($-$1.43, 1.63) & 3\,/\,5\\
\addlinespace[3pt]
DIV2K & C0 vs H/E & +0.06 & [$-$1.21, 1.39] & ($-$3.27, 3.38) & +0.79 & [0.45, 1.37] & ($-$0.49, 2.06) & 3\\
DIV2K & C0 vs E/E & $-$1.89 & [$-$3.14, $-$1.06] & ($-$4.70, 0.91) & $-$0.34 & [$-$0.74, 0.12] & ($-$1.44, 0.76) & 3\\
DIV2K & H/E vs E/E & $-$1.95 & [$-$2.48, $-$1.45] & ($-$3.15, $-$0.75) & $-$1.13 & [$-$1.32, $-$0.86] & ($-$1.70, $-$0.55) & 3\\
\bottomrule
\end{tabular}\par}
\smallskip\parbox{\linewidth}{\scriptsize Positive values favor the first-named arm: less degradation, or a higher mean PSNR under noise. The AUC with levels at $\sigma/75$ places each noise level at its physical value instead of $j/L$. For reference, half the H/E vs E/E difference on the two measures is JSRT 3.58 and 3.02~dB; LoDoPaB-CT 2.96 and 2.40~dB; DIV2K 0.98 and 0.56~dB. Seeds: paired seeds, or the seeds of each arm (X\,/\,Y) for the unpaired contrasts. All contrasts of Table~\ref{tab:supp-comparisons} are included except the failed zero-bias control, the two-seed A12 and A23 rows of the first set (replaced by the rows on all valid seeds), the one-seed LoDoPaB-CT C0 vs C1 contrast, the post hoc LoDoPaB-CT C1 vs H/E row, the rows of the two replications (mean PSNR in Table~\ref{tab:supp-comparisons}; $\sigma/75$ not computed) and the fastMRI row, whose Rician levels are already placed at $\sigma/50$.}\par
\end{table}

\subsection{Collapse Counts}

Table~\ref{tab:supp-sens-fisher} gives Fisher exact tests of the collapse counts; 3 collapses in 3 seeds bound the
collapse rate only from \sensCPthreeLo\ upward. \sensThrClause. \sensFiftyClause.

\begin{table}[!htbp]
\caption{Two-Sided Fisher Exact Tests of the Collapse Counts (Post Hoc)}
\label{tab:supp-sens-fisher}
\centering

{\scriptsize\setlength{\tabcolsep}{3pt}
\begin{tabular}{@{}llrll@{}}
\toprule
\textbf{Test} & \textbf{Collapsed} & \textbf{$p$} & \textbf{95\% bounds, first} & \textbf{95\% bounds, second}\\
\midrule
JSRT H/E vs.\ E/E & 0/3 vs 3/3 & 0.10 & [0.000, 0.708] & [0.292, 1.000]\\
LoDoPaB-CT H/E vs.\ E/E & 0/3 vs 2/3 & 0.40 & [0.000, 0.708] & [0.094, 0.992]\\
JSRT C0 vs.\ A4 & 0/3 vs 3/3 & 0.10 & [0.000, 0.708] & [0.292, 1.000]\\
JSRT and LoDoPaB-CT, H/E vs.\ E/E (pooled)$^{*}$ & 0/6 vs 5/6 & 0.015 & [0.000, 0.459] & [0.359, 0.996]\\
\bottomrule
\end{tabular}\par}
\smallskip\parbox{\linewidth}{\scriptsize Collapse at the prespecified threshold (below-input rate $>0.5$ at $\sigma=75$). Bounds are exact Clopper--Pearson intervals of the collapse rate. $^{*}$Sums JSRT and LoDoPaB-CT; the analysis plan did not pool tasks, so this test is post hoc.}\par
\end{table}

\subsection{Other Corruptions}

Table~\ref{tab:supp-sens-secondary-arms} gives the degradation under corruptions not seen in training. Under the
strongest Poisson noise, the output fell below the noisy input in \sensPoisEE, and in none of the H/E, C0, C1 and
A1--A3 seeds on JSRT or the H/E and C1 seeds on LoDoPaB-CT; A4 did so in \sensPoisAfour\ seeds on JSRT and C0 in
\sensPoisCzeroCt\ on LoDoPaB-CT. Under speckle noise the contrasts were at most \sensSpeckleMax~dB. Under brightness
and contrast shifts on JSRT, H/E and C0 degraded \sensPhotoJsrt~dB more than E/E (bootstrap intervals excluding zero
in \sensPhotoJsrtBoot\ cases, RE intervals in \sensPhotoJsrtRE); on LoDoPaB-CT at most \sensPhotoCtMax~dB. E/E+aug
degraded \sensAugRange~dB less than H/E across the six secondary corruptions on JSRT.

\begin{table}[!htbp]
\caption{Degradation Under the Secondary Corruptions, per Arm (Post Hoc)}
\label{tab:supp-sens-secondary-arms}
\centering

{\scriptsize\setlength{\tabcolsep}{3pt}
\begin{tabular}{@{}llrrrrrrrcc@{}}
\toprule
& & \multicolumn{7}{c}{\textbf{Degradation AUC (dB)}} & \multicolumn{2}{c}{\textbf{Below input}}\\
\cmidrule(lr){3-9}\cmidrule(lr){10-11}
\textbf{Task} & \textbf{Arm} & Gauss. & Poisson & Speckle & Bright.\,$+$ & Bright.\,$-$ & Contr.\,$+$ & Contr.\,$-$ & Poisson & Speckle\\
\midrule
JSRT & H/E & 6.12 & 4.46 & 1.87 & 10.72 & 11.39 & 6.93 & 8.40 & 0/3 & 0/3\\
JSRT & E/E & 9.96 & 6.58 & 2.01 & \textbf{9.88} & \textbf{10.42} & 6.47 & \textbf{7.48} & 3/3 & 1/3\\
JSRT & C0 & 5.64 & 4.25 & 1.75 & 10.57 & 11.29 & 6.93 & 8.23 & 0/3 & 0/3\\
JSRT & C1 & 5.85 & 4.23 & 1.70 & 10.77 & 11.42 & 6.96 & 8.44 & 0/3 & 0/3\\
JSRT & A1 & 4.65 & 3.24 & 1.19 & 9.92 & 10.59 & \textbf{6.27} & 7.54 & 0/3 & 0/3\\
JSRT & A2$^{*}$ & 5.73 & 4.11 & 1.64 & 10.19 & 10.90 & 6.53 & 7.90 & 0/2 & 0/2\\
JSRT & A3 & 5.08 & 3.55 & 1.33 & 10.29 & 10.82 & 6.49 & 7.83 & 0/3 & 0/3\\
JSRT & A4 & 7.63 & 5.22 & 1.83 & 10.00 & 10.59 & 6.43 & 7.70 & 1/3 & 0/3\\
JSRT & E/E+aug & 1.68 & 1.74 & 0.87 & 10.54 & 10.93 & 6.92 & 7.89 & 0/3 & 0/3\\
JSRT & C1+aug & \textbf{1.59} & \textbf{1.00} & \textbf{0.47} & 10.32 & 10.75 & 6.51 & 7.81 & 0/3 & 0/3\\
JSRT & Zero-bias control$^{\dagger}$ & 15.43 & 15.43 & 13.92 & 0.34 & $-$0.00 & 4.95 & 9.90 & 3/3 & 3/3\\
\addlinespace[3pt]
LoDoPaB-CT & H/E & 7.59 & 5.09 & \textbf{1.54} & 9.45 & 9.58 & 4.69 & 5.66 & 0/3 & 0/3\\
LoDoPaB-CT & E/E & 11.63 & 8.94 & 2.33 & \textbf{9.25} & \textbf{9.38} & 4.67 & \textbf{5.43} & 3/3 & 0/3\\
LoDoPaB-CT & C0 & 8.82 & 6.32 & 1.79 & 9.35 & 9.48 & \textbf{4.64} & 5.59 & 1/5 & 1/5\\
LoDoPaB-CT & C1$^{*}$ & \textbf{6.94} & \textbf{4.71} & \textbf{1.54} & 9.39 & 9.55 & \textbf{4.64} & 5.62 & 0/5 & 0/5\\
\addlinespace[3pt]
DIV2K & H/E & 7.26 & 7.68 & 4.25 & 14.94 & 16.30 & 10.11 & 11.19 & 0/3 & 0/3\\
DIV2K & E/E & \textbf{5.98} & \textbf{6.25} & \textbf{3.36} & \textbf{14.64} & \textbf{15.91} & \textbf{9.87} & \textbf{10.79} & 0/3 & 0/3\\
DIV2K & C0 & 7.50 & 7.79 & 4.40 & 15.73 & 17.07 & 10.85 & 11.99 & 0/3 & 0/3\\
\bottomrule
\end{tabular}\par}
\smallskip\parbox{\linewidth}{\scriptsize Bold: best (lowest) mean per task and column among all arms listed, with and without noise augmentation, excluding arms whose seeds are all invalid; not a significance claim. Mean degradation AUC over seeds (lower: degraded less): JSRT follow-up arms on seeds 1001--1003, LoDoPaB-CT C0 and C1 on all valid seeds, original arms on their three seeds. Bright.\,$\pm$ and Contr.\,$\pm$: brightening/darkening and contrast increase/decrease. Below input: seeds whose below-input rate exceeds 0.5 at the strongest level. Under brightness and contrast shifts most arms fall below the shifted input, so these axes compare arms with each other, not with the input. $^{*}$Invalid seed excluded (Section~\ref{supp:validity}). $^{\dagger}$All seeds below the identity map; reported with a validity flag.}\par
\end{table}

\ifbonemetric
\subsection{Bone Suppression}

The bone map is the bone-suppressed target minus the radiograph; the bone region is where it exceeds its 80th
percentile over all training pixels (\boneTauEighty\ codes on the 8-bit scale; on average \boneRegionMean\ of a test
image). The bone-residual ratio is the summed absolute error in the region over the summed absolute bone signal
there: 1 for the identity map and 0 for perfect suppression (Table~\ref{tab:supp-sens-bone}). On clean images, H/E,
C1 and C0 left less bone than E/E (\boneCleanHE, \boneCleanCone\ and \boneCleanCzero\ against \boneCleanEE). At
$\sigma=75$ their residual exceeded the bone signal (\boneSevRange) but stayed far below that of the noisy input
(\boneNoisy) and of E/E (\boneSevEE). The signs of the contrasts are the same at the 70th and 90th percentile
thresholds\boneSignNote.

\begin{table}[!htbp]
\caption{Bone-Residual Ratio Inside the Bone Region, JSRT (Post Hoc)}
\label{tab:supp-sens-bone}
\label{tab:supp-sens-bone-contrasts}
\centering
{\footnotesize\itshape (a) Bone-residual ratio inside the bone region}\par\smallskip
{\footnotesize\setlength{\tabcolsep}{3pt}
\begin{tabular}{@{}lccc@{}}
\toprule
\textbf{Arm} & \textbf{Clean} & \textbf{$\sigma=75$} & \textbf{Seeds}\\
\midrule
Identity map (the input) & 1.00 & 5.53 & ---\\
\addlinespace[2pt]
E/E & 0.61 & 18.51 & 3\\
H/E & 0.45 & 2.51 & 3\\
C0 & 0.50 & 1.93 & 3\\
C1 & 0.45 & 2.37 & 3\\
A1 & 0.57 & 1.87 & 3\\
A2$^{*}$ & 0.54 & 2.50 & 2\\
A3 & 0.50 & 1.97 & 3\\
A4 & 0.57 & 8.61 & 3\\
E/E+aug & \textbf{0.44} & 1.78 & 3\\
C1+aug & 0.45 & \textbf{0.80} & 3\\
Zero-bias control$^{\dagger}$ & 0.98 & 7.88 & 3\\
\bottomrule
\end{tabular}\par}
\smallskip\parbox{\linewidth}{\scriptsize Bold: best (lowest) mean per column, excluding the identity map and the flagged arm; not a significance claim. Summed absolute error inside the bone region divided by the summed absolute bone signal there, averaged over the 50 test images and the seeds: 1 for the identity map, 0 for perfect suppression. Region: bone map above its 80th training percentile. $^{*}$Invalid seed excluded (Section~\ref{supp:validity}). $^{\dagger}$Fails the validity criterion; reported with a flag.}\par
\medskip
{\footnotesize\itshape (b) Differences in the bone-residual ratio}\par\smallskip
{\footnotesize\setlength{\tabcolsep}{3pt}
\begin{tabular}{@{}lrllrll@{}}
\toprule
& \multicolumn{3}{c}{\textbf{Clean}} & \multicolumn{3}{c}{\textbf{$\sigma=75$}}\\
\cmidrule(lr){2-4}\cmidrule(lr){5-7}
\textbf{Contrast} & \textbf{Est.} & \textbf{Bootstrap} & \textbf{RE} & \textbf{Est.} & \textbf{Bootstrap} & \textbf{RE}\\
\midrule
H/E $-$ E/E & $-$0.16 & [$-$0.24, $-$0.11] & ($-$0.34, 0.02) & $-$15.99 & [$-$18.36, $-$13.37] & ($-$20.92, $-$11.07)\\
C0 $-$ E/E & $-$0.11 & [$-$0.15, $-$0.06] & ($-$0.22, 0.00) & $-$16.58 & [$-$18.28, $-$14.80] & ($-$18.96, $-$14.19)\\
C0 $-$ H/E & +0.05 & [$-$0.00, 0.09] & ($-$0.07, 0.16) & $-$0.58 & [$-$1.88, 0.16] & ($-$3.45, 2.28)\\
E/E+aug $-$ H/E & $-$0.01 & [$-$0.05, 0.02] & ($-$0.11, 0.10) & $-$0.73 & [$-$2.57, 0.96] & ($-$5.18, 3.71)\\
\bottomrule
\end{tabular}\par}
\smallskip\parbox{\linewidth}{\scriptsize Negative values mean that the first-named arm leaves less bone signal and noise in the bone region. Paired crossed bootstrap [brackets] and crossed random-effects interval (parentheses).}\par
\end{table}
\fi

\subsection{Clean Fit and Robustness}

\begin{table}[!htbp]
\caption{Clean Fit and Robustness: Key Contrasts on Absolute and Clean-Adjusted Measures, and Correlations (Post Hoc)}
\label{tab:supp-r2-key}\label{tab:supp-r2-interaction}\label{tab:supp-r2-corr}
\centering
{\footnotesize\itshape (a) Key contrasts and the task difference}\par\smallskip
{\scriptsize\setlength{\tabcolsep}{3pt}
\fit{\begin{tabular}{@{}llcccc@{}}
\toprule
\textbf{Task} & \textbf{Contrast} & \textbf{Degradation AUC} & \textbf{Mean PSNR, $\sigma>0$} & \textbf{PSNR at $\sigma=75$} & \textbf{Clean-adjusted AUC}\\
\midrule
JSRT & C0 vs C1 (8 seeds, 7 pairs) & \begin{tabular}[c]{@{}c@{}}+1.40 [0.33, 2.52]\\\relax ($-$0.09, 2.88)\end{tabular} & \begin{tabular}[c]{@{}c@{}}+1.11 [$-$0.01, 2.30]\\\relax ($-$0.47, 2.68)\end{tabular} & \begin{tabular}[c]{@{}c@{}}+3.74 [0.88, 7.42]\\\relax ($-$0.83, 8.31)\end{tabular} & +0.52 [$-$0.44, 1.68]\\
JSRT & C0 vs H/E (3 seeds) & \begin{tabular}[c]{@{}c@{}}+0.48 [0.07, 1.19]\\\relax ($-$1.09, 2.05)\end{tabular} & \begin{tabular}[c]{@{}c@{}}+0.41 [$-$0.56, 1.82]\\\relax ($-$2.73, 3.55)\end{tabular} & \begin{tabular}[c]{@{}c@{}}+1.65 [$-$0.06, 4.88]\\\relax ($-$5.33, 8.63)\end{tabular} & +0.16 [$-$1.79, 2.06]\\
JSRT & C0 vs E/E (3 seeds) & \begin{tabular}[c]{@{}c@{}}+4.32 [3.45, 5.04]\\\relax (2.23, 6.41)\end{tabular} & \begin{tabular}[c]{@{}c@{}}+6.46 [5.99, 7.00]\\\relax (5.30, 7.61)\end{tabular} & \begin{tabular}[c]{@{}c@{}}+17.32 [16.48, 17.98]\\\relax (15.71, 18.94)\end{tabular} & +5.15 [3.90, 7.10]\\
LoDoPaB-CT & C0 vs C1 (5\,/\,5, unpaired) & \begin{tabular}[c]{@{}c@{}}$-$1.88 [$-$3.26, $-$0.56]\\\relax ($-$3.67, $-$0.09)\end{tabular} & \begin{tabular}[c]{@{}c@{}}$-$2.16 [$-$3.78, $-$0.57]\\\relax ($-$4.27, $-$0.04)\end{tabular} & \begin{tabular}[c]{@{}c@{}}$-$3.60 [$-$6.37, $-$0.41]\\\relax ($-$7.73, 0.52)\end{tabular} & $-$1.88 [$-$3.53, 0.08]\\
LoDoPaB-CT & C1 vs H/E (5\,/\,3, unpaired) & \begin{tabular}[c]{@{}c@{}}+0.65 [$-$0.34, 1.34]\\\relax ($-$0.71, 2.00)\end{tabular} & \begin{tabular}[c]{@{}c@{}}+0.74 [$-$0.39, 1.53]\\\relax ($-$0.79, 2.27)\end{tabular} & \begin{tabular}[c]{@{}c@{}}+2.00 [$-$1.09, 4.44]\\\relax ($-$2.10, 6.11)\end{tabular} & ---\\
JSRT & A13 vs C0 (3 seeds) & \begin{tabular}[c]{@{}c@{}}+1.16 [0.40, 2.15]\\\relax ($-$1.23, 3.56)\end{tabular} & \begin{tabular}[c]{@{}c@{}}+0.33 [0.09, 0.65]\\\relax ($-$0.40, 1.05)\end{tabular} & \begin{tabular}[c]{@{}c@{}}$-$1.38 [$-$2.60, $-$0.62]\\\relax ($-$4.06, 1.30)\end{tabular} & +0.32 [$-$0.84, 1.08]\\
JSRT & C0\,(L1) vs E/E\,(L1) (3 seeds) & \begin{tabular}[c]{@{}c@{}}+1.47 [0.64, 2.63]\\\relax ($-$1.18, 4.11)\end{tabular} & \begin{tabular}[c]{@{}c@{}}+3.03 [2.38, 3.56]\\\relax (1.55, 4.51)\end{tabular} & \begin{tabular}[c]{@{}c@{}}+7.54 [6.73, 8.22]\\\relax (5.77, 9.30)\end{tabular} & +2.99 [2.18, 7.18]\\
\addlinespace[2pt]
JSRT $-$ CT & C0 vs C1, task difference$^{a}$ & \begin{tabular}[c]{@{}c@{}}+3.28 [1.57, 5.09]\\\relax (1.16, 5.39)\end{tabular} & \begin{tabular}[c]{@{}c@{}}+3.27 [1.29, 5.28]\\\relax (0.86, 5.67)\end{tabular} & \begin{tabular}[c]{@{}c@{}}+7.34 [3.00, 11.90]\\\relax (1.81, 12.87)\end{tabular} & ---\\
\bottomrule
\end{tabular}}\par}
\smallskip\parbox{0.95\linewidth}{\scriptsize Positive values favor the first-named arm
(for the AUC: it degraded less; for PSNR: it is higher). Bootstrap interval [brackets], then random-effects (RE)
interval (parentheses). Clean-adjusted AUC: seed-level regression of the AUC on arm and seed clean PSNR with a
pooled within-arm slope, bootstrap over seeds; clean PSNR is itself an outcome of the arm, so this is
a descriptive comparison at equal clean fit. For C0 vs E/E, the AUC interval is that of the primary
analysis (Table~\ref{tab:supp-comparisons}) and the mean-PSNR interval that of
Table~\ref{tab:supp-sens-measures}; the other measures come from this analysis. $^{a}$The JSRT contrast (paired,
seven seeds) minus the LoDoPaB-CT one (unpaired); positive values mean that removing curvature hurt less on JSRT.
The tasks are independent: the bootstrap takes the difference of replicates, and the RE interval uses
Welch--Satterthwaite degrees of freedom.}\par
\medskip
{\footnotesize\itshape (b) Correlation of seed clean PSNR with robustness}\par\smallskip
{\footnotesize\setlength{\tabcolsep}{3pt}
\begin{tabular}{@{}lcccc@{}}
\toprule
\textbf{Seeds} & \textbf{$n$} & \textbf{Pearson, AUC} & \textbf{Spearman, AUC} & \textbf{Pearson, PSNR at $\sigma=75$}\\
\midrule
JSRT, robust family, all valid seeds & 39 & 0.91 & 0.81 & $-$0.49\\
JSRT, robust family, non-collapsed seeds & 38 & 0.93 & 0.81 & $-$0.61\\
JSRT, C0 & 8 & 0.97 & 0.86 & $-$0.84\\
JSRT, C1, non-collapsed seeds & 6 & 0.94 & 0.89 & $-$0.88\\
JSRT, H/E & 3 & 1.00 & 1.00 & $-$0.99\\
JSRT, E/E family & 9 & 0.02 & $-$0.12 & 0.23\\
LoDoPaB-CT, robust family & 16 & $-$0.07 & 0.16 & 0.02\\
\bottomrule
\end{tabular}\par}
\smallskip\parbox{0.95\linewidth}{\scriptsize Robust family on JSRT: all valid seeds of H/E, C0, C1, A1--A3, A12, A13, C0.5 and C0\,(L1); the
non-collapsed seeds exclude C1 seed 1004. E/E family: E/E, E/E\,(L1) and E/E+aug; the seeds of the zero-bias control,
also a member, are all invalid. Robust family on LoDoPaB-CT: all valid seeds of H/E, C0, C1 and C0.5. The families
were defined before the set that added C2 and E/E\,(aff.), whose seeds are not members.}\par
\end{table}

On JSRT, the degradation AUC of the robust arms tracks each seed's clean PSNR (Table~\ref{tab:supp-r2-corr}(b)), in two
clusters: of the 38 non-collapsed valid seeds of the robust family, the 14 with a clean PSNR of at least 34.5~dB have
AUCs of 6.6--8.3~dB, and the 24 below have 4.3--5.9~dB. The coupling is absent on LoDoPaB-CT and in the E/E family.
Table~\ref{tab:supp-r2-key}(a) therefore gives the key contrasts on the mean PSNR over the noise levels, the PSNR at
$\sigma=75$ and an AUC adjusted for clean PSNR. Every \emph{retained} verdict in panel (a) keeps a bootstrap lower bound above $-1.9$~dB on
the mean PSNR and on the clean-adjusted AUC. In the earlier LoDoPaB-CT runs, the difference between C0 and C1 does not depend on clean fit
(clean-PSNR difference $-0.02$~dB; the mean PSNR excludes zero under both intervals), and the task difference
excludes zero under both intervals on all three measures. The paired replication did not confirm that
difference (Table~\ref{tab:supp-comparisons}); the LoDoPaB-CT rows and the task difference of
Table~\ref{tab:supp-r2-key}(a) describe the earlier runs.
\section{Diagnostics (Post Hoc)}\label{supp:mechanism}\label{supp:bias}\label{supp:biasfree}

The analyses in this section use existing checkpoints and training logs and were designed after the results were
known.

\subsection{Zero-Bias Control}

E/E was trained with every generator bias fixed at zero (JSRT, seeds 1001--1003;
Tables~\ref{tab:supp-levels} and~\ref{tab:supp-seeds-jsrt}). Its clean PSNR was 26.9--27.9~dB, below the identity map
(32.58~dB), so all three seeds are invalid and no conclusion is drawn. Without biases, and with a non-affine
normalization after every convolution, the network cannot represent the intensity of its input: in the untrained
networks, halving the input changed the pre-sigmoid output by a relative $1.0\times10^{-5}$ for E/E against 5.2\% for
C0.

\subsection{Noise Transfer, Nonlinearity Use and Task Statistics}

This analysis looked for a mechanism of the difference between C0 and C1 in the earlier LoDoPaB-CT runs. The paired
replication did not confirm that difference (Table~\ref{tab:supp-comparisons}), so the results describe those runs and
are not interpreted as a mechanism.
The analysis uses a fixed subset of ten test images per task and Gaussian noise at $\sigma\in\{0,15,35,75\}$, with the
same noise draws for every model. Hypotheses: H1, under noise the features of C1 on LoDoPaB-CT reach the strongly
nonlinear range of the hyperbolic maps more than on JSRT; H2, C1 transmits less input noise than C0 on LoDoPaB-CT,
but not on JSRT.

\emph{Noise transfer} (Table~\ref{tab:supp-mech-m1}). The direction matches H2, but no test survives a Holm correction
(smallest adjusted $p$ 0.14 within LoDoPaB-CT). On LoDoPaB-CT at $\sigma=35$, C0 passed more of the input noise to
its output than C1, mainly in the mid band (1/8 to 1/4 cycles per pixel; power ratio 1.89 against 0.42). On JSRT, C0
and C1 did not differ. The response of E/E to noise is dominated by the low band (power ratio 11.7 on JSRT and 5.1 on
LoDoPaB-CT at $\sigma=75$); its output saturates (70\% and 15\% of the pixels) and brightens (mean shift $+181$ and
$+43$ gray levels on the subset; Fig.~4 of the main text).

\begin{table}[!htbp]
\caption{Noise Transfer of C0 and C1 (Post Hoc)}
\label{tab:supp-mech-m1}\label{tab:supp-r2-holm}
\centering
{\footnotesize\itshape (a) Output change relative to the input noise: mean over seeds [range]}\par\smallskip
{\footnotesize\setlength{\tabcolsep}{3pt}
\begin{tabular}{@{}llllll@{}}
\toprule
\textbf{Task} & $\sigma$ & \textbf{Measure} & \textbf{C0} & \textbf{C1} & \textbf{H/E; E/E}\\
\midrule
JSRT & 35 & gain & 0.37 [0.34, 0.41] & 0.39 [0.31, 0.53] & 0.42; 1.02\\
JSRT & 35 & power, low band & 0.90 [0.83, 0.95] & 0.85 [0.73, 1.03] & 0.87; 4.53\\
JSRT & 35 & power, mid band & 0.31 [0.23, 0.43] & 0.28 [0.16, 0.42] & 0.33; 1.80\\
JSRT & 35 & power, high band & 0.03 [0.00, 0.08] & 0.07 [0.01, 0.18] & 0.09; 0.23\\
\addlinespace[2pt]
JSRT & 75 & gain & 0.41 [0.39, 0.44] & 0.49 [0.34, 0.71] & 0.53; 3.22\\
JSRT & 75 & power, low band & 0.90 [0.83, 0.97] & 1.01 [0.88, 1.22] & 1.01; 11.73\\
JSRT & 75 & power, mid band & 0.28 [0.24, 0.35] & 0.34 [0.15, 0.61] & 0.39; 1.21\\
JSRT & 75 & power, high band & 0.03 [0.00, 0.07] & 0.13 [0.01, 0.36] & 0.15; 0.12\\
\addlinespace[2pt]
LoDoPaB-CT & 35 & gain & 0.68 [0.45, 1.13] & 0.42 [0.35, 0.56] & 0.48; 1.50\\
LoDoPaB-CT & 35 & power, low band & 1.02 [0.86, 1.29] & 0.84 [0.71, 1.23] & 0.95; 5.15\\
LoDoPaB-CT & 35 & power, mid band & 1.89 [0.50, 4.84] & 0.42 [0.24, 0.89] & 0.65; 6.91\\
LoDoPaB-CT & 35 & power, high band & 0.21 [0.07, 0.58] & 0.07 [0.02, 0.13] & 0.07; 1.17\\
\addlinespace[2pt]
LoDoPaB-CT & 75 & gain & 0.80 [0.61, 1.18] & 0.55 [0.39, 1.01] & 0.66; 1.55\\
LoDoPaB-CT & 75 & power, low band & 1.33 [1.12, 1.59] & 0.97 [0.72, 1.70] & 1.27; 5.08\\
LoDoPaB-CT & 75 & power, mid band & 2.49 [1.05, 4.95] & 1.10 [0.22, 4.24] & 1.32; 4.47\\
LoDoPaB-CT & 75 & power, high band & 0.22 [0.10, 0.53] & 0.10 [0.02, 0.36] & 0.12; 0.79\\
\bottomrule
\end{tabular}\par}
\smallskip\parbox{0.95\linewidth}{\scriptsize Gain: $\lVert G(x+\zeta)-G(x)\rVert/\lVert \zeta\rVert$, with $G$ the generator and $x$ the condition image, a ratio of norms (not of squared norms), on a fixed, seeded subset of ten test images per task with the same noise draws for every model. Power: radial power of $G(x+\zeta)-G(x)$ relative to that of $\zeta$ (the input perturbation after clipping) in three bands, zero frequency excluded (low: below 1/8, mid: 1/8 to 1/4, high: above 1/4 cycles per pixel); a value above 1 means the network amplifies the noise in that band. C0: LoDoPaB-CT seeds 1001--1005, JSRT 1001--1003; C1: LoDoPaB-CT valid seeds 1004 and 1006--1009, JSRT 1001--1003. H/E and E/E: mean over their three seeds, for reference. Tests of C0 against C1 are in panel (b).}\par
\medskip
{\footnotesize\itshape (b) Permutation tests of C0 against C1 with Holm correction, LoDoPaB-CT}\par\smallskip
{\scriptsize\setlength{\tabcolsep}{3pt}
\begin{tabular}{@{}llccccc@{}}
\toprule
\textbf{Task} & \textbf{$\sigma$} & \textbf{Measure} & \textbf{C0 minus C1} & \textbf{Permutation $p$} & \textbf{Holm, all 18} & \textbf{Holm, within task}\\
\midrule
LoDoPaB-CT & 15 & gain & 0.027 & 0.389 & 1.00 & 1.00\\
LoDoPaB-CT & 15 & band mid & 0.172 & 0.032 & 0.54 & 0.25\\
LoDoPaB-CT & 15 & band high & 0.014 & 0.500 & 1.00 & 1.00\\
LoDoPaB-CT & 35 & gain & 0.263 & 0.040 & 0.64 & 0.28\\
LoDoPaB-CT & 35 & band mid & 1.473 & 0.016 & 0.29 & 0.14\\
LoDoPaB-CT & 35 & band high & 0.146 & 0.048 & 0.71 & 0.29\\
LoDoPaB-CT & 75 & gain & 0.257 & 0.159 & 1.00 & 0.79\\
LoDoPaB-CT & 75 & band mid & 1.389 & 0.238 & 1.00 & 0.95\\
LoDoPaB-CT & 75 & band high & 0.111 & 0.373 & 1.00 & 1.00\\
\bottomrule
\end{tabular}\par}
\smallskip\parbox{0.95\linewidth}{\scriptsize C0 minus C1: the seed mean of C0 minus that of C1, for the measures of panel (a); unlike the contrasts elsewhere in
this supplement, a positive value means that C0 passes more of the noise, which disfavors C0. Band mid and band high:
output-to-input noise power ratio from 1/8 to 1/4 and above 1/4 cycles per pixel. Two-sided permutation tests over seeds; Holm correction over all 18 tests (both tasks) and within each task. The nine JSRT tests (the same measures and levels) gave permutation $p\ge0.6$ and Holm-adjusted $p=1.00$; with three seeds per arm on JSRT, the smallest attainable exact $p$ is 0.10.}\par
\end{table}

\emph{Nonlinearity use} (Table~\ref{tab:supp-mech-m2}(a)). H1 is not supported: the inner layers of C1 operate well
inside the nonlinear range already on clean inputs, on both tasks, and noise leaves the departure from the flat map
unchanged.

\emph{Task statistics} (Table~\ref{tab:supp-mech-m3}(b)). The LoDoPaB-CT images occupy a compressed intensity range
(median 99th percentile 94 of 255), so $\sigma=75$ is 0.81 of their 1st--99th percentile range against 0.29 on JSRT, and they carry texture
at the pixel scale of the noise (a median of 39\% of $5\times5$ neighborhoods nearly flat on this subset and 45\% on
the full test sample, against 94\% for JSRT).

\begin{table}[!htbp]
\caption{Nonlinearity Use in C1 and Task Statistics (Post Hoc)}
\label{tab:supp-mech-m2}\label{tab:supp-mech-m3}
\centering
{\footnotesize\itshape (a) Use of the curvature-dependent nonlinearity in C1: mean over the inner convolutions, mean over seeds [range]}\par\smallskip
{\footnotesize\begin{tabular}{@{}lrll@{}}
\toprule
\textbf{Task} & $\sigma$ & \textbf{$s$, 90th percentile} & \textbf{Departure from the flat map}\\
\midrule
JSRT & 0 & 0.83 [0.79, 0.90] & 0.53 [0.43, 0.70]\\
JSRT & 75 & 0.79 [0.72, 0.88] & 0.52 [0.42, 0.69]\\
LoDoPaB-CT & 0 & 0.79 [0.79, 0.80] & 0.38 [0.37, 0.40]\\
LoDoPaB-CT & 75 & 0.76 [0.74, 0.77] & 0.37 [0.34, 0.40]\\
\bottomrule
\end{tabular}\par}
\smallskip\parbox{0.95\linewidth}{\scriptsize $s=\sqrt{c}\lVert q\rVert$ is the tangent patch radius of Proposition~1; the departure is the relative difference, after the layer normalization, between the curvature-dependent output of a convolution and its $R\to0$ linearization. The input convolution (linear on both tasks, $s\le0.026$) and the head are excluded.}\par
\medskip
{\footnotesize\itshape (b) Task statistics of the diagnostic subset (medians over images)}\par\smallskip
{\footnotesize\begin{tabular}{@{}lrrrrr@{}}
\toprule
\textbf{Task} & \textbf{99th pct.} & \textbf{Std} & \textbf{$\sigma_{75}$/range} & \textbf{Near-flat $5\times5$} & \textbf{HF RMS input; target}\\
\midrule
JSRT & 255 & 45 & 0.29 & 94\% & 2.4; 2.6\\
LoDoPaB-CT & 94 & 29 & 0.81 & 39\% & 3.3; 4.7\\
\bottomrule
\end{tabular}\par}
\smallskip\parbox{0.95\linewidth}{\scriptsize Intensities on the 8-bit scale. Range: 1st to 99th percentile. Near-flat: share of $5\times5$ neighborhoods with local standard deviation below 2/255. HF RMS: high-pass root mean square of the condition image and of the target; the LoDoPaB-CT inputs are low-dose reconstructions that already contain noise.}\par
\end{table}

\subsection{Magnitude of the Additive Constants}

For each inner convolution $l$ and output channel $k$, the pre-normalization response splits into a kernel term
$H_k(x)$ and an additive constant $b_k$ (for C0, $H_k(x)=2\langle q,z_k\rangle$ and $b_k=-2\norm{z_k}r_k$; for H/E, C1 and C1+aug, the same flat-equivalent split applied to their actual patches and offsets). The share of the constant is
$S_l=\mathrm{median}_k\,|b_k|/\mathrm{RMS}(H_k(x))$ on eight training crops, summarized by its median over layers.
E/E has the smallest share, 0.002 to 0.003; H/E, C1+aug and C0 have 0.06--0.09, and A1 with free biases about 0.015.
E/E+aug, which does not collapse, has the same small share as E/E, so bias magnitude does not separate the robust
generators from the collapsing ones.

\subsection{Stalled Starts}\label{supp:deadstart}

The training logs of the 115 runs of the original comparison and the follow-up study were scanned for a large error without a learning signal during the
reconstruction-only warm-up (Table~\ref{tab:supp-stuck}; criterion set post hoc). Stalled starts occurred in 12 of the
74 runs from the calibrated hyperbolic initialization and in all three zero-bias controls, and in none of the 23
Euclidean runs with biases or the 15 runs from Kaiming initialization. Of the twelve, ten recovered and two never did; four recovered runs and both unrecovered runs are invalid.
C1 seed 1005 on LoDoPaB-CT is one of the two: its calibrated output-head scale (10.1, against 0.9--6.3 for the other
seeds) saturated 99\% of the output pixels after the first update. The 33 Euclidean baselines were not scanned; one
of them, E/E+calib.\ seed 1003, did not train (Table~\ref{tab:supp-euclid-seeds}).

\begin{table}[!htbp]
\caption{Stalled Starts by Initialization, from the Training Logs of the First 115 Runs (Post Hoc)}
\label{tab:supp-stuck}
\centering\footnotesize
\begin{tabular}{@{}lrrr@{}}
\toprule
\textbf{Initialization} & \textbf{Runs} & \textbf{Stalled at start} & \textbf{Never recovered}\\
\midrule
Calibrated hyperbolic & 74 & 12 & 2\\
Euclidean with biases & 23 & 0 & 0\\
Euclidean zero-bias control & 3 & 3 & 0\\
Kaiming (A3, A4, A13, A23) & 15 & 0 & 0\\
\bottomrule
\end{tabular}
\par\smallskip\begin{minipage}{0.95\linewidth}\footnotesize A run stalls if, at a logged update after the first within the 5{,}000-update reconstruction warm-up, the $L_1$ loss is at least 0.1 while the generator gradient norm is below 10; it recovers at the first later logged update with $L_1<0.06$. The criterion was set after the logs had been seen.\end{minipage}
\end{table}